\documentclass[11pt,a4paper]{article}

\usepackage[utf8]{inputenc}
\usepackage[T1]{fontenc}
\usepackage[textwidth=160mm,top=25mm,bottom=27mm,footskip=12mm]{geometry}
\usepackage{amsmath}
\usepackage{amsthm}
\usepackage{newtxtext}
\usepackage[scaled=0.92]{helvet}
\usepackage[varqu,scaled=0.95]{zi4}
\usepackage{newtxmath}
\usepackage{microtype}
\DisableLigatures[I,i]{encoding = T1}
\usepackage{booktabs}
\usepackage{graphicx}
\usepackage{xcolor}
\usepackage{enumitem}
\usepackage[font=small,labelfont=bf]{caption}
\usepackage{placeins}
\usepackage{tikz}
\usetikzlibrary{arrows.meta,patterns}
\usepackage[round,authoryear]{natbib}
\usepackage{doi}
\usepackage{hyperref}
\hypersetup{hidelinks,
  pdftitle={Local Boxes Are Not Enough: Forced Classifications and Complexity of Box Models for Metric-Temporal Rules},
  pdfauthor={Jan Christian Redlich, Sebastian Bosse}
}
\definecolor{figblue}{HTML}{0072B2}
\definecolor{figteal}{HTML}{009E73}
\definecolor{figorange}{HTML}{D55E00}
\theoremstyle{plain}
\newtheorem{theorem}{Theorem}[section]
\newtheorem{proposition}[theorem]{Proposition}
\newtheorem{lemma}[theorem]{Lemma}
\newtheorem{corollary}[theorem]{Corollary}
\theoremstyle{definition}
\newtheorem{example}[theorem]{Example}
\newtheorem{definition}[theorem]{Definition}
\newtheorem{remark}[theorem]{Remark}

\newcommand{\orcidlink}[1]{\href{https://orcid.org/#1}{\raisebox{-0.15ex}{\includegraphics[height=1.7ex]{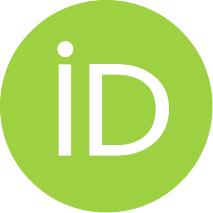}}}}
\renewenvironment{abstract}
  {\begin{center}\small\bfseries Abstract\end{center}\vspace{-0.6em}%
   \list{}{\leftmargin=7mm\rightmargin=7mm\topsep=0pt\parsep=0pt}\item\relax\small}
  {\endlist}

\providecommand{\llbracket}{[\![}
\providecommand{\rrbracket}{]\!]}
\providecommand{\checkmark}{\ensuremath{\surd}}
\newcommand{\diamondminus}{\mathord{\ooalign{$\Diamond$\cr\hidewidth$\scriptscriptstyle-$\hidewidth\cr}}}

\newcommand{\TOmegaEL}{\ensuremath{T_{\Omega}\text{-EL}}}
\newcommand{\geo}{\ensuremath{\models_{\mathrm{geo}}}}
\newcommand{\mbx}{\ensuremath{\models_{\cup}}}
\newcommand{\TOmegaELmat}{\ensuremath{T_{\Omega}\text{-EL}_{\mathrm{mat}}}}
\newcommand{\Cbc}{\ensuremath{\mathcal{C}_{\mathrm{bc}}}}
\newcommand{\denot}[1]{\ensuremath{\llbracket #1 \rrbracket}}
\newcommand{\Tr}{\ensuremath{\mathbb{X}}}
\newcommand{\hB}{\ensuremath{\widehat{\mathbf{B}}}}
\newcommand{\AABB}{\ensuremath{\mathrm{AABB}}}
\newcommand{\dsub}{\ensuremath{d_{\subseteq}}}
\newcommand{\NC}{\ensuremath{\mathbf{N}_C}}
\newcommand{\NR}{\ensuremath{\mathbf{N}_R}}
\newcommand{\ND}{\ensuremath{\mathbf{N}_D}}
\newcommand{\NI}{\ensuremath{\mathbf{N}_I}}
\newcommand{\EXPTIME}{\textsc{ExpTime}}
\newcommand{\NP}{\textsc{NP}}
\newcommand{\coNP}{\textsc{coNP}}
\newcommand{\NEXPTIME}{\textsc{NExpTime}}
\newcommand{\PTIME}{\textsc{PTime}}
\newcommand{\EXPSPACE}{\textsc{ExpSpace}}

\begin{document}

\begin{center}
  {\LARGE\bfseries Local Boxes Are Not Enough: Forced Classifications and Complexity of Box Models for Metric-Temporal Rules\par}
  \vspace{1.6em}
  {\large Jan Christian Redlich$^{*}$\,\orcidlink{0000-0002-3935-4119}\,$^{1}$ and Sebastian Bosse\,\orcidlink{0000-0002-8104-3904}\,$^{2}$\par}
  \vspace{0.8em}
  {\itshape
   $^{1}$Bonn Systems GmbH, Bonn, Germany\\
   $^{2}$Fraunhofer Heinrich-Hertz-Institut (HHI), Berlin, Germany\\
   $^{*}$Corresponding author\par}
  \vspace{0.8em}
  {\small jan.redlich@bonnsystems.de, sebastian.bosse@hhi.fraunhofer.de\par}
\end{center}
\vspace{0.6em}

\begin{abstract}
Box embeddings of ontologies are trained so that zero loss certifies a
logical model. What does such a certificate say about individuals when the
rules have metric time windows and refer to measured data, and how hard is
it to decide whether a zero-loss model exists? We study these questions for
the role-free fragment of T-Omega-EL, a description logic over finite sensor
traces in which individuals are trajectories and concept names denote boxes
over the current state. Zero loss on every axiom certifies a classical
model. If concept facts come only from sensor data, the classifications
shared by all zero-loss models can be computed in polynomial time and do not
depend on the embedding dimension. They equal the classical consequences for
all data exactly when the derived extension of every concept name is a box
over the current state. A maintenance rule with a five-minute window fails
this test: every zero-loss model also assigns the rule head to trajectories
that fail the rule body, so predictions have to be read from the rule bodies. If concept
facts may also be asserted, a small dimension suffices, but deciding whether
a zero-loss model exists is NP-complete, while the classical question stays
polynomial. An example with five individuals shows that the Helly property,
known to be necessary for representability by boxes, is not sufficient,
which answers an open question. Finite unions of boxes over the whole trace
remove both effects for rules whose heads are concept names: a zero-loss model
that classifies exactly as the rules do always exists, and entailment is
polynomial again. Experiments on synthetic production data
illustrate the size of the effect, show that a false domain axiom passes
every zero test, and find that regions learned from labels alone need the
same richer shapes.

\end{abstract}

\section{Introduction}
\label{sec:intro}

Monitoring systems derive symbolic states, such as \textsf{OffSpecBatch} or
\textsf{MaintenanceNeeded}, from continuous sensor time series. The rule
behind such a state can usually be written down: a beverage batch is in a
high-sugar state if its mean sugar content is at least 120\,g/L, and the
filling line needs maintenance if the sugar content is at least 150\,g/L and
the water flow stayed at or below 5\,L/min throughout the last five
minutes. Rules of this kind combine \emph{metric time windows} (``throughout
the last five minutes'') with \emph{continuous-valued data} compared with
unit-typed thresholds (``at or below 5\,L/min'').

Symbolic temporal and description logics give such rules an exact
semantics but need exact constants, whereas the 120\,g/L and the 5\,L/min
are noisy, line-dependent and drift, so
they must be \emph{calibrated from data}, for which a Boolean satisfaction
check provides no signal. Region-based ontology embeddings connect the two
sides: concepts are regions, usually boxes, a differentiable loss measures
by how much an axiom is violated, and for several methods zero loss
certifies that the embedding is a model of the
ontology~\citep{xiong2022boxel, jackermeier2024}.
\citet{hernandez2026ltel} recently extended this guarantee to a
linear-temporal extension of $\mathcal{EL}^+$ over discrete time. We know of
no such guarantee for metric windows over measured values, where the
position of an individual is partly fixed by its sensor readings.

This paper asks what a zero-loss certificate means in that setting. We use
\TOmegaEL, an $\mathcal{EL}$-style description
logic over a finite trace $\Pi$ in a bounded horizon, with metric operators
$\Diamond_I$ and $\Box_I$ and unit-typed data restrictions
$\exists d.[\alpha,\beta]_u$. Its geometric semantics
represents every individual as a \emph{trajectory}, a point of $\mathbb{R}^d$
for each logged timestamp, and every concept, at every timestamp, as a set
of trajectories. A data property reads one coordinate of the trajectory at
the evaluation timestamp, so measured values vary over time and a metric
window $\Box_I\exists d.[\alpha,\beta]_u$ constrains the measurements at all
timestamps of the window. A concept name denotes a box over the current
position. The window lengths are part of the specification;
the thresholds are calibrated.

Zero loss on every axiom, with the appropriate witness test for each
un-nested diamond, certifies that the calibrated knowledge base has a classical
model, namely the induced interpretation: a \emph{consistency} certificate.
It does not say that the geometric model classifies the batches
as the rules do. In Figure~\ref{fig:trajectory-box}, two batches with a sugar
content of 160\,g/L have the same flow value at minute~8, but only the
first stayed at or below 5\,L/min throughout the preceding five minutes;
only the first satisfies the body of the maintenance rule, yet every
geometric model of that rule places
both in \textsf{MaintenanceNeeded}, because a concept box constrains only
the current position. This raises two questions, which we answer for
knowledge bases without roles and with complete measurements:
\begin{enumerate}[label=(Q\arabic*), leftmargin=*]
\item Which classifications do \emph{all} geometric models of a knowledge
  base share, and when are these exactly the classical consequences?
\item How hard is it to decide whether a geometric model exists, and which
  dimension does it need?
\end{enumerate}

The answers depend on where the concept facts come from. If they are only
derived from sensor data, the shared classifications can be computed in
polynomial time and do not depend on the dimension, and we characterise when
they are the classical ones. If facts may also be asserted, for instance by
an operator, deciding existence becomes \NP-complete, although the classical
question stays in \PTIME. Both effects come from the shape of the regions: if a
concept name may denote a finite union of boxes over the whole trace, the
shared classifications are the classical ones whenever a model exists.

\paragraph{Contributions.}
\begin{enumerate}[leftmargin=*]
\item \textbf{Exact box semantics and zero-loss soundness.} On a role-free,
  box-closed fragment (conjunction, metric $\Box_I$ and coordinate-aligned
  data restrictions) every concept denotes a box in the trace space, so the
  bounding-box surrogate used for training is exact, and zero loss yields a
  classical model (Theorem~\ref{thm:soundness}); witness tests extend this
  to un-nested $\Diamond_I$ on either side. Zero-loss soundness is known for
  $\mathcal{EL}^+$ with discrete-time
  operators~\citep{hernandez2026ltel}; metric windows on the left-hand
  side, measured data, $\bot$ and right-hand diamonds are new.
\item \textbf{What all geometric models force.} We characterise the least local head
  box for given rule bodies, separate the extra classifications forced by
  temporal projection from those added by box closure and by the choice of
  head box (Corollary~\ref{cor:three}), and prove for knowledge bases
  without asserted facts that the least box assignment in data space is
  exactly what all geometric models share, in every dimension
  (Theorem~\ref{thm:data}).
\item \textbf{Existence is harder than consistency.} With asserted facts, a
  geometric model needs at most one latent coordinate per ground rule body,
  but deciding whether one exists is \NP-complete and entailment over all
  geometric models is \coNP-complete, already with a single latent
  coordinate; the classical counterparts are in \PTIME\
  (Theorem~\ref{thm:geo-np}).
\item \textbf{The Helly property is not sufficient.} An ontology with five
  individuals has a classical model with the Helly property but no box model
  in any dimension (Proposition~\ref{prop:median}). This answers a question
  left open by \citet{leemhuis2026nai}.
\item \textbf{What richer regions buy.} With finite unions of boxes over the
  whole trace, every knowledge base whose inclusions neither exclude nor
  restrict data on the right-hand side has a zero-loss model that classifies
  all individuals as the rules do, and entailment over all such models is in
  \PTIME. With such constraints, existence is \coNP-complete
  (Theorem~\ref{thm:unions}). Neither state regions of arbitrary shape nor
  convex regions over the trace suffice in general
  (Proposition~\ref{prop:unions-need}).
\item \textbf{Controlled experiments.} On synthetic production data we
  calibrate thresholds with zero-loss certificates,
  measure the cost of local heads and its dependence on the length of the
  episodes, show that a misspecified domain axiom
  passes every zero test, and learn regions from labels without the rules
  (Section~\ref{sec:eval}).
\end{enumerate}

The paper works throughout on a fixed, given trace; questions about all
possible traces are outside its scope. Section~\ref{sec:running} introduces
the running example and Section~\ref{sec:related} related work;
Sections~\ref{sec:syntax}--\ref{sec:soundness} define the logic, its box
semantics and soundness, Section~\ref{sec:faith} the limits of faithfulness,
Section~\ref{sec:measured} answers the two questions, and
Section~\ref{sec:complexity} treats the classical check;
Section~\ref{sec:eval} reports the experiments and
Section~\ref{sec:discussion} discusses them. Proofs not in the main text
are in the appendix.

\section{Running Example}
\label{sec:running}

A beverage-production line is instrumented with an inline refractometer
(\texttt{avgSugar}, the 15-minute mean sugar content in g/L, one value per
minute), a flow meter (\texttt{waterFlow} in L/min) and a pressure
sensor. Relevant states are \textsf{HighSugarState},
\textsf{PressureDrop}, \textsf{OffSpecBatch} and \textsf{MaintenanceNeeded}.
Every batch $b$ is logged at the timestamps of a finite trace $\Pi$, so
\texttt{avgSugar}$(b)$ and \texttt{waterFlow}$(b)$ are time series over $\Pi$.
We use three specifications:
\begin{align*}
  \textbf{S1:} \quad &
  \textsf{Batch} \sqcap \exists\,\texttt{avgSugar}.[120, +\infty]_{\text{g/L}}
  \sqsubseteq \textsf{HighSugarState}, \\
  \textbf{S2:} \quad &
  \textsf{HighSugarState} \sqcap \Diamond_{[-15\text{min}, 0]}\textsf{PressureDrop}
  \sqsubseteq \textsf{OffSpecBatch}, \\
  \textbf{S3:} \quad &
  \textsf{Batch} \sqcap \exists\,\texttt{avgSugar}.[150, +\infty]_{\text{g/L}} \\
  & \quad \sqcap\, \Box_{[-5\text{min}, 0]}\bigl(\exists\,\texttt{waterFlow}.[-\infty, 5]_{\text{L/min}}\bigr)
  \sqsubseteq \textsf{MaintenanceNeeded}.
\end{align*}
All specifications speak about one individual at a time: the pressure
readings of the line are logged with the batch $b$ that is on it, so
\textsf{PressureDrop} in S2 is a state of the same batch as
\textsf{HighSugarState}. Relating one line to several batches would need a
role, which the box-closed fragment does not contain. \textsf{PressureDrop}
can be derived from the pressure sensor by a threshold rule, or asserted by
an operator who saw the drop; Section~\ref{sec:measured} shows that the two
cases differ in complexity. A piece of domain knowledge links S1 and S3:
\begin{align*}
  \textbf{K:} \quad & \textsf{MaintenanceNeeded} \sqsubseteq \textsf{HighSugarState}.
\end{align*}

The thresholds 120, 150 and 5 are the
quantities that drift in practice and that the geometric layer calibrates
from data, while the logical layer certifies the result. The window lengths
of 5 and 15 minutes are part of the specification and stay fixed. S3 shows why the
measurements must be time-dependent: the window
$\Box_{[-5\text{min},0]}$ requires the flow to be low at \emph{each} logged
minute of the last five, which is a constraint on six different
measurements of the same batch. A semantics in which a data value is a
time-invariant property of the individual cannot distinguish this from a
constraint on the current measurement; Section~\ref{sec:eval} measures the
cost of that collapse.

The specifications differ in a way that matters throughout. S1, S3 and K
use only conjunction, $\Box_I$ and data restrictions; we call such concepts
\emph{box-closed} (Section~\ref{sec:box}), and they enjoy the strongest
guarantees. S2 uses $\Diamond_I$ on its left-hand side, which denotes a
union over timestamps and is evaluated using the witness-based loss of
Section~\ref{sec:counter}. Table~\ref{tab:coverage} at the end of
Section~\ref{sec:measured} summarises which result covers which specification.

\paragraph{Outside the box-closed fragment.}
Two further rule patterns are expressible in \TOmegaEL\ but fall outside
the box-closed fragment, for different reasons:
\begin{itemize}
\item event-triggered states, such as
  $\Diamond_{[-\Delta t,0]}C_{\text{event}} \sqsubseteq \textsf{Alert}$,
  whose left-hand side denotes a union over timestamps;
\item role-mediated triggers, such as
  $\exists\,\texttt{controls}.\textsf{FailedSubsystem} \sqsubseteq \textsf{Inspect}$,
  which do keep the box shape (Section~\ref{sec:soundness}) but would force
  rectangular role relations, too restrictive for faithful models.
\end{itemize}
The witness-based losses of Section~\ref{sec:counter} recover the first
pattern; role-mediated rules are left to an external symbolic reasoner
operating on the same assertions.

\paragraph{Several rules with a common head.}
Alternative signatures of the same state are written as several rules with
a common head. Each rule is box-closed, so the knowledge base stays in the
fragment. The union of the bodies need not itself be a box (for nested
boxes it is one), and \TOmegaEL\ has no disjunction constructor to name
it. For a local head what matters is the bounding box of the projection
of that union to the current state, and
Proposition~\ref{prop:headbox} quantifies what this costs.

\section{Background and Related Work}
\label{sec:related}

\paragraph{Metric temporal rule languages.}
DatalogMTL extends Datalog with operators of metric temporal
logic~\citep{koymans1990, brandt2018jair, walega2019}; its reasoning
complexity is well understood over the rationals and the
integers~\citep{brandt2018jair, walega2019, walega2020kr}, and tractable
fragments restrict recursion and the available
operators~\citep{walega2020ijcai, walega2023jair}. MeTeoR is a practical
materialisation-based reasoner~\citep{wang2022meteor, walega2023jws}; we
use it to check the export of calibrated rules, not the geometric
certificate.

\paragraph{Temporal description logics.}
The metric branch of temporal description logic is closest to our setting:
\citet{gutierrez2016ecai} combine $\mathcal{ALC}$ with MTL,
\citet{gutierrez2016ijcai} study $\mathcal{EL}$-based temporal DLs for
ontology-based data access, \citet{borgwardt2022tplp} answer queries over
sparse temporal data under a metric extension of $\mathcal{ELH}_\bot$, and
\citet{artale2021} characterise
first-order rewritability of LTL-based ontology-mediated queries. Finite
traces lower the complexity of first-order temporal logics if their length
is bounded~\citep{artale2019ijcai}. \TOmegaEL\
keeps $\Diamond_I$ and $\Box_I$ and drops negation, disjunction, until and
since, which are the constructors that would break the box shape of
denotations. DMFO~\citep{redlich2026dmfo} is an OWL~2~DL network of ontology
design patterns for describing situations. It has no metric temporal operators;
\TOmegaEL\ adds these, together with timestamped assertions and a logical
semantics for the measurements.

\paragraph{Geometric semantics of description logics.}
Region-based embeddings of $\mathcal{EL}$ differ in the regions they use
and in the guarantees they prove. EL Embeddings represent concepts by
open balls~\citep{kulmanov2019}; ELBE~\citep{peng2022elbe},
Box$^2$EL~\citep{jackermeier2024}, BoxEL~\citep{xiong2022boxel} and
DELE~\citep{mashkova2024} use axis-aligned boxes, and for BoxEL and
Box$^2$EL zero loss is shown to yield a logical model;
BoxLitE~\citep{lourenco2026boxlite} obtains weakly faithful box models
of a DL-Lite dialect by convex optimisation; \citet{lacerda2024} prove strong faithfulness for normalised
$\mathcal{ELH}$ on convex geometric models. These methods are atemporal.

The work closest to ours is that of \citet{hernandez2026ltel}, who lift
box embeddings to $\mathrm{LTEL}^+$, an extension of $\mathcal{EL}^+$ by the
operators next, until, always and eventually over discrete time. As here,
concepts denote one box per time point, zero loss induces a model, and an
eventuality on the left-hand side is compiled into one containment per
witness. The settings differ in four respects. (i)~In $\mathrm{LTEL}^+$ an
individual is one point for all times; here it is a trajectory, part of
which is fixed by measurements. (ii)~Their fragment excludes $\Box$ on the
left-hand side, $\bot$ and concrete domains; S3 needs a metric window over
data on the left, and constraints need $\bot$. (iii)~They exclude
eventualities on the right-hand side, for which we give a witness test. (iv)~They
characterise entailed \emph{subsumptions} as those that hold in every
zero-loss embedding; we ask the corresponding question for \emph{assertions} about
measured individuals and find that zero-loss models share more than what is
entailed (Theorem~\ref{thm:data}). They also show that no fixed dimension
suffices for all ontologies; Theorem~\ref{thm:geo-np} bounds the dimension
that a given knowledge base needs and determines the complexity of finding a
model.

Cone models achieve satisfiability-iff-geometric-satisfiability
for full $\mathcal{ALC}$~\citep{oezcep2020, oezcep2023jair} and boolean
$\mathrm{LTL}_{\mathcal{ALC}}$~\citep{leemhuis2024}; region-based exactness
is known for quasi-chained rules~\citep{gbschockaert2018}.
\citet{bourgaux2021} study geometric models of temporally attributed Horn
DL-Lite and show that satisfiable ontologies need not have a convex one
unless the language is restricted; the obstructions of
Section~\ref{sec:faith-mm} are of a related kind but concern the answers
about individuals, not satisfiability.
\citet{bourgaux2024kr} systematise the properties such embeddings can have:
soundness, completeness, and entailment closure and faithfulness, the last two
each as an ability or a guarantee. \citet{leemhuis2025nesy,
leemhuis2026nai} show that box semantics has the Helly
property~\citep{danzer1963} and derive from it limits of expressivity and
faithfulness for atemporal box embeddings. They ask whether the property is
also sufficient for representability by boxes, and which dimension is then
needed. Proposition~\ref{prop:median} answers the first question in the
negative; for role-free ontologies Theorem~\ref{thm:geo-np} bounds the
dimension. \citet{federico2026multibox}
use unions of boxes to regain expressivity; Section~\ref{sec:unions} studies such
unions over the trace and compares the results. We found no earlier result on the
complexity of deciding whether a knowledge base has a box model.

\paragraph{Learning with logical constraints.}
Temporal knowledge-graph embeddings such as
DE-SimplE~\citep{goel2020desimple}, TComplEx~\citep{lacroix2020},
TeLM~\citep{xu2021telm} and BoxTE~\citep{messner2022boxte} learn from
timestamped facts without TBox guarantees, and recurrent baselines remain
competitive~\citep{gastinger2024}. Logic Tensor
Networks~\citep{badreddine2022} and DL2~\citep{fischer2019dl2} turn
first-order constraints into differentiable losses for neural networks, and
differentiable signal temporal logic, from robustness
semantics~\citep{malernickovic2004} to STLCG and its
successors~\citep{stlcg2023, stlcgpp2025}, does so for
temporal properties of real-valued signals. In these approaches the logic is
a training signal, and the trained network is not itself a
model that a reasoner can check. \citet{giunchiglia2021jair} guarantee
hierarchical constraints such as K by construction of the output layer, for
labels without a temporal semantics. The guarantees differ in what
they are about: \citet{kong2017tac} learn temporal formulas from labelled
signals and update their parameters by gradient steps for a fixed
structure; GradSTL~\citep{gradstl2025} proves the soundness of a smooth
semantics of signal temporal logic and the correctness of its derivative;
our guarantee concerns a joint interpretation of a whole knowledge base
with time-local concept names, and the extra classifications that this
locality forces. Parametric identification for
signal temporal logic computes the set of parameter values for which a
formula holds on a signal~\citep{bakhirkin2018}; there the parameters are
identified from the signal alone, whereas we fit them to noisy labels under
a schema that they must satisfy jointly and certify the result as a model.
We borrow the hinge-of-margin device of
robustness semantics but apply it per axiom, and the object we train is a
logical interpretation. \citet{tenacucala2023kr} relate monotonic
max-sum GNNs to a single round of Datalog rule application. Our setting
asks when a geometric interpretation satisfies temporal inclusions over an
entire trajectory space and when its local concepts agree with the
answers obtained by materialisation.

\section{Syntax and Classical Semantics}
\label{sec:syntax}

\paragraph{Time model and vocabulary.}
We fix a bounded horizon $H = [0, T_{\max}] \subseteq \mathbb{R}_{\geq 0}$
and a finite trace $\Pi = \{\tau_0 < \dots < \tau_n\} \subseteq H$ of logged
timestamps. Metric operators range over rational intervals $I = [l, u]$
with $l \leq u$; for $\tau \in H$ we write $\tau + I = [\tau + l, \tau + u]$,
and negative endpoints make $I$ past-directed. We use pairwise disjoint
countable sets $\NC$ of concept names, $\NR$ of role names, $\ND$ of data
property names, $\NI$ of individual names and $\mathbf{N}_U$ of unit
symbols. Each data property $d$ has a declared unit
$\mathrm{unit}(d) \in \mathbf{N}_U$.

\paragraph{Units.}
Every unit $u$ carries a dimension $\dim(u)$ over the SI base dimensions
plus a dimensionless class; two units are compatible iff their dimensions
agree. For compatible units we fix affine conversions
$\mathrm{conv}_{u \to u'}(x) = a_{uu'}x + b_{uu'}$ with rational
coefficients and $a_{uu'} > 0$,
$\mathrm{conv}_{u \to u} = \mathrm{id}$ and the chain law
$\mathrm{conv}_{u \to u''} = \mathrm{conv}_{u' \to u''} \circ
\mathrm{conv}_{u \to u'}$, as supplied for instance by QUDT~\citep{qudt}.
Conversions involving logarithmic scales are out of scope. Since the
derivative of $\mathrm{conv}_{u \to u'}$ is the constant $a_{uu'}$, unit
conversion rescales gradients but never changes their sign.

\paragraph{Concepts.}
\TOmegaEL\ concepts are built by
\[
  C, D ::= \top \mid \bot \mid A \mid C \sqcap D \mid \exists r.C \mid
  \exists d.[\alpha, \beta]_u \mid \Diamond_I C \mid \Box_I C,
\]
with $A \in \NC$, $r \in \NR$, $d \in \ND$,
$\alpha, \beta \in \mathbb{Q} \cup \{-\infty, +\infty\}$, $\alpha \leq \beta$,
$\alpha < +\infty$, $\beta > -\infty$,
and $\dim(u) = \dim(\mathrm{unit}(d))$. The interval $[\alpha,\beta]_u$
denotes $\{v \in \mathbb{R} : \alpha' \leq v \leq \beta'\}$ after
conversion of $\alpha, \beta$ into $\mathrm{unit}(d)$, where an infinite
bound imposes no constraint.

\paragraph{Knowledge bases.}
A TBox $\mathcal{T}$ is a finite set of inclusions $C \sqsubseteq D$. An
ABox $\mathcal{A}$ is a finite set of assertions of three kinds: concept
assertions $C(a)@\tau$, role assertions $r(a,b)@\tau$ and data assertions
$d(a,v,u)@\tau$ with $\tau \in \Pi$ and $v \in \mathbb{Q}$. A knowledge base is a pair
$\mathcal{K} = (\mathcal{T}, \mathcal{A})$. Data values are converted into
$\mathrm{unit}(d)$ before any reasoning or training.
We write $\mathrm{Ind}(\mathcal{K})$ and $\ND(\mathcal{K})$ for the finite
sets of individual names and data properties that occur in $\mathcal{K}$.

\paragraph{Classical semantics.}
A classical interpretation $\mathcal{J}$ consists of a non-empty domain
$\Delta^{\mathcal{J}}$; for every $\tau \in \Pi$ sets
$A^{\mathcal{J}}(\tau) \subseteq \Delta^{\mathcal{J}}$ and
$r^{\mathcal{J}}(\tau) \subseteq \Delta^{\mathcal{J}} \times
\Delta^{\mathcal{J}}$; for every data property a function
$\delta_d^{\mathcal{J}} : \Pi \times \Delta^{\mathcal{J}} \to \mathbb{R} \cup
\{\bot\}$, where $\bot$ marks a missing measurement; and an element
$a^{\mathcal{J}} \in \Delta^{\mathcal{J}}$ for every individual name. Complex concepts are interpreted by
\begin{align*}
  \top^{\mathcal{J}}(\tau) &= \Delta^{\mathcal{J}}, &
  \bot^{\mathcal{J}}(\tau) &= \emptyset, \\
  (C \sqcap D)^{\mathcal{J}}(\tau) &= C^{\mathcal{J}}(\tau) \cap D^{\mathcal{J}}(\tau), &
  (\exists d.[\alpha, \beta]_u)^{\mathcal{J}}(\tau) &= \{x : \delta_d^{\mathcal{J}}(\tau, x) \in [\alpha, \beta]_u\}, \\
  (\Diamond_I C)^{\mathcal{J}}(\tau) &= \textstyle\bigcup_{\tau' \in \Pi \cap (\tau + I)} C^{\mathcal{J}}(\tau'), &
  (\Box_I C)^{\mathcal{J}}(\tau) &= \textstyle\bigcap_{\tau' \in \Pi \cap (\tau + I)} C^{\mathcal{J}}(\tau'),
\end{align*}
and $(\exists r.C)^{\mathcal{J}}(\tau) = \{x : \exists y.\,(x,y) \in
r^{\mathcal{J}}(\tau) \wedge y \in C^{\mathcal{J}}(\tau)\}$. An empty union is
empty and an empty intersection is $\Delta^{\mathcal{J}}$: near the start
of the trace, $\Box_{[-5,0]}C$ only constrains the logged timestamps that
exist. The value $\bot$ satisfies no data restriction. Nothing forces it,
however: an element without a data assertion may carry any value, so the
measurements of an interpretation are \emph{partial} and \emph{open-world}.
This is the reading under which the geometric results of
Sections~\ref{sec:box}--\ref{sec:faith} hold. Section~\ref{sec:complexity}
adds a closed-world reading for the symbolic check, as in ontology-based
data access~\citep{calvanese2017ontop, xiao2018obda, kalayci2019}, and
Lemma~\ref{lem:export} relates the two.

$\mathcal{J}$ satisfies $C \sqsubseteq D$ iff $C^{\mathcal{J}}(\tau)
\subseteq D^{\mathcal{J}}(\tau)$ for every $\tau \in \Pi$; $C(a)@\tau$ iff
$a^{\mathcal{J}} \in C^{\mathcal{J}}(\tau)$; $r(a,b)@\tau$ iff
$(a^{\mathcal{J}}, b^{\mathcal{J}}) \in r^{\mathcal{J}}(\tau)$; and $d(a,v,u)@\tau$
iff $\delta_d^{\mathcal{J}}(\tau, a^{\mathcal{J}}) =
\mathrm{conv}_{u \to \mathrm{unit}(d)}(v)$.
Satisfaction is evaluated at the logged timestamps only. Extending the
guarantees to all of $H$ would require assumptions on the gaps between
timestamps and on how fast signals change between them.

\section{Trajectory Box Semantics}
\label{sec:box}

\subsection{Geometric interpretations}

An \emph{axis-aligned box} in $\mathbb{R}^N$ is a product
$\prod_{k=1}^{N}[m_k, M_k]$ of closed intervals with
$m_k \in \mathbb{R} \cup \{-\infty\}$ and $M_k \in \mathbb{R} \cup \{+\infty\}$
(an infinite bound means the side is open towards infinity); it is empty iff
$m_k > M_k$ for some $k$. The smallest box containing a set
$X \subseteq \mathbb{R}^N$ is its \emph{axis-aligned bounding box}
$\AABB(X)$.

Fix a dimension $d \geq 1$. The \emph{trace space} is
\[
  \Tr = (\mathbb{R}^d)^{\Pi} \cong \mathbb{R}^{d \cdot |\Pi|},
\]
whose elements $\xi$ are \emph{trajectories}; $\xi(\tau) \in \mathbb{R}^d$ is
the position at timestamp $\tau$ and $\xi(\tau)_k$ its $k$-th coordinate;
$\pi_\tau(\xi) = \xi(\tau)$ is the projection to that position, with
preimages $\pi_\tau^{-1}(Y) = \{\xi \in \Tr : \xi(\tau) \in Y\}$ for
$Y \subseteq \mathbb{R}^d$. A
\emph{trace box} is an axis-aligned box of $\Tr$, that is, a product
$\prod_{\tau \in \Pi} \mathbf{B}_\tau$ of boxes $\mathbf{B}_\tau \subseteq
\mathbb{R}^d$. It is stored as $|\Pi|$ boxes of $\mathbb{R}^d$, most of which
are usually all of $\mathbb{R}^d$.

\begin{definition}[Geometric interpretation]
\label{def:geo}
A geometric interpretation $\mathcal{I}$ of dimension $d$ assigns
\begin{itemize}[leftmargin=*]
\item to every concept name $A$ and $\tau \in \Pi$ a box
  $\mathbf{B}_A^{\mathcal{I}}(\tau) \subseteq \mathbb{R}^d$;
\item to every role name $r$ and $\tau \in \Pi$ a box
  $\mathbf{R}_r^{\mathcal{I}}(\tau) \subseteq \mathbb{R}^{2d}$;
\item to every data property $d$ a coordinate $k_d \in \{1,\dots,d\}$ and a
  read-out $\varphi_d : \mathbb{R} \to \mathbb{R} \cup \{\bot\}$, which
  define $\delta_d^{\mathcal{I}}(\tau, \xi) := \varphi_d(\xi(\tau)_{k_d})$;
\item to every individual name $a$ a trajectory $a^{\mathcal{I}} \in \Tr$.
\end{itemize}
\end{definition}

An individual is thus a time series of points, and a data property reads
one coordinate of that time series at the evaluation timestamp. Two
measurements of the same batch at different timestamps are two different
coordinates of $\Tr$, which is what lets $\Box_I$ constrain a whole window
of measurements. In $k_d \in \{1,\dots,d\}$ the index $d$ is the data
property and the bound $d$ the dimension; the context always separates the
two uses of the letter.

\paragraph{Concept names are state predicates.}
The box of a concept name at $\tau$ constrains only the position at $\tau$.
This is a modelling choice. It is the direct analogue of atemporal box
embeddings, it needs $2d\,|\Pi|$ numbers per name, where a box over the
whole trace at every timestamp needs $2d\,|\Pi|^2$, and it lets a trained
concept be evaluated from the current state alone.
Remark~\ref{rem:geometries} and Section~\ref{sec:unions} state what changes if a
name may see the whole trajectory.

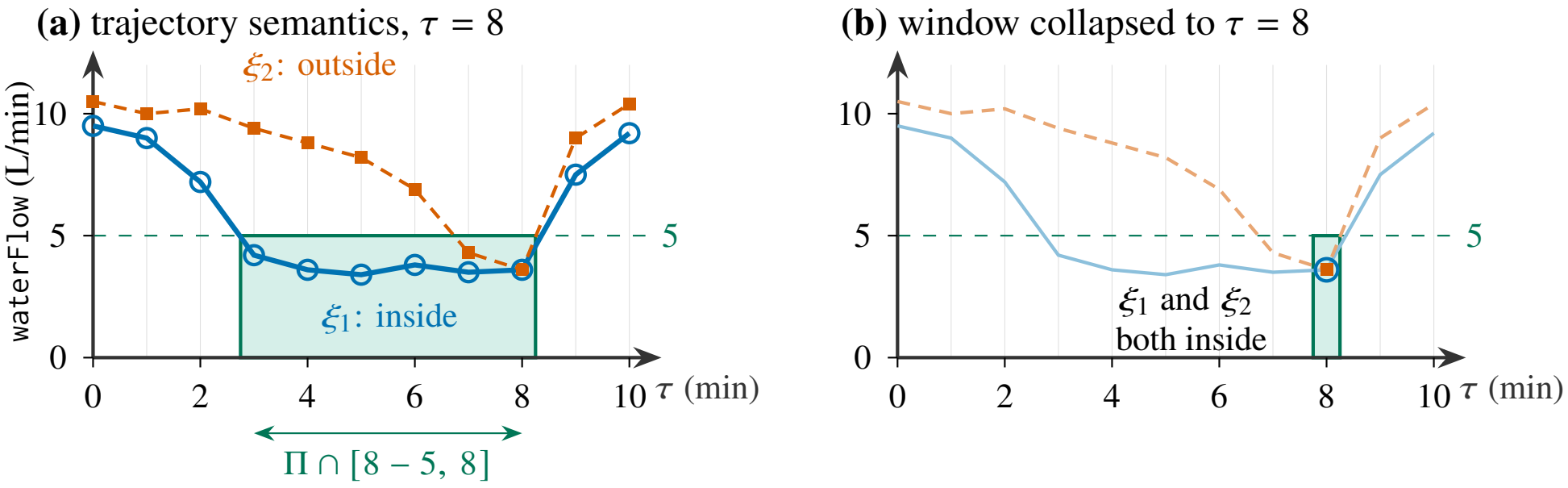
\begin{figure}[t]
\centering
\begin{tikzpicture}[>=Stealth, font=\footnotesize,
  axis/.style={->, thick, black!80}, gridline/.style={very thin, black!12}]
\def\xs{0.44}\def\ys{0.20}
\begin{scope}
  \node[anchor=west] at (-0.6, 13.6*\ys) {\textbf{(a)} trajectory semantics, $\tau = 8$};
  \foreach \t in {1,...,10}{\draw[gridline] (\t*\xs, 0) -- (\t*\xs, 12*\ys);}
  \fill[figteal!16] (2.75*\xs, 0) rectangle (8.25*\xs, 5*\ys);
  \draw[figteal!75!black, thick] (2.75*\xs, 0) rectangle (8.25*\xs, 5*\ys);
  \draw[figteal!75!black, dashed] (0, 5*\ys) -- (10.3*\xs, 5*\ys)
    node[right, font=\scriptsize] {$5$};
  \draw[axis] (0,0) -- (10.6*\xs, 0) node[below right, font=\scriptsize, xshift=-6pt] {$\tau$ (min)};
  \draw[axis] (0,0) -- (0, 12.6*\ys);
  \node[rotate=90, font=\scriptsize] at (-0.6, 6*\ys) {\texttt{waterFlow} (L/min)};
  \foreach \t in {0,2,4,6,8,10}{\draw (\t*\xs, 0) -- (\t*\xs, -0.08) node[below, font=\scriptsize] {\t};}
  \foreach \v in {0,5,10}{\draw (0, \v*\ys) -- (-0.08, \v*\ys) node[left, font=\scriptsize] {\v};}
  \draw[figblue, very thick]
    (0*\xs,9.5*\ys) -- (1*\xs,9.0*\ys) -- (2*\xs,7.2*\ys) -- (3*\xs,4.2*\ys) --
    (4*\xs,3.6*\ys) -- (5*\xs,3.4*\ys) -- (6*\xs,3.8*\ys) -- (7*\xs,3.5*\ys) --
    (8*\xs,3.6*\ys) -- (9*\xs,7.5*\ys) -- (10*\xs,9.2*\ys);
  \draw[figorange, thick, densely dashed]
    (0*\xs,10.5*\ys) -- (1*\xs,10.0*\ys) -- (2*\xs,10.2*\ys) -- (3*\xs,9.4*\ys) --
    (4*\xs,8.8*\ys) -- (5*\xs,8.2*\ys) -- (6*\xs,6.9*\ys) -- (7*\xs,4.3*\ys) --
    (8*\xs,3.6*\ys) -- (9*\xs,9.0*\ys) -- (10*\xs,10.4*\ys);
  \foreach \t/\v in {0/10.5,1/10.0,2/10.2,3/9.4,4/8.8,5/8.2,6/6.9,7/4.3,8/3.6,9/9.0,10/10.4}
    {\node[fill=figorange, inner sep=0pt, minimum size=3pt] at (\t*\xs, \v*\ys) {};}
  \foreach \t/\v in {0/9.5,1/9.0,2/7.2,3/4.2,4/3.6,5/3.4,6/3.8,7/3.5,8/3.6,9/7.5,10/9.2}
    {\draw[figblue, thick, fill=none] (\t*\xs, \v*\ys) circle (2.2pt);}
  \node[figblue, font=\scriptsize, anchor=north] at (5.5*\xs, 2.9*\ys) {$\xi_1$: inside};
  \node[figorange, font=\scriptsize, anchor=south] at (4.2*\xs, 10.6*\ys) {$\xi_2$: outside};
  \draw[<->, figteal!75!black] (3*\xs, -0.62) -- (8*\xs, -0.62)
    node[midway, below, font=\scriptsize] {$\Pi \cap [8-5,\, 8]$};
\end{scope}
\begin{scope}[xshift=6.6cm]
  \node[anchor=west] at (-0.6, 13.6*\ys) {\textbf{(b)} window collapsed to $\tau = 8$};
  \foreach \t in {1,...,10}{\draw[gridline] (\t*\xs, 0) -- (\t*\xs, 12*\ys);}
  \fill[figteal!16] (7.75*\xs, 0) rectangle (8.25*\xs, 5*\ys);
  \draw[figteal!75!black, thick] (7.75*\xs, 0) rectangle (8.25*\xs, 5*\ys);
  \draw[figteal!75!black, dashed] (0, 5*\ys) -- (10.3*\xs, 5*\ys)
    node[right, font=\scriptsize] {$5$};
  \draw[axis] (0,0) -- (10.6*\xs, 0) node[below right, font=\scriptsize, xshift=-6pt] {$\tau$ (min)};
  \draw[axis] (0,0) -- (0, 12.6*\ys);
  \foreach \t in {0,2,4,6,8,10}{\draw (\t*\xs, 0) -- (\t*\xs, -0.08) node[below, font=\scriptsize] {\t};}
  \foreach \v in {0,5,10}{\draw (0, \v*\ys) -- (-0.08, \v*\ys) node[left, font=\scriptsize] {\v};}
  \draw[figblue!45, thick]
    (0*\xs,9.5*\ys) -- (1*\xs,9.0*\ys) -- (2*\xs,7.2*\ys) -- (3*\xs,4.2*\ys) --
    (4*\xs,3.6*\ys) -- (5*\xs,3.4*\ys) -- (6*\xs,3.8*\ys) -- (7*\xs,3.5*\ys) --
    (8*\xs,3.6*\ys) -- (9*\xs,7.5*\ys) -- (10*\xs,9.2*\ys);
  \draw[figorange!55, thick, densely dashed]
    (0*\xs,10.5*\ys) -- (1*\xs,10.0*\ys) -- (2*\xs,10.2*\ys) -- (3*\xs,9.4*\ys) --
    (4*\xs,8.8*\ys) -- (5*\xs,8.2*\ys) -- (6*\xs,6.9*\ys) -- (7*\xs,4.3*\ys) --
    (8*\xs,3.6*\ys) -- (9*\xs,9.0*\ys) -- (10*\xs,10.4*\ys);
  \node[fill=figorange, inner sep=0pt, minimum size=3pt] at (8*\xs, 3.6*\ys) {};
  \draw[figblue, thick] (8*\xs, 3.6*\ys) circle (2.6pt);
  \node[font=\scriptsize, align=left, anchor=east] at (7.2*\xs, 1.6*\ys)
    {$\xi_1$ and $\xi_2$\\both inside};
\end{scope}
\end{tikzpicture}
\caption{Data properties are evaluated along trajectories. Two batches
$\xi_1$ (solid, open circles) and $\xi_2$ (dashed, squares) are logged once
per minute and have the same flow value, 3.6\,L/min, at $\tau = 8$. (a)~At $\tau = 8$, the left-hand window
$\Box_{[-5,0]}\exists\,\texttt{waterFlow}.[-\infty, 5]$ of S3 is a trace box
that bounds the flow coordinates of all six timestamps $3, \dots, 8$ (shaded):
$\xi_1$ lies in it, $\xi_2$ does not, since its flow exceeds 5\,L/min at
$\tau \in \{3, \dots, 6\}$. (b)~A semantics with time-invariant data values
can constrain only the current measurement, which admits $\xi_2$ as well;
E1 measures the cost of this collapse (Table~\ref{tab:e1}). If both
batches have the same sugar value of 160\,g/L at $\tau = 8$, the body of S3
holds of $\xi_1$ only, yet every geometric model of S3 places both in
$\textsf{MaintenanceNeeded}$ at $\tau = 8$, because the box of a concept
name constrains only the position at its own timestamp
(Proposition~\ref{prop:headbox}); predictions are therefore read from the
rule body.}
\label{fig:trajectory-box}
\end{figure}

\paragraph{Exact denotation.}
The exact denotation $\denot{C}^{\mathcal{I},\tau} \subseteq \Tr$ of a
concept at $\tau \in \Pi$ is defined by
\begin{align*}
  \denot{\top}^{\mathcal{I},\tau} &= \Tr, \qquad \denot{\bot}^{\mathcal{I},\tau} = \emptyset, \qquad
  \denot{A}^{\mathcal{I},\tau} = \{\xi : \xi(\tau) \in \mathbf{B}_A^{\mathcal{I}}(\tau)\}, \\
  \denot{C \sqcap D}^{\mathcal{I},\tau} &= \denot{C}^{\mathcal{I},\tau} \cap \denot{D}^{\mathcal{I},\tau}, \qquad
  \denot{\exists d.[\alpha,\beta]_u}^{\mathcal{I},\tau} = \{\xi : \delta_d^{\mathcal{I}}(\tau,\xi) \in [\alpha,\beta]_u\}, \\
  \denot{\exists r.C}^{\mathcal{I},\tau} &= \{\xi : \exists \eta \in \denot{C}^{\mathcal{I},\tau}.\ (\xi(\tau), \eta(\tau)) \in \mathbf{R}_r^{\mathcal{I}}(\tau)\}, \\
  \denot{\Diamond_I C}^{\mathcal{I},\tau} &= \textstyle\bigcup_{\tau' \in \Pi \cap (\tau+I)} \denot{C}^{\mathcal{I},\tau'}, \qquad
  \denot{\Box_I C}^{\mathcal{I},\tau} = \textstyle\bigcap_{\tau' \in \Pi \cap (\tau+I)} \denot{C}^{\mathcal{I},\tau'},
\end{align*}
with $\bigcap \emptyset = \Tr$. The \emph{surrogate box} is
$\hB_C^{\mathcal{I}}(\tau) := \AABB(\denot{C}^{\mathcal{I},\tau})$, an
over-approximation of the exact denotation; training only ever manipulates
surrogate boxes. Figure~\ref{fig:trajectory-box} shows the denotation of the
window of S3.

\subsection{Losses}
\label{sec:loss}

For trace boxes $\mathbf{B}_C = [\mathbf{m}^C, \mathbf{M}^C]$ and
$\mathbf{B}_D = [\mathbf{m}^D, \mathbf{M}^D]$ the \emph{inclusion loss} is
\[
  \dsub(\mathbf{B}_C, \mathbf{B}_D) =
  \begin{cases}
    0 & \text{if } \mathbf{B}_C = \emptyset,\\
    \rho_\emptyset & \text{if } \mathbf{B}_C \neq \emptyset = \mathbf{B}_D,\\
    \sum_{\kappa} \bigl([m^D_\kappa - m^C_\kappa]_+ + [M^C_\kappa - M^D_\kappa]_+\bigr) & \text{otherwise,}
  \end{cases}
\]
where $\kappa$ ranges over the coordinates $(\tau,k)$ of $\Tr$,
$\rho_\emptyset > 0$ is a constant, $[x]_+ = \max(0,x)$, and a difference
of two equal infinite bounds counts as $0$. Each summand measures how far
$\mathbf{B}_C$ leaks past one face of $\mathbf{B}_D$, and, where it is
finite, its gradient localises the leak to that face.

\begin{lemma}
\label{lem:dsub}
$\dsub(\mathbf{B}_C, \mathbf{B}_D) = 0$ iff $\mathbf{B}_C \subseteq \mathbf{B}_D$.
\end{lemma}

\begin{proof}
If $\mathbf{B}_C = \emptyset$ both sides hold. If $\mathbf{B}_C \neq
\emptyset = \mathbf{B}_D$ both fail. If both are non-empty,
$\mathbf{B}_C \subseteq \mathbf{B}_D$ iff $m^D_\kappa \leq m^C_\kappa$ and
$M^C_\kappa \leq M^D_\kappa$ for all $\kappa$, iff every summand vanishes.
\end{proof}

\paragraph{Infinite bounds.}
A summand is $+\infty$ when an unbounded side of $\mathbf{B}_C$ meets a
finite face of $\mathbf{B}_D$, for instance when a box with the unbounded
side of $[120, +\infty]$ in S1 must fit under a finite upper bound.
Lemma~\ref{lem:dsub} is unaffected, but such a term has no useful gradient.
In training, infinite bounds therefore occur only as fixed parts of the
specification, and only finite bounds are parameters; where a box with
learnable infinite sides is needed, the trace space is restricted to a
compact domain box $[-R, R]^{d \cdot |\Pi|}$. Certification evaluates
$\dsub$ on the original boxes.

The total loss of $\mathcal{K}$ in $\mathcal{I}$ is the sum of the
following non-negative terms, where $\mathrm{dist}$ is the $L^1$ distance of
a point to a closed box (with value $\rho_\emptyset$ for an empty box):
\begin{itemize}[leftmargin=*]
\item $\sum_{\tau \in \Pi} \dsub(\hB_C^{\mathcal{I}}(\tau), \hB_D^{\mathcal{I}}(\tau))$ for every $C \sqsubseteq D \in \mathcal{T}$;
\item $\mathrm{dist}(a^{\mathcal{I}}, \hB_C^{\mathcal{I}}(\tau))$ for every $C(a)@\tau$;
\item $\mathrm{dist}((a^{\mathcal{I}}(\tau), b^{\mathcal{I}}(\tau)), \mathbf{R}_r^{\mathcal{I}}(\tau))$ for every $r(a,b)@\tau$;
\item $|\delta_d^{\mathcal{I}}(\tau, a^{\mathcal{I}}) - \mathrm{conv}_{u \to \mathrm{unit}(d)}(v)|$ for every $d(a,v,u)@\tau$, or a constant $\rho_\bot > 0$ if the value is $\bot$.
\end{itemize}
$\mathcal{I}$ is a \emph{geometric model} of $\mathcal{K}$ iff its total
loss is $0$.

\subsection{The box-closed fragment and exactness}

The surrogate may strictly over-approximate the exact denotation, so for an
inclusion $C \sqsubseteq D$ the chain $\denot{C} \subseteq \hB_C \subseteq
\hB_D \supseteq \denot{D}$ does not close (Section~\ref{sec:counter} gives a
counterexample). We therefore restrict attention to a fragment on which the
surrogate is exact.

\begin{definition}[Coordinate-aligned read-out]
\label{def:coord}
The read-out $\varphi_d$ is \emph{coordinate-aligned} iff for all
$\alpha \leq \beta$ in $\mathbb{R} \cup \{\pm\infty\}$ the preimage
$\{x \in \mathbb{R} : \varphi_d(x) \in [\alpha,\beta]\}$ is a closed
interval, possibly empty or unbounded. A geometric interpretation is
coordinate-aligned iff all its read-outs are.
\end{definition}

Equivalently, the non-$\bot$ domain of $\varphi_d$ is a closed interval
$J_d \subseteq \mathbb{R}$, possibly empty or unbounded, on which $\varphi_d$ is
continuous and monotone, not necessarily strictly: a strict interior
extremum would make some preimage non-convex. The identity, every affine
map with non-zero slope and $\max(0, x)$ qualify; the experiments use the
identity.

\begin{lemma}
\label{lem:slab}
If $\varphi_d$ is coordinate-aligned, then
$\denot{\exists d.[\alpha,\beta]_u}^{\mathcal{I},\tau}$ is a trace box for
all $\alpha \leq \beta$ and $\tau \in \Pi$.
\end{lemma}

\begin{proof}
Points whose read-out is $\bot$ satisfy no data restriction, so the
denotation is $\{\xi : \xi(\tau)_{k_d} \in P\}$ for the preimage $P$ of
$[\alpha,\beta]_u$ under $\varphi_d$. It constrains the single coordinate
$(\tau, k_d)$ of $\Tr$ to the closed interval $P$.
\end{proof}

\begin{remark}
\label{rem:closed}
The condition is also necessary: for a single data restriction the
surrogate constrains the coordinate to the closure of the convex hull of
the preimage, so it is exact iff the preimage is a closed interval. For
$\varphi_d = \log$ on $(0,\infty)$, the preimage of $[-\infty, 0]$ is
$(0,1]$, and Lemma~\ref{lem:exact} fails. For a fixed knowledge base it
suffices that the preimages of the data intervals occurring in it are
closed intervals, which matters for learned non-linear read-outs.
\end{remark}

\begin{definition}[Box-closed]
\label{def:bc}
The box-closed concepts $\Cbc$ are generated by
$C, D ::= \top \mid \bot \mid A \mid C \sqcap D \mid \Box_I C \mid
\exists d.[\alpha,\beta]_u$. An inclusion $C \sqsubseteq D$ is box-closed
iff $C, D \in \Cbc$; a concept assertion is
box-closed iff its concept is; a knowledge base is box-closed iff all its
inclusions and concept assertions are. Role and data assertions are
unrestricted.
\end{definition}

\begin{lemma}[Box exactness]
\label{lem:exact}
Let $\mathcal{I}$ be coordinate-aligned. For every $C \in \Cbc$ and
$\tau \in \Pi$, $\denot{C}^{\mathcal{I},\tau}$ is a trace box, and hence
$\hB_C^{\mathcal{I}}(\tau) = \denot{C}^{\mathcal{I},\tau}$.
\end{lemma}

\begin{proof}
By induction on $C$. $\top$ denotes $\Tr$ and $\bot$ the empty box.
$\denot{A}^{\mathcal{I},\tau}$ is the trace box whose component at $\tau$ is
$\mathbf{B}_A^{\mathcal{I}}(\tau)$ and whose other components are
$\mathbb{R}^d$. Intersections of trace boxes are trace boxes, which covers
$\sqcap$ and, since $\Pi \cap (\tau+I)$ is finite, $\Box_I$ (an empty window
gives $\Tr$). Data restrictions are covered by Lemma~\ref{lem:slab}.
\end{proof}

\begin{corollary}
\label{cor:bc-exact}
For coordinate-aligned $\mathcal{I}$, a box-closed inclusion
$C \sqsubseteq D$ and every $\tau$,
$\hB_C^{\mathcal{I}}(\tau) \subseteq \hB_D^{\mathcal{I}}(\tau)$ iff
$\denot{C}^{\mathcal{I},\tau} \subseteq \denot{D}^{\mathcal{I},\tau}$.
\end{corollary}

\paragraph{Dimensioning and changes of basis.}
Lemma~\ref{lem:exact} does not need distinct data properties to read
distinct coordinates; the results that do say so, and then $d \geq
|\ND(\mathcal{K})|$. All statements hold in coordinates $y =
W^{-1}\xi(\tau)$ for a fixed invertible $W$ if read-outs and boxes are
expressed in $y$; only a read-out off the axes of the boxes breaks
Lemma~\ref{lem:slab}.

\section{Zero-Loss Soundness}
\label{sec:soundness}

\begin{definition}[Induced classical interpretation]
\label{def:induced}
For a geometric interpretation $\mathcal{I}$ let $\mathcal{J}_{\mathcal{I}}$
be the classical interpretation with domain $\Tr$ and
\begin{align*}
  A^{\mathcal{J}_{\mathcal{I}}}(\tau) &:= \denot{A}^{\mathcal{I},\tau}, &
  r^{\mathcal{J}_{\mathcal{I}}}(\tau) &:= \{(\xi,\eta) : (\xi(\tau),\eta(\tau)) \in \mathbf{R}_r^{\mathcal{I}}(\tau)\}, \\
  \delta_d^{\mathcal{J}_{\mathcal{I}}} &:= \delta_d^{\mathcal{I}}, &
  a^{\mathcal{J}_{\mathcal{I}}} &:= a^{\mathcal{I}}.
\end{align*}
\end{definition}

\begin{lemma}
\label{lem:star}
For every \TOmegaEL\ concept $C$ and every $\tau \in \Pi$,
$C^{\mathcal{J}_{\mathcal{I}}}(\tau) = \denot{C}^{\mathcal{I},\tau}$.
\end{lemma}

\begin{proof}
By induction on $C$; the clauses of the classical semantics and of the
exact denotation coincide once concept names, roles and data are read as in
Definition~\ref{def:induced}.
\end{proof}

\begin{theorem}[Zero-loss soundness]
\label{thm:soundness}
Let $\mathcal{K}$ be a box-closed \TOmegaEL\ knowledge base and $\mathcal{I}$
a coordinate-aligned geometric interpretation. If
the total loss of $\mathcal{K}$ in $\mathcal{I}$ is $0$, then
$\mathcal{J}_{\mathcal{I}} \models \mathcal{K}$.
\end{theorem}

\begin{proof}
Let $C \in \Cbc$. By Lemmas~\ref{lem:star} and~\ref{lem:exact},
\[
  C^{\mathcal{J}_{\mathcal{I}}}(\tau) = \denot{C}^{\mathcal{I},\tau} = \hB_C^{\mathcal{I}}(\tau)
  \qquad \text{for every } \tau \in \Pi. \qquad (\ast)
\]
\emph{Inclusions.} Zero loss gives
$\dsub(\hB_C^{\mathcal{I}}(\tau), \hB_D^{\mathcal{I}}(\tau)) = 0$, hence
$\hB_C^{\mathcal{I}}(\tau) \subseteq \hB_D^{\mathcal{I}}(\tau)$ by
Lemma~\ref{lem:dsub}, hence
$C^{\mathcal{J}_{\mathcal{I}}}(\tau) \subseteq D^{\mathcal{J}_{\mathcal{I}}}(\tau)$
by~($\ast$).
\emph{Concept assertions.} $\mathrm{dist}(a^{\mathcal{I}},
\hB_C^{\mathcal{I}}(\tau)) = 0$ means $a^{\mathcal{I}} \in
\hB_C^{\mathcal{I}}(\tau)$ because the box is closed (and non-empty, since
the distance to the empty box is $\rho_\emptyset > 0$); by~($\ast$),
$a^{\mathcal{J}_{\mathcal{I}}} \in C^{\mathcal{J}_{\mathcal{I}}}(\tau)$.
\emph{Role and data assertions} follow directly from the definitions of
their losses and of $\mathcal{J}_{\mathcal{I}}$.
\end{proof}

The argument is pointwise in $\tau$ and treats $\delta_d^{\mathcal{I}}$ as
a given function, so it applies equally to materialised data and to data
produced by mappings, as in ontology-based data
access~\citep{calvanese2017ontop, xiao2018obda, kalayci2019}.
Specifications S1, S3 and K are box-closed; S2 is not. The theorem concerns
exactly zero loss; Remark~\ref{rem:small-loss} shows that a small positive
loss certifies nothing.
\citet[Theorem~6]{hernandez2026ltel} prove the analogous statement for
$\mathrm{LTEL}^+$. Their normal form excludes $\Box$ on the left-hand side,
where it is an exact intersection of boxes here, as well as $\bot$ and
concrete domains.

\subsection{Diamonds: why bounding boxes fail and how witnesses help}
\label{sec:counter}

\paragraph{Counterexample.}
Allowing $\Diamond_I$ on the right-hand side with the plain bounding-box
loss is unsound, as \citet[Proposition~9]{hernandez2026ltel} also observe
for their setting. In the trace space let $d = 2$, $\Pi = \{0, 1, 2\}$, $I = [0,2]$,
$\mathbf{B}_A(0) = [1.4, 1.6]^2$, $\mathbf{B}_A(1) = \mathbf{B}_A(2) =
\emptyset$, $\mathbf{B}_B(0) = [0,1]^2$, $\mathbf{B}_B(1) = \emptyset$,
$\mathbf{B}_B(2) = [2,3]^2$, and consider $A \sqsubseteq \Diamond_{[0,2]} B$,
so that only $\tau = 0$ matters and the naive loss vanishes on the whole
trace. At $\tau = 0$,
$\denot{\Diamond_{[0,2]}B}^{\mathcal{I},0}$ is the union of the trajectories
with $\xi(0) \in [0,1]^2$ and those with $\xi(2) \in [2,3]^2$. Each of the two
sets is unbounded in the coordinates of the other timestamp, so their
bounding box is all of $\Tr$ and the inclusion loss is $0$. Yet the
trajectory with $\xi(0) = (1.5, 1.5)$ and $\xi(2) = (10,10)$ belongs to
$\denot{A}^{\mathcal{I},0}$ and to neither set, so
$\mathcal{J}_{\mathcal{I}} \not\models A \sqsubseteq \Diamond_{[0,2]}B$. In the trace space
the over-approximation is even coarser than in a time-invariant embedding,
because unions over different timestamps live in different coordinates.

\paragraph{Witness-based losses.}
For $C \sqsubseteq \Diamond_I D$ with $C, D \in \Cbc$ we use the
\emph{min-over-witnesses} loss
\begin{equation}
  \mathcal{L}^{\Diamond}(C \sqsubseteq \Diamond_I D)(\tau) :=
  \min_{\tau' \in \Pi \cap (\tau+I)} \dsub\bigl(\hB_C^{\mathcal{I}}(\tau), \hB_D^{\mathcal{I}}(\tau')\bigr),
  \label{eq:minwit}
\end{equation}
with $\min \emptyset := \dsub(\hB_C^{\mathcal{I}}(\tau), \emptyset)$, and for
$C \sqcap \Diamond_I B \sqsubseteq E$ with $C, B, E \in \Cbc$ the
\emph{max-over-witnesses} loss
\begin{equation}
  \mathcal{L}^{\Diamond\text{-LHS}}(C \sqcap \Diamond_I B \sqsubseteq E)(\tau) :=
  \max_{\tau' \in \Pi \cap (\tau+I)} \dsub\bigl(\hB_C^{\mathcal{I}}(\tau) \cap \hB_B^{\mathcal{I}}(\tau'), \hB_E^{\mathcal{I}}(\tau)\bigr),
  \label{eq:maxwit}
\end{equation}
with $\max \emptyset := 0$. The second test is the compilation into one
containment per witness that \citet[Lemma~4]{hernandez2026ltel} use for
eventualities on the left; the first has no counterpart there, since
right-hand eventualities are excluded. In a knowledge base that mixes axiom types, the
matching witness loss replaces the inclusion term of
Section~\ref{sec:loss} for each axiom with a diamond, and the other axioms
keep it. On the left-hand side the maximum is a computable zero test rather
than a necessity: $S \subseteq T$ iff $\mathrm{AABB}(S) \subseteq T$ for
any closed box $T$, so a loss on the bounding box of the whole left-hand
side would also be exact at zero. What matters is that the hull is taken
after the intersection with $C$, since in general $\mathrm{AABB}(C \cap U)
\neq C \cap \mathrm{AABB}(U)$; for positive values the maximum and the loss
of the joint hull can differ.

\begin{theorem}[Min-over-witnesses soundness]
\label{thm:minwit}
Let $C, D \in \Cbc$ and $\mathcal{I}$ coordinate-aligned. If
$\mathcal{L}^{\Diamond}(C \sqsubseteq \Diamond_I D)(\tau) = 0$ for all
$\tau \in \Pi$, then $\mathcal{J}_{\mathcal{I}} \models C \sqsubseteq \Diamond_I D$.
\end{theorem}

\begin{proof}
Fix $\tau$. If $\hB_C^{\mathcal{I}}(\tau) = \emptyset$, then
$C^{\mathcal{J}_{\mathcal{I}}}(\tau) = \emptyset$ by~($\ast$). Otherwise the
window is non-empty (else the loss is $\rho_\emptyset$) and some witness
$\tau^*$ satisfies $\hB_C^{\mathcal{I}}(\tau) \subseteq
\hB_D^{\mathcal{I}}(\tau^*)$. By~($\ast$), $C^{\mathcal{J}_{\mathcal{I}}}(\tau)
\subseteq D^{\mathcal{J}_{\mathcal{I}}}(\tau^*) \subseteq (\Diamond_I
D)^{\mathcal{J}_{\mathcal{I}}}(\tau)$.
\end{proof}

\begin{theorem}[Max-over-witnesses soundness]
\label{thm:maxwit}
Let $C, B, E \in \Cbc$ and $\mathcal{I}$ coordinate-aligned. If
$\mathcal{L}^{\Diamond\text{-LHS}}(C \sqcap \Diamond_I B \sqsubseteq E)(\tau) = 0$
for all $\tau \in \Pi$, then $\mathcal{J}_{\mathcal{I}} \models C \sqcap
\Diamond_I B \sqsubseteq E$.
\end{theorem}

\begin{proof}
Let $x \in (C \sqcap \Diamond_I B)^{\mathcal{J}_{\mathcal{I}}}(\tau)$. Then
$x \in C^{\mathcal{J}_{\mathcal{I}}}(\tau)$ and $x \in
B^{\mathcal{J}_{\mathcal{I}}}(\tau^*)$ for some $\tau^* \in \Pi \cap (\tau+I)$,
so $x \in \hB_C^{\mathcal{I}}(\tau) \cap \hB_B^{\mathcal{I}}(\tau^*)$
by~($\ast$). The maximum vanishes, so in particular the term for $\tau^*$
does, and $x \in \hB_E^{\mathcal{I}}(\tau) = E^{\mathcal{J}_{\mathcal{I}}}(\tau)$.
\end{proof}

The two zero tests differ in strength. For the left-hand diamond the test
is exact; for the right-hand diamond a common witness is sufficient but not
necessary, unless the concept under the diamond only looks at its own
timestamp. Call a concept \emph{local} if it is built from $\top$, concept
names, data restrictions and $\sqcap$; its denotation at $\tau'$ has the form
$\pi_{\tau'}^{-1}(Y)$.

\begin{proposition}[Converses]
\label{prop:converse}
Let $C, B, D, E \in \Cbc$ and $\mathcal{I}$ coordinate-aligned.
\begin{enumerate}[label=(\alph*), leftmargin=*]
\item $\mathcal{L}^{\Diamond\text{-LHS}}(C \sqcap \Diamond_I B \sqsubseteq
  E)(\tau) = 0$ for all $\tau$ iff $\mathcal{J}_{\mathcal{I}} \models
  C \sqcap \Diamond_I B \sqsubseteq E$.
\item If $D$ is local, then $\mathcal{L}^{\Diamond}(C \sqsubseteq
  \Diamond_I D)(\tau) = 0$ for all $\tau$ iff $\mathcal{J}_{\mathcal{I}}
  \models C \sqsubseteq \Diamond_I D$.
\item Without locality the converse of Theorem~\ref{thm:minwit} fails: for
  $d = 1$, $\Pi = \{0,1\}$, $I = [0,1]$, $\mathbf{B}_C(0) = [0,2]$,
  $\mathbf{B}_C(1) = \emptyset$, $D = B \sqcap \Box_{[-1,-1]}E$,
  $\mathbf{B}_B(0) = [0,1]$, $\mathbf{B}_B(1) = \mathbb{R}$ and
  $\mathbf{B}_E(0) = [1,2]$, the interpretation satisfies
  $C \sqsubseteq \Diamond_I D$ classically, but the loss at $\tau = 0$ is
  positive.
\end{enumerate}
\end{proposition}

\begin{proof}
(a) Theorem~\ref{thm:maxwit} gives one direction. Conversely, for every
witness $\tau'$, $\hB_C^{\mathcal{I}}(\tau) \cap \hB_B^{\mathcal{I}}(\tau') =
C^{\mathcal{J}_{\mathcal{I}}}(\tau) \cap B^{\mathcal{J}_{\mathcal{I}}}(\tau')
\subseteq E^{\mathcal{J}_{\mathcal{I}}}(\tau) = \hB_E^{\mathcal{I}}(\tau)$
by~($\ast$), so every term of the maximum vanishes by Lemma~\ref{lem:dsub}.
Parts (b) and (c) are proved in Appendix~\ref{app:proofs-faith}.
\end{proof}

The maximum is the correct polarity for a diamond on the left, since the
inclusion must hold for \emph{every} witness timestamp; the event-triggered
pattern $\Diamond_I B \sqsubseteq E$ of Section~\ref{sec:running} is the case
$C = \top$. Theorems~\ref{thm:soundness}, \ref{thm:minwit}
and~\ref{thm:maxwit} follow one pattern: box-closed constructors are
identified with their bounding boxes, positive occurrences of $\Diamond_I$
are discharged by one witness, and negative occurrences by all witnesses. For training, the minimum and
maximum may be replaced by log-sum-exp relaxations; certification always
evaluates the hard losses~\eqref{eq:minwit} and~\eqref{eq:maxwit}.

All three results refer to the same induced interpretation and are proved
axiom by axiom, so they combine.

\begin{corollary}[Mixed knowledge bases]
\label{cor:mixed}
Let $\mathcal{K}$ consist of box-closed inclusions and assertions, of
inclusions $C \sqsubseteq \Diamond_I D$ and $C \sqcap \Diamond_I B
\sqsubseteq E$ with $C, B, D, E \in \Cbc$, and of role and data
assertions, and let $\mathcal{I}$ be coordinate-aligned. If every box-closed inclusion and every assertion
has loss $0$, every inclusion $C \sqsubseteq \Diamond_I D$ has
min-over-witnesses loss~\eqref{eq:minwit} $0$ and every inclusion $C \sqcap
\Diamond_I B \sqsubseteq E$ has max-over-witnesses loss~\eqref{eq:maxwit}
$0$ at every $\tau \in \Pi$, then $\mathcal{J}_{\mathcal{I}} \models
\mathcal{K}$.
\end{corollary}

This follows axiom by axiom from the proof of Theorem~\ref{thm:soundness}
and from Theorems~\ref{thm:minwit} and~\ref{thm:maxwit}. The corollary covers
$\Diamond_I$ exactly in these two positions, not nested or under $\Box_I$.

\paragraph{Existential restrictions.}
Unlike $\Diamond_I$, an existential restriction does not leave the box
shape. A role box is a product $\mathbf{R}_r^{\mathcal{I}}(\tau) = U \times V$
of two boxes of $\mathbb{R}^d$, so for every concept $C$
\[
  \denot{\exists r.C}^{\mathcal{I},\tau} =
  \begin{cases}
    \pi_\tau^{-1}(U) & \text{if } V \cap \pi_\tau(\denot{C}^{\mathcal{I},\tau}) \neq \emptyset,\\
    \emptyset & \text{otherwise,}
  \end{cases}
\]
which is a trace box. Lemma~\ref{lem:exact} and Theorem~\ref{thm:soundness}
therefore extend to the fragment with $\exists r.C$ on either side. We
nevertheless keep roles out of $\Cbc$: the induced role relations are
rectangular at each timestamp, since $(\xi,\eta), (\xi',\eta') \in
r^{\mathcal{J}_{\mathcal{I}}}(\tau)$ implies $(\xi,\eta') \in
r^{\mathcal{J}_{\mathcal{I}}}(\tau)$, which classical models need not be,
and the results of
Sections~\ref{sec:faith}--\ref{sec:complexity} are stated for the
role-free fragment.

\section{The Limits of Faithfulness}
\label{sec:faith}

Soundness says that a geometric model is a classical model. The converse,
\emph{faithfulness}, asks whether every classically satisfiable knowledge
base has a geometric model. We call a knowledge base \emph{geometrically
satisfiable} if it has a coordinate-aligned geometric model of some
dimension $d$. This section
recalls why faithfulness fails for a combinatorial reason that no choice of
dimension can repair, shows that this reason is not the only one, that the
trace space adds a temporal
reason, and which classifications a single rule or program forces.
Section~\ref{sec:measured} then answers the general questions.
In the terminology of \citet{bourgaux2024kr}, Theorem~\ref{thm:soundness}
is soundness with respect to the loss and Proposition~\ref{thm:faithful} a completeness result, the
latter for a syntactic class only; Section~\ref{sec:faith-mm} concerns
the ability of geometric models to agree with the least model on named
atomic concept assertions, a restricted form of strong
faithfulness~\citep{oezcep2020, bourgaux2024kr}.

\subsection{The Helly obstruction}

\begin{lemma}[Helly property of boxes]
\label{lem:helly}
If finitely many axis-aligned boxes of $\mathbb{R}^N$ intersect pairwise,
they have a common point.
\end{lemma}

\begin{proof}
Project onto a coordinate. Pairwise intersecting closed intervals
$[m_j, M_j]$ satisfy $m_j \leq M_l$ for all $j, l$, hence
$\max_j m_j \leq \min_l M_l$, and every point between these values lies in
all intervals. The product of the common points of all coordinates is a
common point of the boxes.
\end{proof}

Lemma~\ref{lem:helly} states that axis-aligned boxes have Helly number
two~\citep{danzer1963}. \citet{leemhuis2025nesy, leemhuis2026nai} show
that box semantics of description logic knowledge bases inherits this Helly
property and derive from it limits of expressivity and of faithfulness for
atemporal box embeddings; \citet{federico2026multibox} use the same kind of
example to motivate unions of boxes. Theorem~\ref{thm:helly} is the special
case of their observation for our syntax, which we restate because the trace
space inherits it unchanged for every $d$ and every $\Pi$ and because the
temporal obstructions below build on it.

\begin{theorem}[Helly obstruction, after \citet{leemhuis2025nesy}]
\label{thm:helly}
Let $\Pi = \{0\}$ and let $\mathcal{K}_\bot$ consist of the inclusion
$A_1 \sqcap A_2 \sqcap A_3 \sqsubseteq \bot$ and the assertions
$A_1(a)@0$, $A_2(a)@0$, $A_2(b)@0$, $A_3(b)@0$, $A_1(c)@0$, $A_3(c)@0$.
Then $\mathcal{K}_\bot$ is box-closed and classically satisfiable, but in
every dimension $d \geq 1$ every geometric interpretation has positive total
loss; in particular $\mathcal{K}_\bot$ has no geometric model.
\end{theorem}

\begin{proof}
The classical interpretation with domain $\{a,b,c\}$,
$A_1 = \{a,c\}$, $A_2 = \{a,b\}$, $A_3 = \{b,c\}$ is a model. Let
$\mathcal{I}$ be a geometric interpretation. If its assertion loss is
positive there is nothing to show, so assume it is $0$.
Then $a^{\mathcal{I}} \in \hB_{A_1}(0) \cap \hB_{A_2}(0)$, $b^{\mathcal{I}}
\in \hB_{A_2}(0) \cap \hB_{A_3}(0)$ and $c^{\mathcal{I}} \in \hB_{A_1}(0) \cap
\hB_{A_3}(0)$, so the three boxes intersect pairwise. By
Lemma~\ref{lem:helly} they have a common point, so $\hB_{A_1 \sqcap A_2
\sqcap A_3}(0) \neq \emptyset$, while $\hB_\bot(0) = \emptyset$, and the
inclusion contributes $\rho_\emptyset$.
\end{proof}

\begin{remark}[Small positive loss]
\label{rem:small-loss}
The loss in Theorem~\ref{thm:helly} is positive but not bounded away from
zero. With $d = 1$, $\mathbf{B}_{A_1}(0) = [0,1]$, $\mathbf{B}_{A_2}(0) =
[1+\varepsilon, 2]$, $\mathbf{B}_{A_3}(0) = \mathbb{R}$ and $a, b, c$ at $1$,
$1.5$ and $0.5$, all terms vanish except the distance $\varepsilon$ of $a$
from $\mathbf{B}_{A_2}(0)$. The same boxes give loss $\varepsilon$ for the
classically unsatisfiable knowledge base $\{A_1 \sqcap A_2 \sqsubseteq
\bot,\ A_1(a)@0,\ A_2(a)@0\}$. A small positive loss therefore certifies
neither a geometric nor a classical model.
\end{remark}

One might hope to avoid the obstruction by banning $\bot$. Data restrictions
re-introduce it.

\begin{proposition}[Emptiness through data]
\label{prop:slab}
Replace the inclusion of $\mathcal{K}_\bot$ by the two box-closed inclusions
$A_1 \sqcap A_2 \sqcap A_3 \sqsubseteq \exists d.[0,1]_u$ and
$A_1 \sqcap A_2 \sqcap A_3 \sqsubseteq \exists d.[2,3]_u$. The resulting
knowledge base $\mathcal{K}_{d}$ contains no $\bot$ and is classically
satisfiable, but has no coordinate-aligned geometric model in any dimension.
\end{proposition}

\begin{proof}
The classical model of Theorem~\ref{thm:helly} satisfies both inclusions
vacuously. In a coordinate-aligned interpretation of zero loss, the
assertions force a non-empty triple intersection as before; by
Corollary~\ref{cor:bc-exact} it is contained in both data slabs at
coordinate $(0, k_d)$. Since $\varphi_d$ is a function, the preimages of the
disjoint sets $[0,1]$ and $[2,3]$ are disjoint, so the triple intersection is
empty, a contradiction.
\end{proof}

In the trace space a single data restriction suffices, because a concept
name constrains only its own timestamp.

\begin{proposition}[Emptiness through locality]
\label{prop:local-empty}
Let $\Pi = \{0, 1\}$, $u = \mathrm{unit}(d)$, and let
$\mathcal{K}_{\mathrm{loc}}$ consist of $A \sqsubseteq
\Box_{[-1,0]}\exists d.[0,0]_u$ and the assertions $A(a)@1$, $d(a,0,u)@0$,
$d(a,0,u)@1$, $d(c,1,u)@0$ and $d(c,1,u)@1$. Then $\mathcal{K}_{\mathrm{loc}}$
is box-closed, contains no $\bot$ and a single data restriction, and is
classically satisfiable, but has no coordinate-aligned geometric model in
any dimension.
\end{proposition}

\begin{proof}
Interpreting $A$ as $\{a\}$ at both timestamps with the asserted values
gives a classical model. Let $\mathcal{I}$ be a coordinate-aligned geometric
model and $k = k_d$. The data assertions for $c$ place $c^{\mathcal{I}}(0)_k$
outside the preimage $P$ of $[0,0]_u$, so $P \neq \mathbb{R}$. The box
$\mathbf{B}_A^{\mathcal{I}}(1)$ contains $a^{\mathcal{I}}(1)$, so
$\denot{A}^{\mathcal{I},1} = \{\xi : \xi(1) \in \mathbf{B}_A^{\mathcal{I}}(1)\}$
is non-empty and leaves $\xi(0)$ unconstrained. Zero loss on the inclusion
gives $\denot{A}^{\mathcal{I},1} \subseteq \{\xi : \xi(0)_k \in P\}$ by
Corollary~\ref{cor:bc-exact}, which is impossible.
\end{proof}

The obstruction is not specific to three concepts: any knowledge base that
forces some intersection $\hB_{C_1} \cap \dots \cap \hB_{C_k}$ to be empty
while the assertions force all pairwise intersections to be inhabited is
affected, regardless of $d$. Like Proposition~\ref{prop:local-empty}, it
explains why the remedy cannot be a larger embedding dimension.

\paragraph{The Helly property is not sufficient.}
\citet{leemhuis2026nai} call an ontology \emph{Helly-satisfiable} if it has
a classical model in which any three pairwise intersecting definable
concepts have a common element; this then holds for all finite families of
definable concepts. Helly-satisfiability is necessary for a box model. Whether it is
sufficient is stated there as an open question. It is not.

\begin{proposition}[Median obstruction]
\label{prop:median}
Let $\Pi = \{0\}$ and let $\mathcal{K}_{\mathrm{med}}$ consist, for $1 \leq
i < j \leq 3$, of the inclusions $N_i \sqcap N_j \sqsubseteq Z_1$ and $P_i
\sqcap P_j \sqsubseteq Z_2$, of $Z_1 \sqcap Z_2 \sqsubseteq \bot$, and, for
$i = 1, 2, 3$, of the assertions $N_i(a_i)@0$, $N_i(z)@0$, $P_i(a_i)@0$ and
$P_i(w)@0$. Then $\mathcal{K}_{\mathrm{med}}$ is Helly-satisfiable but has no
geometric model in any dimension.
\end{proposition}

\begin{proof}
\emph{Helly-satisfiable.} Take the domain $\{a_1, a_2, a_3, z, w\}$ with $N_i
= \{a_i, z\}$, $P_i = \{a_i, w\}$, $Z_1 = \{z\}$, $Z_2 = \{w\}$ and all roles
empty. This is a model. Its definable sets, nominals included, are
$\emptyset$, the domain, the singletons and the six two-element sets $N_i,
P_i$. Consider a pairwise intersecting family of them, without the domain,
which never affects the intersection. If the family contains a singleton, its element is common to
all members. Otherwise the members are pairwise intersecting edges of the
bipartite graph between $\{a_1, a_2, a_3\}$ and $\{z, w\}$. Pairwise
intersecting edges of a graph share a vertex or form a triangle, and a
bipartite graph has no triangle.

\emph{No geometric model.} Suppose there is one of dimension $d$. We write
$x_k$ for coordinate $k$ of the position of $x$ at time $0$. Let $m \in
\mathbb{R}^d$ be the coordinatewise median of $a_1, a_2, a_3$, and fix a
coordinate $k$. If $z_k \leq m_k$, two of the three individuals, say $a_i$
and $a_j$, have $k$-th coordinate at least $m_k$, so the $k$-th intervals of
the boxes of $N_i$ and $N_j$ both contain $[z_k, m_k]$. The case $z_k \geq m_k$ is symmetric.
The box of $N_i \sqcap N_j$ is non-empty, as it contains the position of $z$, so its
$k$-th interval, and with it that of $\mathbf{B}_{Z_1}(0)$, contains $m_k$.
This holds for every $k$, hence $m \in \mathbf{B}_{Z_1}(0)$. The same
argument with $w$ gives $m \in \mathbf{B}_{Z_2}(0)$, which contradicts the
last inclusion.
\end{proof}

The second part uses only that a box is a product of intervals, closed or
not, and that conjunction is intersection, so it applies to the box
semantics of \citet{leemhuis2026nai} as well.
Section~\ref{sec:asserted} shows that box representability is \NP-hard
already for ontologies of this shape.

\subsection{Satisfiability without emptiness constraints}

Theorem~\ref{thm:helly} and Propositions~\ref{prop:slab},
\ref{prop:local-empty} and~\ref{prop:median} use an inclusion whose right-hand side can be
empty or can restrict a measurement. Without such inclusions, satisfiability
is preserved.

\begin{definition}[Emptiness-free]
\label{def:ef}
A box-closed knowledge base is \emph{emptiness-free} iff (i) $\bot$ occurs
neither on the right-hand side of an inclusion nor in a concept
assertion, and (ii) no data restriction occurs on the right-hand side of an
inclusion.
\end{definition}

Rule-style specifications whose data restrictions occur in the condition
part, such as S1, S3 and K, are emptiness-free; the definitional converse
$\textsf{HighSugarState} \sqsubseteq \exists\,\texttt{avgSugar}.[120,+\infty]$
is not.

\begin{proposition}[Completeness on the emptiness-free fragment]
\label{thm:faithful}
Let $\mathcal{K}$ be an emptiness-free box-closed knowledge base and let
$d \geq \max\{1, |\ND(\mathcal{K})|\}$, with pairwise distinct coordinates $k_d$ and
read-outs $\varphi_d$ that are increasing bijections of $\mathbb{R}$ (for
example the identity). If $\mathcal{K}$ is classically satisfiable, then
$\mathcal{K}$ has a coordinate-aligned geometric model of dimension $d$.
\end{proposition}

\begin{proof}[Proof idea]
Set every concept and role box to the whole space and place each individual at
the read-out preimages of its values in a classical model. Emptiness-freeness
makes every right-hand side the whole trace space, and the distinct coordinates
keep data constraints apart
(Appendix~\ref{app:proofs-faith}).
\end{proof}

The proof shows how little the statement says: on this fragment the TBox
plays no role for satisfiability, so satisfiability is not the informative
question. \citet[Remark~11]{hernandez2026ltel} make the same point for
fragments without $\bot$. The informative question is which assertions the
models share, and we turn to it now.
Proposition~\ref{thm:faithful} is a sufficient condition for a syntactic class,
not a characterisation of the knowledge bases that have geometric models.
It is sharp with respect to the two features of Definition~\ref{def:ef}:
dropping condition~(i) admits Theorem~\ref{thm:helly}, and dropping
condition~(ii), even for a single data restriction,
Proposition~\ref{prop:local-empty}.

\subsection{Least local boxes and positive programs}
\label{sec:faith-least}

Soundness says that a calibrated geometric model is a classical model. It
does not say which classifications the model adds to its rule bodies. The
source of such additions is that a concept name is a \emph{state
predicate}: its box at $\tau$ constrains only the position $\xi(\tau)$.

\begin{lemma}[Locality]
\label{lem:locality}
Let $C \sqsubseteq A$ be a box-closed inclusion with $A \in \NC$, let
$\mathcal{I}$ be coordinate-aligned with zero loss on it, and let
$\tau \in \Pi$. Then $\pi_\tau(\denot{C}^{\mathcal{I},\tau}) \subseteq
\mathbf{B}_A^{\mathcal{I}}(\tau)$.
\end{lemma}

\begin{proof}
By Lemma~\ref{lem:dsub} and Corollary~\ref{cor:bc-exact},
$\denot{C}^{\mathcal{I},\tau} \subseteq \denot{A}^{\mathcal{I},\tau} = \{\xi :
\xi(\tau) \in \mathbf{B}_A^{\mathcal{I}}(\tau)\}$, and applying $\pi_\tau$ to
both sides gives the claim.
\end{proof}

Lemma~\ref{lem:locality} determines the smallest box that a concept name
can receive. The underlying fact is purely geometric.

\begin{lemma}[Least local box]
\label{lem:leastbox}
Let $S \subseteq \Tr$ and $\tau \in \Pi$ be fixed. Among all axis-aligned
boxes $\mathbf{B} \subseteq \mathbb{R}^d$ with $S \subseteq
\pi_\tau^{-1}(\mathbf{B})$, the unique least one under inclusion is
$\mathbf{B}^\ast = \AABB(\pi_\tau(S))$, the empty box if $S = \emptyset$. Its
excess $E = \pi_\tau^{-1}(\mathbf{B}^\ast) \setminus S$ is empty iff
(i)~$S = \pi_\tau^{-1}(\pi_\tau(S))$, that is, $S$ is saturated under
equality of the position at $\tau$, and (ii)~$\pi_\tau(S)$ is itself an
axis-aligned box.
\end{lemma}

\begin{proof}
$S \subseteq \pi_\tau^{-1}(\mathbf{B})$ iff $\pi_\tau(S) \subseteq \mathbf{B}$,
and a box contains a set iff it contains its bounding box, which is a box.
Always $S \subseteq \pi_\tau^{-1}(\pi_\tau(S)) \subseteq
\pi_\tau^{-1}(\mathbf{B}^\ast)$, and since $\pi_\tau$ is onto, both inclusions
are equalities iff (i) and (ii) hold.
\end{proof}

Applied to a concept name $A$, $S$ is any set of trajectories that
$\denot{A}^{\mathcal{I},\tau}$ is known to contain. Rule heads provide such
sets. For $A$ and $\tau$, let $S_\tau$ be the union of
$\denot{C}^{\mathcal{I},\tau}$ over the box-closed inclusions $C
\sqsubseteq D$ of $\mathcal{K}$ in which $A$ is a conjunct of $D$, and of
$\denot{C \sqcap \Diamond_I B}^{\mathcal{I},\tau} =
\bigcup_{\tau'} \bigl(\denot{C}^{\mathcal{I},\tau} \cap
\denot{B}^{\mathcal{I},\tau'}\bigr)$ over the inclusions $C \sqcap
\Diamond_I B \sqsubseteq D$ of Theorem~\ref{thm:maxwit} with $A$ a conjunct of
$D$. Then $S_\tau$ depends on $\mathcal{I}$ only through the symbols of the
bodies, and we write $\mathbf{B}^\ast_\tau$ and $E_\tau$ as in
Lemma~\ref{lem:leastbox}.

\begin{proposition}[Smallest head box]
\label{prop:headbox}
Let $\mathcal{I}$ be coordinate-aligned with zero loss on these inclusions.
Then $\mathbf{B}_A^{\mathcal{I}}(\tau) \supseteq \mathbf{B}^\ast_\tau$, hence
$\denot{A}^{\mathcal{I},\tau} \supseteq S_\tau \cup E_\tau$.
\end{proposition}

\begin{proof}
For a box-closed inclusion, zero loss gives $\denot{C}^{\mathcal{I},\tau}
\subseteq \denot{D}^{\mathcal{I},\tau} \subseteq \denot{A}^{\mathcal{I},\tau}$
by Corollary~\ref{cor:bc-exact}; for a left-hand diamond, it gives
the same inclusion by Proposition~\ref{prop:converse}(a). So $S_\tau
\subseteq \pi_\tau^{-1}(\mathbf{B}_A^{\mathcal{I}}(\tau))$, and
Lemma~\ref{lem:leastbox} applies.
\end{proof}

The bound is relative to the chosen rule bodies: other axioms can force a
larger box (with $\Pi = \{0,1\}$, $P(a)@0$ and $P \sqsubseteq
\Box_{[1,1]}A$, the set $S_1$ is empty although every model satisfies
$A(a)@1$), and a trajectory in $E_\tau$ is unjustified only if no other
rule or fact derives $A$ for it. Condition~(i) of Lemma~\ref{lem:leastbox}
can fail when a body mentions other timestamps, as the window of S3 and the
diamond of S2 do; condition~(ii) when the projection is not a box, as for
two disjoint data intervals or several bodies with a common head. For S2
with a non-empty box for \textsf{PressureDrop}, the least head box is
\[
  \mathbf{B}^\ast_{\mathrm{Off}}(0) = \mathbf{B}_{\mathrm{High}}(0) \cap
  \mathbf{B}_{\mathrm{PD}}(0),
  \qquad
  \mathbf{B}^\ast_{\mathrm{Off}}(\tau) = \mathbf{B}_{\mathrm{High}}(\tau)
  \quad (\tau \geq 1),
\]
because from minute~1 on an earlier witness can satisfy the pressure
condition whatever the current pressure.

The two conditions of Lemma~\ref{lem:leastbox} and the choice of the head
box separate three sources of extra classifications.

\begin{corollary}[Three sources of extra classifications]
\label{cor:three}
In the situation of Proposition~\ref{prop:headbox}, let $H_\tau =
\pi_\tau^{-1}(\mathbf{B}_A^{\mathcal{I}}(\tau))$ and $P_\tau =
\pi_\tau^{-1}(\pi_\tau(S_\tau))$. Then $S_\tau \subseteq P_\tau \subseteq
\pi_\tau^{-1}(\mathbf{B}^\ast_\tau) \subseteq H_\tau$, so
\[
  H_\tau \setminus S_\tau = E^{\mathrm{temp}}_\tau \,\dot\cup\,
  E^{\mathrm{geom}}_\tau \,\dot\cup\, E^{\mathrm{par}}_\tau
\]
with $E^{\mathrm{temp}}_\tau = P_\tau \setminus S_\tau$,
$E^{\mathrm{geom}}_\tau = \pi_\tau^{-1}(\mathbf{B}^\ast_\tau) \setminus
P_\tau$ and $E^{\mathrm{par}}_\tau = H_\tau \setminus
\pi_\tau^{-1}(\mathbf{B}^\ast_\tau)$. Moreover $E^{\mathrm{temp}}_\tau =
\emptyset$ iff condition~(i) of Lemma~\ref{lem:leastbox} holds for
$S_\tau$, $E^{\mathrm{geom}}_\tau = \emptyset$ iff condition~(ii) holds,
and $E^{\mathrm{par}}_\tau = \emptyset$ iff $\mathbf{B}_A^{\mathcal{I}}(\tau)
= \mathbf{B}^\ast_\tau$. In particular $E^{\mathrm{temp}}_\tau \cup
E^{\mathrm{geom}}_\tau = E_\tau$.
\end{corollary}

\begin{proof}
$S_\tau \subseteq P_\tau$ always; $\pi_\tau(S_\tau) \subseteq
\mathbf{B}^\ast_\tau$ gives the second inclusion and
Proposition~\ref{prop:headbox} the third, and a chain of inclusions yields
the disjoint decomposition. The first equivalence is the definition of
condition~(i). Since $\pi_\tau$ is onto, $P_\tau =
\pi_\tau^{-1}(\mathbf{B}^\ast_\tau)$ iff $\pi_\tau(S_\tau) =
\mathbf{B}^\ast_\tau$, that is, iff $\pi_\tau(S_\tau)$ is a box, and $H_\tau
= \pi_\tau^{-1}(\mathbf{B}^\ast_\tau)$ iff $\mathbf{B}_A^{\mathcal{I}}(\tau)
= \mathbf{B}^\ast_\tau$.
\end{proof}

The three parts have different causes and remedies.
$E^{\mathrm{temp}}_\tau$ contains trajectories that share their current state
with a trajectory satisfying a body without satisfying one themselves: the
information that a body takes from other timestamps is lost. Whenever it is
non-empty, every local head that contains the selected bodies includes it;
excluding it requires a head whose membership at $\tau$ depends on other
timestamps (Remark~\ref{rem:geometries}). $E^{\mathrm{geom}}_\tau$ contains states that no body reaches but
the bounding box contains; unions of boxes or other non-convex
regions~\citep{federico2026multibox} can remove it. Unions of boxes over the
whole trace remove both parts (Theorem~\ref{thm:unions}).
$E^{\mathrm{par}}_\tau$ lies beyond the minimum that the selected bodies force;
shrinking the head box removes it only if the other axioms permit (in the
example above, $\mathbf{B}^\ast_1 = \emptyset$ although $A(a)@1$ is
entailed). For S3 and S2 the projections are boxes, so
$E^{\mathrm{geom}}_\tau = \emptyset$ and the experiments isolate locality.
These limits hold for every interpretation in the situation of
Proposition~\ref{prop:headbox}, whatever the dimension, the data or the
optimisation; on finitely many observations, $O \cap E_\tau = \emptyset$
does not show $E_\tau = \emptyset$.

\begin{example}[Three causes at one head]
\label{ex:three}
Take the misspecified setting of E1a before projection (Section~\ref{sec:eval-e1a}),
with $\theta_1 = 120$\,g/L, $\theta_3 = 115$\,g/L, $\phi = 5$\,L/min and
\textsf{Batch} read as $\top$, and consider \textsf{HighSugarState} under S1,
S3 and K, where the derivation through \textsf{MaintenanceNeeded} is unfolded
into the body of S3. Then $S_\tau$ is the union of the bodies of S1 and S3,
and for a timestamp $\tau$ whose window contains earlier timestamps its
projection consists of two strips: all states with sugar at least 120, and
the states with sugar in $[115, 120)$ and flow at most 5. Their bounding box,
the least head box, is $[115, +\infty] \times \mathbb{R}$. Three batches
with a current sugar value of 117\,g/L separate the causes:
\begin{center}
\small
\begin{tabular}{llll}
\toprule
 & Flow now & Flow earlier in the window & Classification by the least head box \\
\midrule
A & 4\,L/min & all at most 5 & entailed: S3 gives \textsf{MaintenanceNeeded}, K the head \\
B & 4\,L/min & at least one above 5 & in $E^{\mathrm{temp}}_\tau$: same current state as A \\
C & 9\,L/min & arbitrary & in $E^{\mathrm{geom}}_\tau$: no body reaches this state \\
\bottomrule
\end{tabular}
\end{center}
Every local head that contains the two bodies classifies B like A, and only
box closure adds C. The attribution is relative to the unfolding: with the
local head box of \textsf{MaintenanceNeeded}, the loss of history already
occurs at that head, and K transfers it.
\end{example}

Such transfers need not happen: additional matches of one head may fail
another conjunct or already follow from an independent rule. In E1, where
$\theta_3 \geq \theta_1$, the box of S1 contains the whole least local box of
\textsf{MaintenanceNeeded}, so K adds nothing to \textsf{HighSugarState};
with $M \subseteq L$ the classical and local matches of
\textsf{MaintenanceNeeded} and $H_0$ those of S1, K passes on exactly $(L
\setminus M) \setminus H_0$, which is empty there and non-empty in
Example~\ref{ex:three}.

\paragraph{From one rule to a positive program.}
The first step of the proof of Lemma~\ref{lem:leastbox} is a Galois
connection: for $\alpha_\tau(S) = \AABB(\pi_\tau(S))$ and $\rho_\tau(\mathbf{B})
= \pi_\tau^{-1}(\mathbf{B})$, $\alpha_\tau(S) \subseteq \mathbf{B}$ iff $S
\subseteq \rho_\tau(\mathbf{B})$, and computing least fixed points through
such a connection is the method of abstract
interpretation~\citep[Sections~5--7]{cousot1979popl}. What is specific
here is the projection of temporal rule bodies onto the current state and
the finite set of possible bounds in the fragment considered.
Proposition~\ref{prop:headbox} applies the connection to fixed bodies. When the bodies themselves mention concept names that are
heads of other rules, the least head boxes depend on each other, and they
are obtained jointly by iterating the hull.

\begin{proposition}[Least box assignment of a positive program]
\label{prop:leastassign}
Fix the trace $\Pi$, the dimension $d$, a coordinate-aligned choice of
coordinates and read-outs, the trajectories of the individual names, and
the boxes of every concept name that is not intensional. Let $\mathcal{P}$
be a finite set of inclusions $C \sqsubseteq A$ with $A$ an
\emph{intensional} concept name and $C$ either in $\Cbc$ or of the form $C'
\sqcap \Diamond_I B$ with $C', B \in \Cbc$, together with a finite set
$\mathcal{F}$ of assertions $A(a)@\tau$ with $A$ intensional. For an
assignment $\mathbf{B} = (\mathbf{B}_A(\tau))$ of boxes to the intensional
names, let $S_{A,\tau}(\mathbf{B})$ be the union of the denotations at $\tau$
of the bodies of the inclusions of $\mathcal{P}$ with head $A$, and
$F_{A,\tau}$ the set of positions $a^{\mathcal{I}}(\tau)$ with $A(a)@\tau
\in \mathcal{F}$. Starting from the assignment of empty boxes, the
iteration
\[
  T(\mathbf{B})_A(\tau) = \AABB\bigl(\mathbf{B}_A(\tau) \cup F_{A,\tau} \cup
  \pi_\tau(S_{A,\tau}(\mathbf{B}))\bigr)
\]
becomes stationary after finitely many steps. Its limit $\mathbf{B}^\ast$
satisfies every inclusion of $\mathcal{P}$ exactly, that is,
$\denot{C}^{\mathcal{I},\tau} \subseteq \denot{A}^{\mathcal{I},\tau}$ for
all $\tau$, and every assertion of $\mathcal{F}$, and it is contained
componentwise in every assignment with these two properties.
\end{proposition}

\begin{proof}[Proof idea]
$T$ is monotone and inflationary, and the bounding box and the projection
$\pi_\tau$ form a Galois connection, so the fixed points of $T$ are exactly
the assignments that satisfy $\mathcal{P}$ and $\mathcal{F}$, and the
iterates from the empty assignment stay below each of them. Every bound of
an iterate is selected from the finitely many bounds of data intervals,
fixed boxes and asserted positions, which gives termination after at most
$N\,|\Pi|\,(1 + 2\sum_k |V_k|)$ steps for $N$ intensional names and value
sets $V_k$ (Appendix~\ref{app:proofs-faith}).
\end{proof}

\begin{remark}
\label{rem:leastassign}
Three consequences.
\begin{enumerate}[label=(\alph*), leftmargin=*, nosep]
\item At the fixed point every box is the bounding box of the asserted
  positions and of the projected direct rule bodies; for a single rule
  without intensional names in its body it is the bounding box of the
  projected body and the asserted head positions.
\item If all other axioms have zero loss at $\mathbf{B}^\ast$, then
  $\mathbf{B}^\ast$ induces a classical model (Corollary~\ref{cor:mixed}),
  whose atomic assertions include those of the least model; further ones
  can come from the fixed inputs or from projection and box closure.
\item In recursive programs such matches can feed back: with
  the data of Proposition~\ref{prop:convexity-obstruction}(a) and the rules
  $\exists d_0.[1,1]_u \sqsubseteq A$, $\exists d_0.[3,3]_u \sqsubseteq A$,
  $A \sqsubseteq D$, $D \sqsubseteq A$, both boxes become $[1,3]$ on the
  coordinate of $d_0$ (identity read-out) and $c$ is classified as $A$ and
  $D$, although every head--body difference is empty at the fixed point.
\end{enumerate}
The proposition covers neither right-hand diamonds nor boxes coupled
through shared parameters, as in Section~\ref{sec:eval}.
\end{remark}

\subsection{Minimal-model faithfulness and rule-body predictions}
\label{sec:faith-mm}

Proposition~\ref{thm:faithful} concerns satisfiability only; the model it builds
sets every concept box to $\mathbb{R}^d$, which is consistent but
uninformative. A stronger property is \emph{minimal-model faithfulness}: a
geometric model whose induced interpretation satisfies exactly those atomic
concept assertions $A(a)@\tau$ about active individuals that hold in every
classical model. It is the ability version of strong
faithfulness~\citep{oezcep2020, bourgaux2024kr}, restricted to these
assertions. For Horn knowledge bases with complete, conflict-free
measurements of the active individuals, these are the atomic assertions of
the least model that a reasoner materialises; with open measurements a
least model need not exist. Even on the emptiness-free fragment, boxes rule
this property out for two reasons, both independent of the dimension:
convexity within a timestamp, and locality.

\begin{proposition}[Obstructions to minimal-model faithfulness]
\label{prop:convexity-obstruction}
Let $d_0 \in \ND$ with $u = \mathrm{unit}(d_0)$, and let the concept names
$A, B, D$ and the individual names $a, b, c$ below be pairwise distinct.
\begin{enumerate}[label=(\alph*), leftmargin=*]
\item \emph{Convexity.} Let $\Pi = \{0\}$ and let $\mathcal{K}_{\mathrm{cv}}$
  consist of $\exists d_0.[1,1]_u \sqsubseteq A$,
  $\exists d_0.[3,3]_u \sqsubseteq A$ and the data assertions
  $d_0(a,1,u)@0$, $d_0(c,2,u)@0$, $d_0(b,3,u)@0$; let $\alpha = A(c)@0$.
\item \emph{Locality on the left.} Let $\Pi = \{0,1\}$ and let
  $\mathcal{K}_{\mathrm{lhs}}$ consist of $\Box_{[-1,0]}B \sqsubseteq A$
  and the assertions $B(a)@0$, $B(a)@1$, $B(c)@1$; let $\alpha = A(c)@1$.
\item \emph{Locality on the right.} Let $\Pi = \{0,1\}$ and let
  $\mathcal{K}_{\mathrm{rhs}}$ consist of $A \sqsubseteq \Box_{[-1,0]}B$
  and the assertions $A(a)@1$ and $D(c)@0$; let
  $\alpha = B(c)@0$.
\end{enumerate}
Each of the three knowledge bases is box-closed, emptiness-free and
classically satisfiable, and does not entail its assertion $\alpha$. Yet
$\mathcal{J}_{\mathcal{I}} \models \alpha$ for every coordinate-aligned
geometric model $\mathcal{I}$ of it, in any dimension $d \geq 1$. In
particular, none of them has a geometric model whose atomic concept
assertions about active individuals are exactly those that hold in every
classical model.
\end{proposition}

\begin{proof}[Proof sketch]
Each knowledge base is box-closed and emptiness-free by inspection, and its
least model refutes $\alpha$. In every geometric model: (a) by
Lemma~\ref{lem:locality} the box of $A$ contains the fibres of the values
$1$ and $3$ on the coordinate of $d_0$, hence, being an interval there, the
position of $c$ between them; (b) since the box of $B$ at $0$ contains
$a^{\mathcal{I}}(0)$, Lemma~\ref{lem:locality} puts the whole box of $B$ at
$1$, with $c^{\mathcal{I}}(1)$, into the box of $A$ at $1$; (c) the
non-empty box of $A$ at $1$ constrains no other timestamp, so the inclusion
forces the box of $B$ at $0$ to be all of $\mathbb{R}^d \ni
c^{\mathcal{I}}(0)$. The full proof is in Appendix~\ref{app:proofs-faith}.
\end{proof}

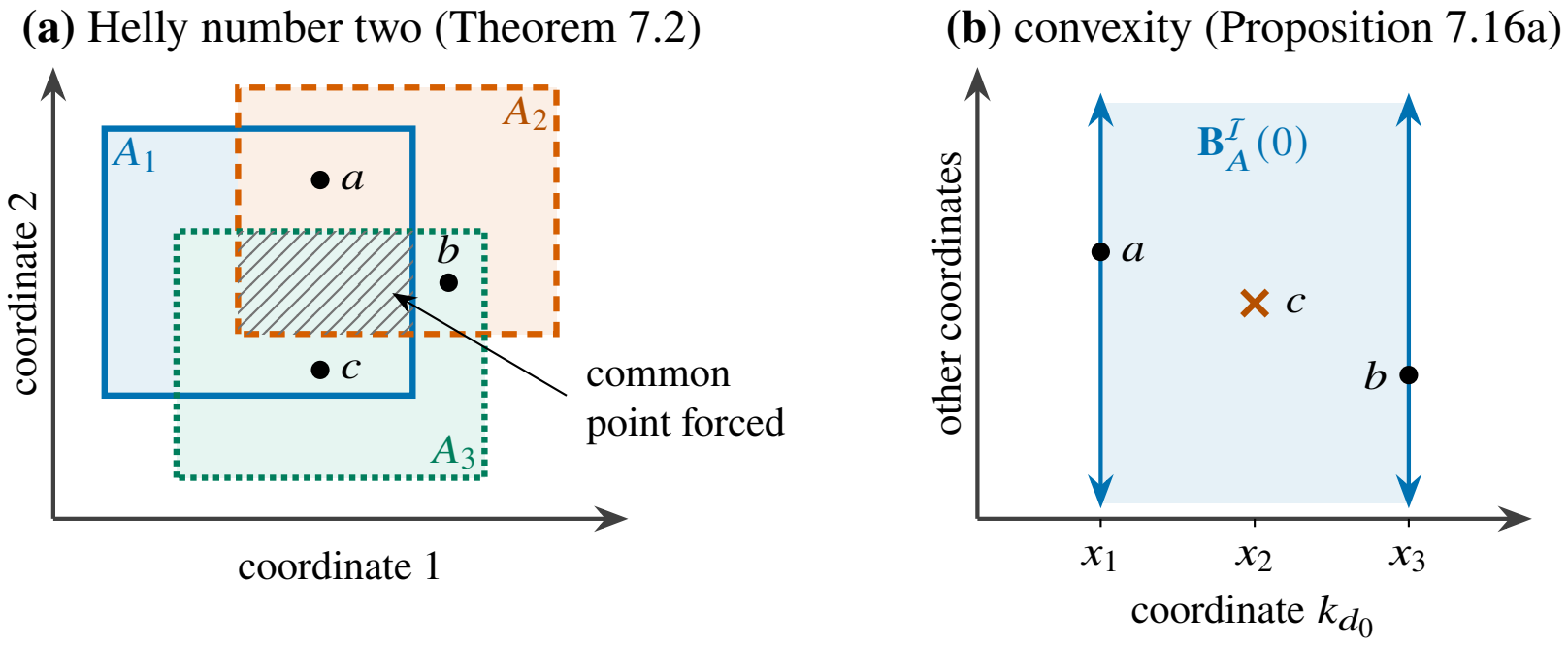
\begin{figure}[t]
\centering
\begin{tikzpicture}[x=0.7cm, y=0.7cm, >=Stealth, font=\footnotesize, axis/.style={->, thick, black!75}]
\begin{scope}
  \node[anchor=west] at (-0.5, 4.75) {\textbf{(a)} Helly number two (Theorem~\ref{thm:helly})};
  \draw[axis] (0,0) -- (5.6,0);
  \node[font=\scriptsize] at (2.8,-0.45) {coordinate 1};
  \draw[axis] (0,0) -- (0,4.4);
  \node[rotate=90, font=\scriptsize] at (-0.3,2.2) {coordinate 2};
  \fill[figblue!10] (0.5,1.2) rectangle (3.5,3.8);
  \fill[figorange!10] (1.8,1.8) rectangle (4.9,4.2);
  \fill[figteal!10] (1.2,0.4) rectangle (4.2,2.8);
  \draw[figblue, very thick] (0.5,1.2) rectangle (3.5,3.8);
  \draw[figorange, very thick, densely dashed] (1.8,1.8) rectangle (4.9,4.2);
  \draw[figteal!80!black, very thick, densely dotted] (1.2,0.4) rectangle (4.2,2.8);
  \node[figblue, font=\scriptsize] at (0.8,3.55) {$A_1$};
  \node[figorange!85!black, font=\scriptsize] at (4.6,3.95) {$A_2$};
  \node[figteal!80!black, font=\scriptsize] at (3.9,0.65) {$A_3$};
  \fill[pattern=north east lines, pattern color=black!55] (1.8,1.8) rectangle (3.5,2.8);
  \fill (2.6,3.3) circle (1.8pt) node[right, font=\scriptsize] {$a$};
  \fill (3.85,2.3) circle (1.8pt) node[above, font=\scriptsize] {$b$};
  \fill (2.6,1.45) circle (1.8pt) node[right, font=\scriptsize] {$c$};
  \node[font=\scriptsize, align=left, anchor=west] at (5.0,1.1) {common\\point forced};
  \draw[->, thin] (5.0,1.2) -- (3.3,2.2);
\end{scope}
\begin{scope}[xshift=6.3cm]
  \node[anchor=west] at (-0.5, 4.75) {\textbf{(b)} convexity (Proposition~\ref{prop:convexity-obstruction}a)};
  \draw[axis] (0,0) -- (5.4,0);
  \node[font=\scriptsize] at (2.7,-0.95) {coordinate $k_{d_0}$};
  \draw[axis] (0,0) -- (0,4.4);
  \node[rotate=90, font=\scriptsize] at (-0.3,2.2) {other coordinates};
  \fill[figblue!10] (1.2,0.15) rectangle (4.2,4.05);
  \draw[figblue, thick, <->] (1.2,0.1) -- (1.2,4.15);
  \draw[figblue, thick, <->] (4.2,0.1) -- (4.2,4.15);
  \node[figblue, font=\scriptsize, fill=figblue!10, inner sep=1pt] at (2.7,3.65)
    {$\mathbf{B}_A^{\mathcal{I}}(0)$};
  \draw (1.2,0) -- (1.2,-0.08) node[below, font=\scriptsize] {$x_1$};
  \draw (2.7,0) -- (2.7,-0.08) node[below, font=\scriptsize] {$x_2$};
  \draw (4.2,0) -- (4.2,-0.08) node[below, font=\scriptsize] {$x_3$};
  \fill (1.2,2.6) circle (1.8pt) node[right, font=\scriptsize] {$a$};
  \fill (4.2,1.4) circle (1.8pt) node[left, font=\scriptsize] {$b$};
  \draw[very thick, figorange!85!black] (2.7,2.1) ++(-2.4pt,-2.4pt) -- ++(4.8pt,4.8pt)
    (2.7,2.1) ++(-2.4pt,2.4pt) -- ++(4.8pt,-4.8pt);
  \node[font=\scriptsize, anchor=west] at (2.8,2.1) {$c$};
\end{scope}
\end{tikzpicture}
\caption{Two limits of axis-aligned boxes, in any dimension. (a)~If
assertions put $a$ into $A_1 \sqcap A_2$, $b$ into $A_2 \sqcap A_3$ and $c$
into $A_1 \sqcap A_3$, the three boxes intersect pairwise and therefore have a
common point (hatched), so no geometric model can satisfy an inclusion that
makes $A_1 \sqcap A_2 \sqcap A_3$ empty. (b)~The inclusions
$\exists d_0.[1,1]_u \sqsubseteq A$ and $\exists d_0.[3,3]_u \sqsubseteq A$
force the box of $A$ to contain the two slabs at $x_1$ and $x_3$, where the
read-out takes the values 1 and 3, and hence everything between them,
including $c$ with value 2, although the least model does not contain $A(c)$.}
\label{fig:obstructions}
\end{figure}

Parts~(a) and~(b) are instances of Proposition~\ref{prop:headbox}, through
cause~(ii) and cause~(i) respectively; part~(c) is the right-hand
counterpart of Proposition~\ref{prop:local-empty}.
Part~(b) is the situation of S3: in every geometric model of S3,
\textsf{MaintenanceNeeded} holds of every batch whose \emph{current} values
pass the thresholds, whatever the flow during the preceding five minutes;
S2 behaves alike. Figure~\ref{fig:obstructions} illustrates the convexity
and Helly obstructions. Parts~(b) and~(c) rest on asserted facts and on
latent positions that may change over time; in the geometry of
\citet{hernandez2026ltel}, where an individual is one point for all times,
these two examples have geometric models that refute $\alpha$. Once the body
reads measurements, as in S3, the effect returns for that geometry too
(Remark~\ref{rem:geometries}).

Without data restrictions and metric operators, none of the three
obstructions applies, and minimal-model faithfulness holds. Since
emptiness-freeness excludes $\bot$ on right-hand sides, both sides of every
inclusion are then conjunctions of concept names and $\top$, and on the
left possibly $\bot$.

\begin{proposition}[Minimal-model faithfulness without data and metric operators]
\label{prop:mm-faithful}
Let $\mathcal{K}$ be a classically satisfiable, emptiness-free, box-closed
knowledge base without data restrictions and metric operators, and let $M$ be its least classical model.
Then $\mathcal{K}$ has a coordinate-aligned geometric model $\mathcal{I}$ of
dimension $\max\{1, |\mathrm{Ind}(\mathcal{K})| + |\ND(\mathcal{K})|\}$ whose induced
interpretation agrees with $M$ on all assertions $A(a)@\tau$ with
$A \in \NC$, $a \in \mathrm{Ind}(\mathcal{K})$ and $\tau \in \Pi$.
\end{proposition}

The model uses one coordinate per active individual, on which a concept
box is $\mathbb{R}$ or $[1,+\infty]$ according to the least model, and the
individual sits at $0$ on its own coordinate and at $1$ on the others;
the proof is in Appendix~\ref{app:proofs-faith}.

Individual knowledge bases with data
thresholds or metric operators can still be represented faithfully; the
obstructions concern the classes.

\paragraph{Predictions are read from rule bodies.}
A zero loss certifies \emph{consistency}; the \emph{answers} about observed
individuals are those of the least model, which a reasoner computes from
the rule bodies; whether they are \emph{correct} only reference labels can
tell. For rule bodies that mention only data, the same inclusion loss
certifies properties of the least model:

\begin{proposition}[Certifying rule-style axioms]
\label{prop:rule-cert}
Let $C_1 \sqsubseteq A_1$ and $C_2 \sqsubseteq A_2$ be inclusions that are
the only inclusions with $A_1$ resp.\ $A_2$ on the right-hand side, where
$C_1, C_2$ are built from $\top$, $\sqcap$, $\Box_I$ and data restrictions
only (no concept names). Let $\mathcal{A}$ be a set of data assertions
without conflicts that gives every individual a value of every data
property in $C_1, C_2$ at every timestamp. Let $\mathcal{I}$ be
coordinate-aligned with pairwise distinct coordinates $k_d$ and identity
read-outs ($J_d = \mathbb{R}$), and let $a^{\mathcal{I}}$ be the observed
trajectories, which carry the asserted values on these coordinates. If
$\dsub(\denot{C_2}^{\mathcal{I},\tau}, \denot{C_1}^{\mathcal{I},\tau}) = 0$
for every $\tau \in \Pi$, then the least classical model of $\{C_1
\sqsubseteq A_1,\ C_2 \sqsubseteq A_2\}$ and $\mathcal{A}$ satisfies $A_2
\sqsubseteq A_1$ on all individual names.
\end{proposition}

\begin{proof}
In the least model, $A_k(a)@\tau$ holds iff $a$ satisfies $C_k$ at $\tau$.
Because $C_k$ mentions only data and the data are complete and free of
conflicts, this holds iff the asserted values lie in the intervals that
$C_k$ imposes at the timestamps it constrains, that is, by
Lemma~\ref{lem:slab} and induction on $C_k$, iff $a^{\mathcal{I}} \in
\denot{C_k}^{\mathcal{I},\tau}$; the distinct coordinates keep the
constraints of different data properties apart. Zero loss gives
$\denot{C_2}^{\mathcal{I},\tau} \subseteq \denot{C_1}^{\mathcal{I},\tau}$ by
Lemma~\ref{lem:dsub} and Corollary~\ref{cor:bc-exact}.
\end{proof}

The proposition is a statement about the least model, not an entailment:
for S1 and S3 with $\theta_3 \geq \theta_1$, a classical model may still
make \textsf{MaintenanceNeeded} true and \textsf{HighSugarState} false of a
batch at 100\,g/L, since neither body forces or forbids either name there,
so S1 and S3 do not entail K. Concept names in the bodies have to be excluded: for $C_1 = B \sqcap
\exists d.[0,1]_u$ and $C_2 = \exists d.[0,1]_u$ with an unasserted $B$
and $\mathbf{B}_B^{\mathcal{I}} = \mathbb{R}^d$, the loss is zero, but $B$
and hence $A_1$ are empty in the least model while $A_2$ is not.
Section~\ref{sec:eval-cal} uses Proposition~\ref{prop:rule-cert} for the
domain axiom K.

\section{Geometric Models over Measured Data}
\label{sec:measured}

Section~\ref{sec:faith} described single obstructions. This section answers
the two questions of the introduction for role-free knowledge bases: which
classifications do \emph{all} geometric models share, and how hard is it to
decide whether a geometric model exists? The answers depend on whether
concept facts are only derived from sensor data
(Section~\ref{sec:data-only}) or may also be asserted
(Section~\ref{sec:asserted}). Section~\ref{sec:unions} shows how they change if
concept names may denote unions of boxes over the whole trace.

\subsection{Setting}
\label{sec:setting}

Throughout this section the trace is given explicitly, and $\mathcal{K}$ is
a knowledge base with $\mathrm{Ind}(\mathcal{K}) \neq \emptyset$ that consists of
\begin{itemize}[leftmargin=*]
\item inclusions $C \sqsubseteq D$ and $C \sqcap \Diamond_I B \sqsubseteq D$
  with $C, B, D \in \Cbc$;
\item \emph{asserted facts} $A(a)@\tau$ with $A \in \NC$;
\item \emph{complete data}: for all $a \in \mathrm{Ind}(\mathcal{K})$, $d \in
  \ND(\mathcal{K})$ and $\tau \in \Pi$ exactly one value, which we write
  $v_a(\tau)_d$. Thus $v_a \in (\mathbb{R}^{\ND(\mathcal{K})})^{\Pi}$ is the
  measured trajectory of $a$.
\end{itemize}
An assertion $C(a)@\tau$ with $C \in \Cbc$ reduces to asserted facts and to
conditions on the values of $a$ that can be checked beforehand.
Geometric models are coordinate-aligned with pairwise distinct coordinates
$k_d$ and read-outs that are increasing bijections of $\mathbb{R}$, as in
Proposition~\ref{thm:faithful}. We call the coordinates $k_d$ \emph{data
coordinates} and all others \emph{latent}. We write $\mathcal{K} \geo
A(a)@\tau$ if $A(a)@\tau$ holds in every geometric model of $\mathcal{K}$, of
any dimension. By Corollary~\ref{cor:mixed}, classical entailment implies
$\geo$; the question is when the converse holds.

\paragraph{Ground inclusions.}
Since $\Pi$ is finite, windows can be unfolded. A \emph{ground body} is
$\denot{C}^{\mathcal{I},\tau}$ for an inclusion $C \sqsubseteq D$, and
$\denot{C}^{\mathcal{I},\tau} \cap \denot{B}^{\mathcal{I},\sigma}$ with $\sigma
\in \Pi \cap (\tau + I)$ for one with a diamond. The right-hand side
$\denot{D}^{\mathcal{I},\tau}$ is an intersection of \emph{ground heads},
each of which is a set $\pi_{\tau'}^{-1}(\mathbf{B}_A^{\mathcal{I}}(\tau'))$, a data
slab $\{\xi : \delta_d^{\mathcal{I}}(\tau',\xi) \in [\alpha,\beta]_u\}$, or
$\emptyset$. By Corollary~\ref{cor:bc-exact} and
Proposition~\ref{prop:converse}(a), the inclusions have zero loss iff every
ground body is contained in each of its ground heads. We call the
containments in a data slab or in $\emptyset$ the \emph{constraints} of
$\mathcal{K}$, and denote the number of ground bodies by $g$; it is at most
$|\mathcal{T}| \cdot |\Pi|^2$. Every ground body is a trace box, namely an
intersection of finitely many sets
$\pi_{\sigma}^{-1}(\mathbf{B}_X^{\mathcal{I}}(\sigma))$ and data slabs, and it is
monotone in the boxes of the concept names.

\begin{lemma}[Fixed trajectories]
\label{lem:fixed}
Let $d$, the read-outs and the trajectories $a^{\mathcal{I}}$ be fixed. There
is a least assignment of boxes to the concept names that satisfies all
asserted facts and all ground inclusions with a concept name in the head. It is
computable in polynomial time, and $\mathcal{K}$ has a geometric model with
these trajectories iff this assignment satisfies the constraints.
\end{lemma}

\begin{proof}
Take the iteration of Proposition~\ref{prop:leastassign} with all concept names
intensional and with $S_{A,\tau'}(\mathbf{B})$ the union of the ground bodies
that have the ground head $\pi_{\tau'}^{-1}(\mathbf{B}_A(\tau'))$. Its proof
applies unchanged: bodies are monotone, and all bounds of iterates are
selected from the finitely many bounds of data slabs and positions, so
the iteration stops after polynomially many steps, each of polynomial cost.
If some assignment satisfies the constraints, so does the least one, because its bodies are the
smallest.
\end{proof}

\subsection{Facts derived from sensor data only}
\label{sec:data-only}

Suppose first that $\mathcal{K}$ contains no asserted facts. This is the
situation of a monitoring system in which every state is computed from
measurements. Let $\mathbf{B}^\circ$ be the least assignment of
Lemma~\ref{lem:fixed} in the \emph{data space}, that is, for $d =
|\ND(\mathcal{K})|$ and identity read-outs; without asserted facts it does not
depend on the trajectories. Let the \emph{derived extensions} $M_A(\tau)
\subseteq (\mathbb{R}^{\ND(\mathcal{K})})^{\Pi}$ be the least sets that are
closed under the ground inclusions with a concept name in the head,
computed exactly, without projections and bounding boxes. (For
$\ND(\mathcal{K}) = \emptyset$ the data space is a point.)

\begin{theorem}[What all geometric models share]
\label{thm:data}
Let $\mathcal{K}$ contain no asserted facts.
\begin{enumerate}[label=(\alph*), leftmargin=*]
\item $\mathbf{B}^\circ$ is computable in polynomial time and depends only on
  the inclusions and on $\Pi$. $\mathcal{K}$ has a geometric model iff
  $\mathbf{B}^\circ$ satisfies the constraints, and then it has one in every
  dimension $d \geq \max\{1, |\ND(\mathcal{K})|\}$.
\item If $\mathcal{K}$ has a geometric model, then $\mathcal{K} \geo
  A(a)@\tau$ iff $v_a(\tau) \in \mathbf{B}^\circ_A(\tau)$. If $\mathcal{K}$ is
  classically satisfiable, then $\mathcal{K} \models A(a)@\tau$ iff $v_a \in
  M_A(\tau)$.
\item Let $\mathcal{K}$ have no constraints. Then $\geo$ and $\models$
  agree on all facts $A(a)@\tau$, for all choices of the data, iff every
  $M_A(\tau)$ has the form $\pi_\tau^{-1}(R)$ with a box $R \subseteq
  \mathbb{R}^{\ND(\mathcal{K})}$.
\end{enumerate}
\end{theorem}

\begin{proof}
\emph{Preparation.} Applying a read-out to its data coordinate, in all boxes
and trajectories, turns the read-out into the identity and changes no
membership; we assume this has been done. For a geometric interpretation
$\mathcal{I}$ of dimension $d$ let $G_\tau : \mathbb{R}^d \to
\mathbb{R}^{\ND(\mathcal{K})}$ be the projection to the data coordinates and
$G : \Tr \to (\mathbb{R}^{\ND(\mathcal{K})})^{\Pi}$ the induced map on
trajectories. Preimages under $G$ and $G_\tau$ map boxes to boxes and
commute with intersections, unions and $\pi_\tau^{-1}$. Since the maps are onto,
preimages also preserve and reflect inclusions and emptiness, and
$\pi_\tau(G^{-1}(X)) = G_\tau^{-1}(\pi_\tau(X))$ and
$\AABB(G_\tau^{-1}(Y)) = G_\tau^{-1}(\AABB(Y))$.

\emph{(a) and (b), geometric part.} Computability is
Lemma~\ref{lem:fixed}. Let $\mathcal{I}$ be a geometric model. We show
$G_\tau^{-1}(\mathbf{B}^n_A(\tau)) \subseteq \mathbf{B}_A^{\mathcal{I}}(\tau)$ for
every iterate $\mathbf{B}^n$ of the iteration in data space, by induction on
$n$. If the claim holds for $\mathbf{B}^n$, the preimage of a ground body
under $\mathbf{B}^n$ is contained in the same ground body under
$\mathcal{I}$, by monotonicity, and hence in its ground head
$\pi_\tau^{-1}(\mathbf{B}_A^{\mathcal{I}}(\tau))$. Projecting and taking
bounding boxes, both of which commute with the preimage, shows that the next
iterate satisfies the claim. Therefore $v_a(\tau) \in \mathbf{B}^\circ_A(\tau)$
implies $\mathcal{J}_{\mathcal{I}} \models A(a)@\tau$, and a constraint violated by
$\mathbf{B}^\circ$ is violated by $\mathcal{I}$. Conversely, let
$\mathbf{B}^\circ$ satisfy the constraints and let $d \geq \max\{1,
|\ND(\mathcal{K})|\}$. The boxes $G_\tau^{-1}(\mathbf{B}^\circ_A(\tau))$ satisfy
all ground inclusions, since preimages preserve them. With trajectories that
carry the data they form a geometric model, in which $A(a)@\tau$ holds iff
$v_a(\tau) \in \mathbf{B}^\circ_A(\tau)$.

\emph{(b), classical part.} Without roles, membership of an element in a
concept depends only on its own names and data values. By induction on the
derivation, $v_a \in M_A(\tau)$ implies $a^{\mathcal{J}} \in
A^{\mathcal{J}}(\tau)$ in every classical model $\mathcal{J}$. Conversely, the
interpretation with domain $\mathrm{Ind}(\mathcal{K})$, the asserted data and $a
\in A(\tau)$ iff $v_a \in M_A(\tau)$ satisfies all ground inclusions with a
concept name in the head, and it satisfies the constraints because its
bodies are contained in those of any model.

\emph{(c)} The sets $M_A(\tau)$ and $\pi_\tau^{-1}(\mathbf{B}^\circ_A(\tau))$
are finite unions of closed boxes with rational bounds (for the first, see
Theorem~\ref{thm:unions}(a), whose proof does not use the present theorem), and the first is
contained in the second, because the second family is closed under the
ground inclusions. If they differ, the difference is a non-empty, relatively
open subset of a box with rational bounds and contains a rational point; an
individual with these data satisfies $\mathcal{K} \geo A(a)@\tau$ but not
$\mathcal{K} \models A(a)@\tau$. So the two relations agree for all data iff
$M_A(\tau) = \pi_\tau^{-1}(\mathbf{B}^\circ_A(\tau))$ for all $A$ and $\tau$,
and then $M_A(\tau)$ has the stated form. Conversely, let $M_A(\tau) =
\pi_\tau^{-1}(R_{A,\tau})$ with boxes $R_{A,\tau}$. These boxes satisfy the ground
inclusions, so $\mathbf{B}^\circ_A(\tau) \subseteq R_{A,\tau}$ by leastness,
and equality follows.
\end{proof}

Part~(c) lifts Lemma~\ref{lem:leastbox} from one head and one interpretation
to whole programs and all geometric models: if the derived extension of a
concept name depends on earlier states or is not a box, the excess of
Corollary~\ref{cor:three} appears in \emph{every} zero-loss model. More latent
dimensions, another initialisation or a better optimiser cannot remove it.
S1 meets the criterion. S3 violates it as soon as its window contains an
earlier timestamp, because the derived extension of
\textsf{MaintenanceNeeded} then depends on past flow values. S2 violates it
from the second timestamp on if \textsf{PressureDrop} is derived from a
threshold on the pressure.

Part~(a) has a counterpart for constraints. A constraint can fail at
$\mathbf{B}^\circ$ although no logged batch violates it, since
$\mathbf{B}^\circ$ covers all trajectories and not only the logged ones.
$\mathcal{K}$ then has classical models but no geometric one. For example, let S3
be extended by $\textsf{MaintenanceNeeded} \sqcap
\Diamond_{[-5\text{min},-1\text{min}]}
\exists\,\texttt{waterFlow}.[9,+\infty]_{\text{L/min}} \sqsubseteq \bot$. No
trajectory satisfies the body of S3 together with this diamond, so the
extension is classically harmless for all data. In data space, however, the box of
\textsf{MaintenanceNeeded} says nothing about past flow, the body of the new
inclusion is non-empty, and no geometric model exists.

\begin{remark}[Other geometries]
\label{rem:geometries}
The proof of Theorem~\ref{thm:data} uses only that the projection to the
data coordinates commutes with the operations on boxes. It therefore covers two variants.
\begin{enumerate}[label=(\alph*), leftmargin=*]
\item \emph{Latent coordinates that are constant over time}, so that the box
  of a name at $\tau$ constrains the measurements at $\tau$ and one latent
  position per individual, as in the embedding of
  \citet{hernandez2026ltel}. The theorem holds unchanged. The excess over
  measured data is thus no artefact of latent positions that move.
\item \emph{Names that see the whole trajectory}, so that the box of a name
  at $\tau$ may be any trace box. Then the projection disappears from the
  iteration, and the criterion in~(c) becomes that every $M_A(\tau)$ is a
  trace box. S3 meets it. S2 still violates it from the second timestamp on:
  its derived extension is a union over witnesses, whose bounding box
  constrains no pressure value at all. So does a head with several bodies whose union is not a
  box, such as \textsf{HighSugarState} in Example~\ref{ex:three}.
\end{enumerate}
Non-local names thus remove the excess caused by windows, but not that caused
by diamonds or by several bodies. Their price is $|\Pi|$ times as many
parameters and a concept that can no longer be evaluated from the current
state. Finite unions of trace boxes remove the excess in all cases
(Section~\ref{sec:unions}).
\end{remark}

\subsection{Asserted facts}
\label{sec:asserted}

Now let $\mathcal{K}$ contain asserted facts, for instance a pressure drop
reported by an operator. Such a fact places an individual in a box but does
not fix its latent coordinates. Let $f$ be the number of facts $A(a)@\tau$
over the concept names and individuals of $\mathcal{K}$ and the timestamps of
$\Pi$.

\begin{theorem}[Existence and entailment with asserted facts]
\label{thm:geo-np}
\begin{enumerate}[label=(\alph*), leftmargin=*]
\item If $\mathcal{K}$ has a geometric model, it has one with at most $g$
  latent coordinates, and one with at most $g + f$ latent coordinates in
  which a fact $A(a)@\tau$ holds iff $\mathcal{K} \geo A(a)@\tau$ (with one
  latent coordinate if these numbers and $|\ND(\mathcal{K})|$ are $0$).
\item Deciding whether $\mathcal{K}$ has a geometric model is \NP-complete,
  and deciding $\mathcal{K} \geo A(a)@\tau$ is \coNP-complete. Both remain so
  if the number of latent coordinates is fixed to any $k \geq 1$ and
  entailment refers to models with $k$ latent coordinates. Without
  latent coordinates both problems are in \PTIME, and so are classical
  satisfiability and entailment.
\item Hardness of existence needs a single constraint, with $\bot$ on the
  right, one timestamp, and neither data nor metric operators. Hardness of
  entailment needs no constraint: one window $\Box_{[-1,-1]}$ over two
  timestamps suffices, and so does one data property over one timestamp.
\end{enumerate}
\end{theorem}

Part~(a) rests on two constructions, given in
Appendix~\ref{app:proofs-measured}. An empty ground body is empty on a single
coordinate, so keeping one such coordinate per ground body preserves the
model. Two geometric models can be placed side by side on separate latent
coordinates, and the result satisfies exactly the facts that hold in both.
The bound contrasts with the result of \citet{hernandez2026ltel} that no
fixed dimension suffices for all ontologies: the dimension has to grow, but
at most linearly in the number of ground bodies.

\begin{proof}[Proof of (b), membership]
Applying an increasing bijection of $\mathbb{R}$ to one latent coordinate at
one timestamp, in all boxes and trajectories, changes no ground inclusion.
By~(a), a geometric model can therefore be chosen with at most $g$ latent
coordinates, or with $k$ if this number is fixed, and with latent positions in $\{1, \dots,
|\mathrm{Ind}(\mathcal{K})|\}$. Guess these positions and apply
Lemma~\ref{lem:fixed}. For non-entailment allow one more latent coordinate if
their number is not fixed,
on which the refuted fact fails, and check in addition that $A(a)@\tau$ does not hold in the least
assignment. Without latent coordinates nothing has to be guessed. The
classical bounds are those of Theorem~\ref{thm:classical}.
\end{proof}

For hardness we reduce from \textsc{Monotone 3-Sat}, the satisfiability
problem for sets of clauses with three distinct variables that are either
all positive or all negative~\citep{gold1978}.\footnote{Shorter clauses can
be padded: $a \vee b$ is equivalent, for satisfiability, to $a \vee b \vee
p_i$ for $i = 1,2,3$ and $\neg p_1 \vee \neg p_2 \vee \neg p_3$ with fresh
$p_i$, and dually for negative clauses.} Given $\varphi$, the knowledge base
$\mathcal{K}_\varphi$ over $\Pi = \{0\}$ has one individual for each variable
and two further individuals $z$ and $w$.
\begin{itemize}[leftmargin=*]
\item For each negative clause $\neg a \vee \neg b \vee \neg c$ take fresh
  names $N_1, N_2, N_3$, the facts $N_1(a)$, $N_2(b)$, $N_3(c)$ and $N_i(z)$
  for $i = 1,2,3$, and the inclusion $N_1 \sqcap N_2 \sqcap N_3 \sqsubseteq Z_1$.
\item For each positive clause $a \vee b \vee c$ take fresh names $P_1, P_2,
  P_3$, the facts $P_1(a)$, $P_2(b)$, $P_3(c)$ and $P_i(w)$ for $i = 1,2,3$,
  and the inclusion $P_1 \sqcap P_2 \sqcap P_3 \sqsubseteq Z_2$.
\end{itemize}

\begin{lemma}[Separation]
\label{lem:sep}
For every $d \geq 1$, $\mathcal{K}_\varphi$ has a geometric model of dimension
$d$ with $\mathbf{B}_{Z_1}(0) \cap \mathbf{B}_{Z_2}(0) = \emptyset$ iff $\varphi$
is satisfiable.
\end{lemma}

\begin{proof}
($\Leftarrow$) On the first coordinate place a variable at $1$ if it is true
and at $0$ if it is false, $z$ at $0$ and $w$ at $1$; let all other
coordinates be $0$. Let the box of each $N_i$ and $P_i$ be the bounding box
of its two asserted positions. A negative clause has a false variable, so
its body contains only points with first coordinate $0$; a positive clause has a true variable, so its body
contains only points with first coordinate $1$. The bounding boxes of the bodies are
disjoint and can be used for $Z_1$ and $Z_2$.

($\Rightarrow$) If $\varphi$ has clauses of one kind only, it is
satisfiable. Otherwise $\mathbf{B}_{Z_1}(0)$ contains $z$ and
$\mathbf{B}_{Z_2}(0)$ contains $w$. Disjoint non-empty boxes are separated on
some coordinate $k$. After a reflection there is $\theta$ with $p_k \leq
\theta$ on $\mathbf{B}_{Z_1}(0)$ and $p_k > \theta$ on $\mathbf{B}_{Z_2}(0)$. Set
a variable $a$ to true iff $a_k > \theta$. Suppose a negative clause is
violated, so that $a_k, b_k, c_k > \theta \geq z_k$. The point that equals
$z$ except for the value $\min(a_k, b_k, c_k)$ on coordinate $k$ lies in the
boxes of $N_1$, $N_2$ and $N_3$, hence in $\mathbf{B}_{Z_1}(0)$, a
contradiction. Suppose a positive clause is violated, so that $a_k, b_k,
c_k \leq \theta < w_k$. The point that equals $w$ except for $\max(a_k, b_k,
c_k)$ on coordinate $k$ lies in the boxes of $P_1$, $P_2$ and $P_3$, hence in
$\mathbf{B}_{Z_2}(0)$, a contradiction.
\end{proof}

\begin{proof}[Proof of (b), hardness, and (c)]
\emph{Existence.} Add $Z_1 \sqcap Z_2 \sqsubseteq \bot$ and apply
Lemma~\ref{lem:sep}. The result is always classically satisfiable: in the
least model $Z_1$ holds at most of $z$ and $Z_2$ at most of $w$. The two reductions for
entailment replace the constraint by a rule whose head becomes large when
the two boxes meet; they are given in Appendix~\ref{app:proofs-measured}.
\end{proof}

The proof shows where the hardness comes from. A sensor-derived fact leaves
nothing to choose. An asserted fact leaves the order of the individuals on
the latent coordinates open, and a constraint asks for an order in which two
boxes separate. For the same reason the problem is easy for a direct
parametrisation of rules by thresholds, as in Section~\ref{sec:eval}: it has
data coordinates only.

\subsection{Unions of trace boxes}
\label{sec:unions}

Both effects of this section are due to the shape of the regions. A box over
the current state cannot represent a derived extension that depends on the
past or is not a box, and with asserted facts the search for a box model is
hard. We now allow a concept name to denote a finite union of boxes over the
whole trace and ask what this buys. The setting remains that of
Section~\ref{sec:setting}.

\begin{definition}[Multibox interpretation]
\label{def:multibox}
A \emph{multibox interpretation} is defined like a geometric interpretation,
except that a concept name $A$ denotes at $\tau \in \Pi$ a finite union
$U_A(\tau) \subseteq \Tr$ of trace boxes instead of
$\pi_\tau^{-1}(\mathbf{B}_A(\tau))$. It is a \emph{multibox model} of
$\mathcal{K}$ if it carries the data, satisfies the asserted facts and
contains every ground body in each of its ground heads. We write $\mathcal{K}
\mbx A(a)@\tau$ if $A(a)@\tau$ holds in every multibox model of
$\mathcal{K}$, of any dimension.
\end{definition}

The term multibox is due to \citet{federico2026multibox}. Every geometric
model is a multibox model, and every multibox model induces a classical model
as in Theorem~\ref{thm:soundness}. Ground bodies are again finite unions of
trace boxes, since intersection distributes over union. If a ground body is
stored as a family of non-empty boxes $P_i$ and its ground head as a family of
boxes $Q_j$, the loss
\begin{equation}
  \max_{i} \min_{j}\ \dsub(P_i, Q_j),
  \qquad \max \emptyset := 0,\quad \min \emptyset := \rho_\emptyset,
  \label{eq:union-loss}
\end{equation}
certifies the inclusion if it is zero. The converse depends on the chosen
families; part~(a) of the following theorem says that suitable ones exist.

\begin{theorem}[Unions of trace boxes]
\label{thm:unions}
Let $N$ be the number of concept names in $\mathcal{K}$, and let $M_A(\tau)$ be
the derived extensions of Section~\ref{sec:data-only} for $\mathcal{K}$ without
its asserted facts.
\begin{enumerate}[label=(\alph*), leftmargin=*]
\item For fixed trajectories, there is a least assignment of subsets of $\Tr$
  to the pairs $(A,\tau)$ that satisfies the asserted facts and all ground
  inclusions with a concept name in the head. Iteration from the empty sets
  reaches it after at most $N\,|\Pi|$ steps. It consists of finite unions of
  trace boxes, which can be stored as families with zero
  loss~\eqref{eq:union-loss} on these inclusions.
\item If $\mathcal{K}$ has a multibox model, then $\mbx$ and $\models$ agree on
  all facts $A(a)@\tau$, and a single multibox model with one latent coordinate
  satisfies exactly the entailed ones. If $\mathcal{K}$ has no constraints, it
  has a multibox model, and deciding $\mathcal{K} \mbx A(a)@\tau$ is in \PTIME.
\item $\mathcal{K}$ has a multibox model iff it is classically satisfiable and
  the sets $M_A(\tau)$ satisfy the constraints. Deciding this is
  \coNP-complete, and deciding $\mathcal{K} \mbx A(a)@\tau$ is \NP-complete.
  Hardness needs one constraint, with $\bot$ on the right, and one timestamp,
  but neither asserted facts nor metric operators.
\end{enumerate}
\end{theorem}

The proof is in Appendix~\ref{app:proofs-measured}. For part~(b), one latent
coordinate gives different individuals different trajectories. An asserted
fact then adds a single trajectory to the region of $A$ and says nothing about
other individuals, so no order of positions has to be chosen. Compared with
Theorem~\ref{thm:geo-np}, entailment without constraints drops from
\coNP-complete to \PTIME: the hardness found there comes from the boxes, not
from the asserted facts as such.

Part~(c) shows what unions cannot repair. Without data properties, the sets
$M_A(\tau)$ violate a constraint only if every individual does, so a multibox
model exists iff $\mathcal{K}$ is classically satisfiable. The Helly
obstruction and the median obstruction of Proposition~\ref{prop:median} thus
disappear. The extension of S3 by a constraint in
Section~\ref{sec:data-only} has a multibox model too, because the region of
\textsf{MaintenanceNeeded} now contains only trajectories with low flow in the
whole window. A constraint on data can still fail at values that no batch shows:
$\exists d.[0,3]_u \sqsubseteq \bot$ with one individual at $-1$ and one at $4$
is classically satisfiable, but $\Tr$ contains trajectories with every value
in between, whatever regions the names denote. Whether some trajectory violates
a constraint is hard to decide for exact extensions; the least boxes of
Theorem~\ref{thm:data}(a) make the test polynomial, at the price of fewer
models.

For S3 the region of the head is a single trace box. For S2, with
\textsf{HighSugarState} and \textsf{PressureDrop} derived by thresholds and one
value per minute, it is a union of 16 boxes from minute~15 on, one per witness.
In general neither extension suffices alone, and the unions can be large.

\begin{proposition}[What the unions need and cost]
\label{prop:unions-need}
\begin{enumerate}[label=(\alph*), leftmargin=*]
\item \emph{Locality.} Let $\mathcal{K}_{\mathrm{lhs}}$ and $\alpha = A(c)@1$
  be as in Proposition~\ref{prop:convexity-obstruction}(b). If every concept
  name denotes at every $\tau$ a set $\pi_\tau^{-1}(Y)$ with $Y \subseteq
  \mathbb{R}^d$ \emph{arbitrary}, every interpretation that satisfies
  $\mathcal{K}_{\mathrm{lhs}}$ satisfies $\alpha$, which is not entailed.
\item \emph{Convexity.} Let $\Pi = \{0,1\}$, and let
  $\mathcal{K}_{\mathrm{dia}}$ consist of $\Diamond_{[-1,0]}\exists d.[0,0]_u
  \sqsubseteq A$ and of data for $a$ with the values $0, 1$ and for $c$ with the
  values $1, 1$ at the two timestamps. If every concept name denotes an
  \emph{arbitrary convex} subset of $\Tr$, every interpretation that satisfies
  $\mathcal{K}_{\mathrm{dia}}$ satisfies $A(c)@1$, which is not entailed.
\item \emph{Size.} Let $\Pi = \{0,\dots,m-1\}$, and let $\mathcal{K}$ contain the
  inclusions $\exists d.[1,1]_u \sqsubseteq A$, $\exists d.[3,3]_u \sqsubseteq A$
  and $\Box_{[-(m-1),0]}A \sqsubseteq D$ and no other data property. Every family of trace boxes
  with union $M_D(m-1)$ has at least $2^m$ members.
\end{enumerate}
\end{proposition}

The union need not be written out for prediction. For one individual,
membership in the least assignment is what forward chaining computes. We
therefore keep local concept names in the calibrated models and read
predictions from the rule bodies.

\begin{remark}[Relation to known results]
\label{rem:union-known}
If $A$ at $\tau$ is read as a predicate over the $d\,|\Pi|$ coordinates of
$\Tr$, ground inclusions become Datalog rules with order constraints against
constants. For Datalog with dense linear order constraints, bottom-up
evaluation is known to end after finitely many steps with a finite
representation~\citep[Theorems~3.14, 3.19 and~3.20]{kanellakis1995}; the
finiteness in part~(a) is an instance. The bound $N\,|\Pi|$, zero loss box by
box and parts~(b) and~(c) are specific to the present setting.
\citet{federico2026multibox} show for an atemporal extension of
$\mathcal{EL}$ with roles, nominals and $\bot$ that satisfiability and
entailment coincide with existence of, and truth in all, multibox
interpretations. Their proof places one point per element of a finite model.
Here a data restriction denotes a full slab of $\Tr$, and a rule has to hold for
all trajectories, which is why constraints behave differently.
\end{remark}

\subsection{Where geometric and classical reasoning part}

Table~\ref{tab:boundary} collects the results. For local boxes, constraints, data or windows
make geometric reasoning differ from classical reasoning, and asserted facts
make it hard. For unions of trace boxes, only constraints on data matter. \citet{leemhuis2026nai} ask which dimension a box model
needs; for the role-free fragment Theorem~\ref{thm:geo-np}(a) gives the
bound $g$. They also leave the complexity of Helly-satisfiability open. By
Proposition~\ref{prop:median} that is a different problem, and
Theorem~\ref{thm:geo-np} does not settle it.
Table~\ref{tab:coverage} relates the results to the running example.

\begin{table}[t]
  \centering
  \caption{Geometric reasoning over explicit traces and complete data, for
    role-free knowledge bases with box-closed right-hand sides and diamonds
    only on the left, with local boxes and with finite unions of trace boxes as regions. A constraint is an inclusion into $\bot$ or into a data
    restriction. The classical counterparts of both problems are in \PTIME\ in every row.}
  \label{tab:boundary}
  \small
  \begin{tabular}{@{}p{0.36\linewidth}p{0.27\linewidth}p{0.14\linewidth}p{0.14\linewidth}@{}}
    \toprule
    Fragment & Agreement with classical entailment & Existence & Entailment \\
    \midrule
    \multicolumn{4}{@{}l}{\emph{Local boxes}} \\[2pt]
    No asserted facts & iff Theorem~\ref{thm:data}(c), without constraints & \PTIME & \PTIME \\[2pt]
    Asserted facts; no data, metric operators or constraints & yes (Proposition~\ref{prop:mm-faithful}) & always & \PTIME \\[2pt]
    Asserted facts, with data or windows; no constraints & not in general & always & \coNP-complete \\[2pt]
    Asserted facts and constraints & not in general & \NP-complete & \coNP-complete \\
    \midrule
    \multicolumn{4}{@{}l}{\emph{Finite unions of trace boxes (Theorem~\ref{thm:unions})}} \\[2pt]
    No constraints, with or without asserted facts & yes & always & \PTIME \\[2pt]
    Constraints, with or without asserted facts & yes, if a model exists & \coNP-complete & \NP-complete \\
    \bottomrule
  \end{tabular}
\end{table}

\begin{table}[tb]
  \centering
  \caption{Coverage of the specifications of Section~\ref{sec:running}
    (\checkmark: the result applies). Soundness covers all four, and the
    zero test of every one of them is also necessary for classical
    satisfaction in the induced interpretation
    (Corollary~\ref{cor:bc-exact}, Proposition~\ref{prop:converse}a). The
    column on Theorem~\ref{thm:data}(c) states whether all geometric models of the
    rule alone classify measured batches as the rule does, with \textsf{PressureDrop} and
    \textsf{HighSugarState} in S2 derived by thresholds. The last
    column refers to the classical check over explicit traces
    (Theorem~\ref{thm:classical}).}
  \label{tab:coverage}
  \begin{tabular}{lccccc}
    \toprule
    Spec. & Thm.~\ref{thm:soundness} & Thm.~\ref{thm:maxwit}
      & zero test $\Leftrightarrow$ sat. & criterion of Thm.~\ref{thm:data}(c) & classical check \\
    \midrule
    S1 & \checkmark & --- & \checkmark & \checkmark & \checkmark \\
    S2 & --- & \checkmark & \checkmark & fails & \checkmark \\
    S3 & \checkmark & --- & \checkmark & fails & \checkmark \\
    K  & \checkmark & --- & \checkmark & \checkmark & \checkmark \\
    \bottomrule
  \end{tabular}
\end{table}
\FloatBarrier

\section{The Classical Check and Its Complexity}
\label{sec:complexity}

A calibrated model can be re-checked by a symbolic reasoner, which decides
classical instead of geometric satisfiability. This section makes the
classical side of Theorem~\ref{thm:geo-np} precise and states what changes if
the trace is not part of the input but only described succinctly.

\begin{definition}[Materialised core]
\label{def:mat}
A knowledge base belongs to the materialised core \TOmegaELmat\ iff it is
box-closed, all
numbers are rationals in binary, and it is read under \emph{closed-world
data} over its active signature: a classical model $\mathcal{J}$ must
satisfy, for all $d \in \ND(\mathcal{K})$ and $\tau \in \Pi$,
\begin{enumerate}[label=(\roman*), leftmargin=*]
\item $\delta_d^{\mathcal{J}}(\tau, a^{\mathcal{J}}) = \bot$ for every
  $a \in \mathrm{Ind}(\mathcal{K})$ such that $\mathcal{A}$ contains no data
  assertion for $(a, d, \tau)$, and
\item $\delta_d^{\mathcal{J}}(\tau, x) = \bot$ for every element $x \in
  \Delta^{\mathcal{J}}$ outside $\{a^{\mathcal{J}} : a \in
  \mathrm{Ind}(\mathcal{K})\}$.
\end{enumerate}
Names and data properties outside the active signature impose no
constraint.
\end{definition}

The closed-world reading is stronger than the open-world reading of
Section~\ref{sec:syntax}, under which the geometric results hold. With
$\Pi = \{0\}$, the knowledge base $\{A \sqsubseteq \exists d.[0,1]_u,\
A(a)@0\}$ without data assertions is satisfiable in the sense of
Section~\ref{sec:syntax}, has a geometric model ($\mathbf{B}_A(0) = [0,1]$ on
$k_d$, $a^{\mathcal{I}}(0)_{k_d} = 0$), and is unsatisfiable under
Definition~\ref{def:mat}. The two readings agree when there is at least one
individual and the data are complete,
which is how a calibrated model is exported to a reasoner.

\begin{lemma}[Export under complete data]
\label{lem:export}
Let $\mathcal{K}$ be role-free with $\mathrm{Ind}(\mathcal{K}) \neq
\emptyset$, and let its ABox contain, for every $a \in \mathrm{Ind}(\mathcal{K})$,
$d \in \ND(\mathcal{K})$ and $\tau \in \Pi$, data assertions for $(a, d,
\tau)$ with a single converted value. If $\mathcal{J}$ is a model of
$\mathcal{K}$ in the sense of Section~\ref{sec:syntax}, then its restriction
to $\{a^{\mathcal{J}} : a \in \mathrm{Ind}(\mathcal{K})\}$ is a model of
$\mathcal{K}$ that satisfies clauses~(i) and~(ii). In particular, if
$\mathcal{K}$ is box-closed and $\mathcal{I}$ is a coordinate-aligned
geometric interpretation with zero loss on every axiom of $\mathcal{K}$, as
in Theorem~\ref{thm:soundness}, the restriction of
$\mathcal{J}_{\mathcal{I}}$ to the trajectories of the active individuals
is a closed-world model.
\end{lemma}

The proof is in Appendix~\ref{app:export}.
All round trips of Section~\ref{sec:eval} export complete data. Calibrated
parameters are dyadic rationals; a rounded threshold in an export can move a
measurement across a boundary, so our round trips evaluate the threshold
predicates before the export.

We consider two input formats.
\emph{Explicit traces:} $\Pi$ is listed and every assertion carries a single
timestamp.
\emph{Implicit traces:} $\Pi = \Pi_{h,N} = \{0, h, 2h, \dots, Nh\}$ is given
by a rational $h > 0$ and an integer $N$, both in binary, and the ABox may
use \emph{interval form} $C(a)@[t_1,t_2]$ and $d(a,v,u)@[t_1,t_2]$, which
abbreviate the same assertion at every $\tau \in \Pi \cap [t_1,t_2]$. This is
how regularly sampled telemetry is stored: a sampling rate, a duration, and
runs of constant values.

\begin{theorem}[Classical satisfiability]
\label{thm:classical}
Over explicit traces, satisfiability of \TOmegaELmat\ knowledge bases is
\PTIME-complete, also with additional inclusions $C \sqcap \Diamond_I B
\sqsubseteq D$, and \NP-complete with additional inclusions $C \sqsubseteq
\Diamond_I D$, where $B, C, D \in \Cbc$. Over implicit traces the three
problems are \EXPTIME-, \EXPTIME- and \NEXPTIME-complete. The lower bounds
hold for a single individual without data properties; the \EXPTIME\ bound
needs only point windows $\Box_{[-c,-c]}$ with integers $c > 0$ on left-hand
sides.
\end{theorem}

The proofs are in Appendix~\ref{app:complexity}. The upper bounds come from
forward chaining, since the TBox becomes a set of Horn rules over facts
$P(a)@\tau$; atomic entailment is read off the same least model. The lower
bound over implicit traces is a reduction from countdown
games~\citep{jurdzinski2008lmcs}. It uses both the binary length of the trace and
binary window offsets.

\paragraph{Diamonds.}
A diamond on the left costs nothing, because it can be compiled into the
core; a diamond on the right introduces a choice of witness. The compilation
is sound for classical satisfiability only. Applied before a geometric
optimisation, it can destroy geometric models, because the auxiliary name
denotes a union over witnesses
(Appendix~\ref{app:diamonds}). Theorem~\ref{thm:maxwit} avoids this by
testing every witness.

\paragraph{Comparison with other formalisms.}
Over the unbounded rational line, consistency in DatalogMTL is
\EXPSPACE-complete already for propositional programs, and it becomes
undecidable with diamonds in rule heads~\citep{brandt2018jair}. A finite
trace with a binary bound brings the two problems down to \EXPTIME\ and
\NEXPTIME.

\paragraph{Two sources of hardness.}
Together with Theorem~\ref{thm:geo-np} this separates two effects. Classical
satisfiability becomes hard through right-hand diamonds or through succinct
traces. Geometric satisfiability is hard already over a single
explicit timestamp, where classical satisfiability is Horn satisfiability:
the hardness comes from the shape of the regions, and with unions of trace
boxes it disappears for entailment without constraints
(Theorem~\ref{thm:unions}). A knowledge base that
passes the classical check may therefore still have no zero-loss model, and
a training run that does not reach zero loss does not show which of the two
is the reason. Data complexity, with a fixed TBox, is a separate question that
we do not address.

\section{Empirical Evaluation}
\label{sec:eval}

The experiments illustrate the theory on data whose generating process is
known; none of the results of Sections~\ref{sec:soundness}--\ref{sec:complexity}
depends on them. They ask three questions. \emph{E1}: can
the thresholds of S1 and S3 be calibrated from noisy data with a zero-loss
certificate, and what does it cost to read predictions from local head
boxes instead of rule bodies? \emph{E1a}: what does the certificate protect
when the domain axiom K binds, and what does it miss when K is false?
\emph{E2}: which regions reproduce the rules if they are learned from labels
without the rules? We know of no public
benchmark that combines metric windows and continuous data
with symbolic ground truth, so all data are synthetic and generated by the
released scripts; the execution environment and a map from every reported
number to its script and result file are in
Appendix~\ref{app:checklist}. The calibrated models of E1 and E1a are direct
parametrisations of the rules by their thresholds, with data coordinates only
and without asserted facts, which is the setting of Theorem~\ref{thm:data}. These
experiments therefore measure the value of the certificate, of the
time-dependent semantics and of correct or misspecified domain axioms, not
an advantage of geometric over direct parametrisation; only E2 learns regions
without the rules.

Inference respects how the material is shared. In E1 the 27 settings of a
seed share the clean batches, so a seed is one independent data generation;
we compare methods over 20 seed blocks (the five main seeds and 15
additional ones), in E1a over 40 blocks of seed and $\theta_3^*$, and in E2 over
20 seeds. We
report mean block differences with 95\% percentile bootstrap intervals and
exact sign-flip tests with Holm's correction. Pooled counts that reuse test data across settings are
descriptive. The block-level results and the protocol are in
Appendix~\ref{app:exp-stats}.

\subsection{E1: Calibration, round trip and the cost of local heads}
\label{sec:eval-cal}

\paragraph{Setup.}
Each batch is logged once per minute for 40 minutes. Its sugar series is an
autoregressive process around a batch-specific level in $[105, 180]$\,g/L;
its flow has a level in $[7, 12]$\,L/min and, with probability 0.8, one to
three low-flow episodes of 4 to 14 minutes at 0.5 to 4.5\,L/min, both with
process noise. Labels follow S1 and S3 with $\theta_1^* = 120$,
$\theta_3^* = 150$, $\phi^* = 5$ and the given window $\Box_{[-5,0]}$;
about 5.6\% of the timestamps are \textsf{MaintenanceNeeded}. The learner
sees measurements with Gaussian noise ($3\eta$\,g/L and $0.5\eta$\,L/min,
$\eta \in \{0,1,2\}$) and labels flipped with probability $p \in \{0,
0.05, 0.15\}$, with $n \in \{10, 40, 160\}$ training batches and 200 test
batches scored against the noise-free labels (27 settings, five seeds;
details in Appendix~\ref{app:exp-e1}). The two sugar thresholds are 30\,g/L
apart, so K does not bind here: the calibration without K gives the same
result in all 135 runs. E1 therefore tests calibration and the choice of
predictor; the effect of K is the subject of E1a.

\paragraph{Calibrated model.}
The constants $\Theta = (\theta_1, \theta_3, \phi)$ are parameters,
initialised at the stale values $(110, 140, 4)$. The geometric
interpretation has dimension $d = 2$ (sugar and flow, identity read-outs;
\textsf{Batch} is read as $\top$) and the concept boxes
\[
  \mathbf{B}_{\mathrm{High}}(\tau) = [\theta_1, +\infty] \times \mathbb{R},
  \qquad
  \mathbf{B}_{\mathrm{Maint}}(\tau) = [\theta_3, +\infty] \times [-\infty, \phi],
\]
the least head boxes of S1 and S3 (Proposition~\ref{prop:headbox}); for $\theta_3
\geq \theta_1$ they are also the boxes $\mathbf{B}^\circ$ of
Theorem~\ref{thm:data} for S1, S3 and K. S1 and
S3 then have zero loss by construction, and K contributes
$[\theta_1 - \theta_3]_+$ per timestamp. Predictions are read from the rule
bodies (Section~\ref{sec:faith-mm}); the inclusion loss between the two
bodies is the same term, so it also certifies K for the predictions
(Proposition~\ref{prop:rule-cert}).

What K does to the answers is easiest to see in the least model. With
complete measurements and no other sources of the two heads, K changes
the least extension of \textsf{HighSugarState} from the matches $B_1$ of
the body of S1 to $B_1 \cup B_3$, where $B_3$ are the matches of S3; the
knowledge base remains classically satisfiable for every choice of
thresholds. In the geometric model, by contrast, the box of
\textsf{HighSugarState} is fixed by $\theta_1$, and for $\theta_3 <
\theta_1$ it violates K. On independent real coordinates the body of S3 is
contained in that of S1 on the whole trajectory space iff $\theta_3 \geq
\theta_1$ (for the converse, take constant low flow and a sugar value in
$[\theta_3, \theta_1)$). Enforcing this ordering therefore makes the least
extension of \textsf{HighSugarState} invariant under K for every input
trace: the certificate protects the answers of S1, not the satisfiability
of the knowledge base, which is never at stake.

Labels enter through the \emph{signed depth} of the observed trajectory in
the body boxes, for S3
\[
  \mu_{\mathrm{Maint}}(\xi, \tau) = \min\Bigl(\bigl(\xi(\tau)_{\mathrm{sugar}} - \theta_3\bigr)/s_0,\
     \min_{\tau' \in \Pi \cap [\tau - 5, \tau]} \bigl(\phi - \xi(\tau')_{\mathrm{flow}}\bigr)\Bigr),
\]
with $s_0 = 10$\,g/L, which is non-negative iff $\xi$ satisfies the body.
A noise-aware logistic model $\tilde q_C = \hat p_C + (1 - 2\hat
p_C)\,\sigma(\alpha_C \mu_C)$ with learnable slope $\alpha_C$ and flip rate
$\hat p_C < \frac12$ turns depths into label probabilities. The calibrated
model minimises the binary cross-entropy $\mathcal{L}_{\mathrm{sup}}$ of
both concepts by projected Adam: after every step, $(\theta_1, \theta_3)$
is projected onto the set $\theta_3 \geq \theta_1$ (both are set to their
mean if the order is violated). The loss $[\theta_1 - \theta_3]_+$ of K is
therefore exactly zero at every iterate, and Theorem~\ref{thm:soundness}
and Proposition~\ref{prop:rule-cert} apply to every calibrated model.

\paragraph{Baselines.}
\emph{Unconstrained} omits the projection, so K is not enforced.
\emph{Window-collapsed} replaces the window of S3 by the current timestamp,
which is what a semantics with time-invariant data values amounts to.
\emph{Stale rules} keeps the initial constants. \emph{MLP} is a two-output
network on the current sugar value and the six flow values of the window,
and \emph{MLP (noise-aware)} adds the noise channel of the calibrated model.

\begin{figure}[t]
  \centering
  \includegraphics{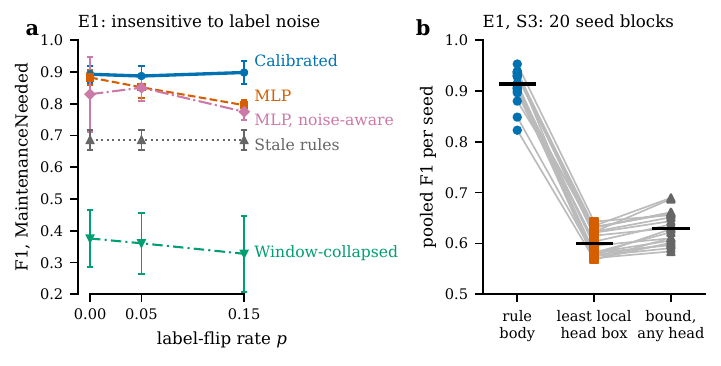}
  \caption{E1. (a)~F1 for \textsf{MaintenanceNeeded} against the label-flip
    rate; points are means over five seeds of the per-seed averages over
    the nine noise and size settings, bars one standard deviation across
    seeds. (b)~S3: pooled F1 per seed block (20 blocks) of the calibrated
    rule body, of its least local head box with the same parameters, and
    the upper bound that holds for every local head satisfying S3 on the
    whole trajectory space; grey lines join the values of one block, black
    ticks are medians.}
  \label{fig:experiments}
\end{figure}

\begin{table}[t]
  \centering
  \caption{E1, means over all 27 noise and size settings and five seeds (135 runs per
    model); in parentheses the standard deviation across seeds of the per-seed means.
    ``Viol.\ of K'' counts runs in which some test timestamp is predicted
    \textsf{MaintenanceNeeded} but not \textsf{HighSugarState}. Errors are in g/L and L/min.}
  \label{tab:e1}
  \begin{tabular}{@{}lllrlll@{}}
    \toprule
    Model & Acc.\ High & F1 Maint. & Viol.\ of K & $|\hat\theta_1 - \theta_1^*|$ & $|\hat\theta_3 - \theta_3^*|$ & $|\hat\phi - \phi^*|$ \\
    \midrule
    Calibrated (ours) & 0.969 (0.003) & 0.893 (0.028) & 0 / 135 & 0.38 (0.12) & 1.93 (0.74) & 1.26 (0.54) \\
    Unconstrained & 0.969 (0.003) & 0.893 (0.028) & 0 / 135 & 0.38 (0.12) & 1.93 (0.74) & 1.26 (0.54) \\
    Window-collapsed & 0.969 (0.003) & 0.355 (0.098) & 0 / 135 & 0.38 (0.12) & 19.10 (4.93) & 1.88 (1.18) \\
    Stale rules & 0.878 (0.010) & 0.686 (0.032) & 0 / 135 & 10.00 & 10.00 & 1.00 \\
    MLP & 0.949 (0.007) & 0.843 (0.017) & 45 / 135 & --- & --- & --- \\
    MLP (noise-aware) & 0.950 (0.006) & 0.818 (0.027) & 36 / 135 & --- & --- & --- \\
    \bottomrule
  \end{tabular}
\end{table}

\paragraph{Calibration.}
Calibration recovers the sugar thresholds to within 0.38 and 1.93\,g/L on
average (0.13 and 0.50\,g/L with 160 batches) and raises the F1 for
\textsf{MaintenanceNeeded} from 0.686 for the stale rules to 0.893
(Table~\ref{tab:e1}). It is insensitive to label noise up to $p = 0.15$,
where the MLP drops from 0.882 to 0.795 (Figure~\ref{fig:experiments}a).
Over the 20 seed blocks the calibrated model is ahead of the stale rules
by 0.215 in F1 (95\% interval $[0.194, 0.234]$, all blocks) and of the MLP
by 0.060 ($[0.047, 0.072]$, 19 of 20 blocks; Holm-adjusted sign-flip $p <
10^{-5}$ for all four alternatives).
The noise-aware MLP does not close this gap, which points to the
parametrisation by three constants within a fixed window as the source of the
robustness. We did not run the rule model without its noise channel, so the
two contributions are not separated. The flow threshold is identified only up to a gap in
the data, and in 118 of 135 runs the estimate lies inside the set of
values consistent with the clean labels (Appendix~\ref{app:exp-e1}).
Collapsing the window to the current timestamp lowers the F1 to 0.355,
because window-dependent labels are then explained by the current flow
alone; this baseline recalibrates the thresholds and so measures the cost
of time-invariant data, not of locality. The calibrated model never
violates K; the two MLPs violate it on some test timestamp in 45 and 36 of
the 135 runs.

\paragraph{The rule body, not the head box, is the predictor.}
On the test data of the five main seeds (135 runs, 1{,}080{,}000
timestamps, in which the same clean batches recur in the nine noise settings), the calibrated body of S3 holds at 5.6\% of the timestamps and
its least local head box $\mathbf{B}_{\mathrm{Maint}}$ at 11.3\%. Of the
61{,}508 additional classifications, 97.9\% are negative under the
noise-free label, and with identical parameters the pooled F1 drops from
0.890 for the body to 0.603 for the head box. Since the projection of the
body is a box, Corollary~\ref{cor:three} places all additional
classifications in $E^{\mathrm{temp}}_\tau$: they stem from the window
alone. By Theorem~\ref{thm:data} they appear in every geometric model of the
calibrated rules, whatever its dimension. Nor does another shape of the state
region remove them: every local head that satisfies S3 on the whole trajectory space
keeps all 67{,}143 false positives of the least head box, and with the
59{,}481 positive labels its pooled F1 is at most $2 \cdot 59{,}481 /
(2 \cdot 59{,}481 + 67{,}143) \approx 0.639$, even if it recovered every
missed positive. The bound assumes the calibrated bodies and the state
representation fixed and the inclusion enforced on the whole trajectory
space; it describes these pooled data. Figure~\ref{fig:experiments}b
repeats the comparison for each of the 20 seed blocks: the mean F1 difference between body and least
head box is 0.307 (95\% bootstrap interval $[0.294, 0.319]$), positive in
all 20 blocks and in 538 of the 540 cells, and the bound for any local head
lies at least 0.190 below the body in every block.

\paragraph{The size of the gap depends on the episodes.}
Theorem~\ref{thm:data} says that the excess is forced, not how large it is.
Its size depends on how long the flow stays low compared with the
window. To show this we apply the rules with the true constants to noise-free
batches and vary only the length of the low-flow episodes (five seeds of
2{,}000 batches each; body and head box then differ by the window
alone). The F1 of the least head box is 0.28 for episodes of 4 to 6
minutes, 0.67 for 4 to 14 minutes as in E1, 0.82 for 10 to 20 minutes, 0.89
for 20 to 30 minutes and 0.90 for 30 to 40 minutes
(Table~\ref{tab:episodes}). The value 0.603 above thus describes the
process that we simulated. A head box is a poor predictor when episodes are
about as long as the window and a fair one when they are much longer.

\paragraph{Round trip.}
For seed~0 of each setting we exported the calibrated rules
\[
  \mathit{High} \leftarrow \mathit{SugarGE}_{\theta_1}, \qquad
  \mathit{Maint} \leftarrow \mathit{SugarGE}_{\theta_3},
    \boxminus_{[0,5]}\mathit{FlowLE}_{\phi}, \qquad
  \mathit{Viol} \leftarrow \mathit{Maint}, \mathit{SugarLT}_{\theta_1}
\]
with the first 60 test batches to MeTeoR, with the threshold predicates
computed before the export, so the round trip checks the temporal and
logical part of the rules. All 129{,}600 truth values that MeTeoR
materialised at the logged minutes agreed with the rule bodies evaluated in
the trace space, and no \textit{Viol} fact was derived. Since agreement
follows from Lemma~\ref{lem:timeenc}, this is a test of the implementation and
of the export, not additional evidence for the theory. The time encoding
and its limits are in Appendix~\ref{app:exp-time}.

\subsection{E1a: When the domain axiom binds, and when it is false}
\label{sec:eval-e1a}

\begin{figure}[t]
  \centering
  \includegraphics{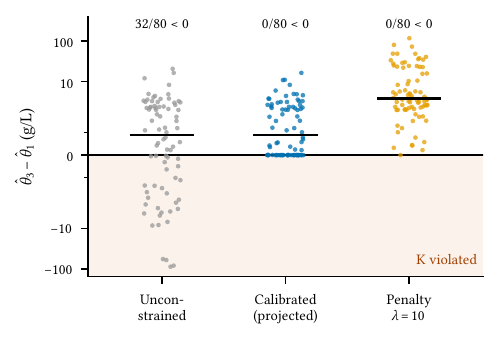}
  \caption{E1a: calibrated $\hat\theta_3 - \hat\theta_1$ in each of the
    80 runs per model (black: median; symmetric-log axis, linear within
    $\pm 2$\,g/L); values below zero violate K.}
  \label{fig:eval-summary}
\end{figure}

E1a moves the sugar thresholds together, $\theta_3^* \in \{120, 122\}$ with
$\theta_1^* = 120$, on smaller and noisier training sets (80 runs per
model). Since \textsf{MaintenanceNeeded} is rare, $\hat\theta_3$ is poorly
determined from few batches. The unconstrained calibration ends with
$\hat\theta_3 < \hat\theta_1$ in 32 of the 80 runs and then predicts
\textsf{MaintenanceNeeded} without \textsf{HighSugarState} on test
timestamps in 29 of them; in the round trips of two such settings MeTeoR
derives \textit{Viol} at 29 pairs of batch and minute. The calibrated
model never violates K, and the axiom carries information from the
frequent concept to the rare one: the mean error of $\hat\theta_3$ falls
from 6.8 to 2.5\,g/L, at a cost of 0.2\,g/L for $\hat\theta_1$ and an F1
change of $+0.004$ (Table~\ref{tab:e1a}, Figure~\ref{fig:eval-summary}).
Over 40 blocks, projection lowers the error of $\hat\theta_3$ by
2.89\,g/L on average ($[0.73, 5.64]$; lower in 32 blocks, higher in 6; Holm-adjusted
$p = 0.005$). The median difference is only 0.36\,g/L: in most blocks K
hardly binds, and the mean gain comes from a few blocks in which the
unconstrained $\hat\theta_3$ is far off. Projection raises the error of $\hat\theta_1$ by 0.24\,g/L ($[0.04,
0.51]$, with mixed directions); the F1 difference, $+0.003$ ($[-0.003,
0.008]$), shows neither an advantage nor equivalence. Against a penalty
$\lambda [\theta_1 - \theta_3]_+/s_0$ with $\lambda = 10$ and a single
projection at the end, the projected calibration lowers the error of
$\hat\theta_3$ by 3.89\,g/L and raises the F1 by 0.054, and it is ahead of
both MLPs in F1 in all 40 blocks (Holm-adjusted $p \leq 2.1 \cdot 10^{-6}$
for these four comparisons). The gain persists under small changes of the
starting point, by up to 5\,g/L around a common start below both thresholds; we did not
test distant starts. How the constraint is enforced matters: this penalty,
run with the same step size, is unstable once the constraint binds, while a
tuned penalty found in a sensitivity analysis reaches slightly better end
values (Appendix~\ref{app:exp-e1a}).

\paragraph{A false axiom passes every zero test.}
With $\theta_3^* = 115 < \theta_1^*$, K is false in the data. The
projected calibration still certifies the knowledge base with K, but only
by biasing the frequent concept: the mean absolute error of $\hat\theta_1$
rises from 1.2 to 4.2\,g/L, while the F1 for \textsf{MaintenanceNeeded}
stays at 0.936 (0.935 without K). The misspecification is invisible in the
usual metric. Note the distinction between a \emph{parameter violation}
$\hat\theta_3 < \hat\theta_1$, which makes the loss of K positive, and an
\emph{observed violation}, a timestamp at which the raw bodies give
\textsf{MaintenanceNeeded} but not \textsf{HighSugarState}; with K in the
knowledge base, the latter is no inconsistency, since the reasoner simply
derives \textsf{HighSugarState} as well.

\begin{table}[t]
  \centering
  \caption{E1a, tight threshold gap ($\theta_3^* \in \{120, 122\}$, 80 runs per model); means
    with standard deviations across seeds. ``$\hat\theta_3 < \hat\theta_1$'' counts runs whose
    calibrated constants violate K themselves.}
  \label{tab:e1a}
  \begin{tabular}{@{}lllrrll@{}}
    \toprule
    Model & Acc.\ High & F1 Maint. & $\hat\theta_3 < \hat\theta_1$ & Viol.\ of K & $|\hat\theta_1 - \theta_1^*|$ & $|\hat\theta_3 - \theta_3^*|$ \\
    \midrule
    Calibrated (ours) & 0.948 (0.003) & 0.933 (0.029) & 0 / 80 & 0 / 80 & 1.32 (0.90) & 2.54 (1.24) \\
    Penalty, $\lambda = 10$ & 0.928 (0.020) & 0.844 (0.061) & 0 / 80 & 0 / 80 & 5.41 (3.84) & 8.22 (1.93) \\
    Unconstrained & 0.949 (0.003) & 0.929 (0.025) & 32 / 80 & 29 / 80 & 1.11 (0.74) & 6.82 (7.21) \\
    MLP & 0.919 (0.006) & 0.849 (0.023) & --- & 77 / 80 & --- & --- \\
    MLP (noise-aware) & 0.917 (0.009) & 0.846 (0.025) & --- & 78 / 80 & --- & --- \\
    \bottomrule
  \end{tabular}
\end{table}

\subsection{E2: Regions learned from labels}
\label{sec:eval-regions}

In E1 and E1a the form of the rules is given and only their constants are
learned. E2 drops the rules and asks which regions for a head can take their
place.

\paragraph{Setup.}
A region is a union of 1 to 16 boxes with free bounds, the same at every
timestamp, either over the current measurements (\emph{local}) or over all
measurements in the window of the rule (\emph{non-local}). The learner is given
the two measurements and the window length, but neither a threshold nor which
measurement matters at which minute. For S3 we use the data of E1 ($\eta = 1$,
$p = 0.05$, $n = 160$). For S2 we generate batches of 60 minutes with one
pressure drop of 4 to 10 minutes each, sugar values with noise of 3\,g/L and
5\% flipped labels, with \textsf{HighSugarState} and \textsf{PressureDrop} read
as thresholds on sugar and pressure. The regions are fitted with the signed
depth and the noise-aware model of E1. The training settings were chosen on
three separate development seeds, and the five comparisons below were fixed
before the 20 main seeds were run (Appendix~\ref{app:exp-regions}). For
reference we also calibrate the rules themselves on the same data.

\begin{figure}[t]
  \centering
  \includegraphics{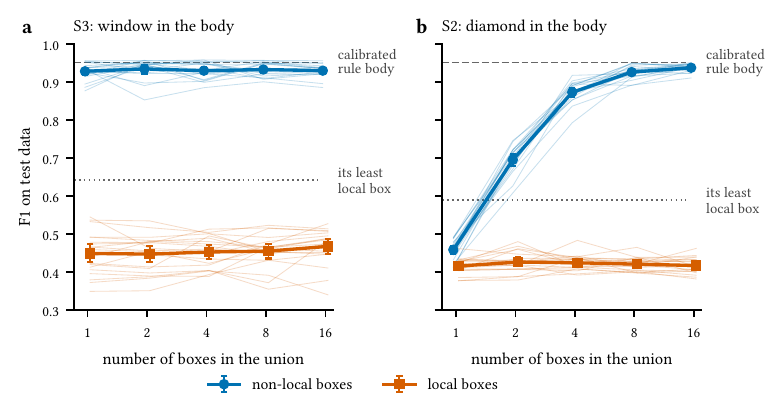}
  \caption{E2, regions learned from noisy labels: F1 on the test data against
    the number of boxes in the union for (a)~S3 and (b)~S2. Non-local boxes
    bound all measurements in the window of the rule, local boxes those at the
    evaluation timestamp. Thick lines are means over 20 seeds with 95\%
    bootstrap intervals, thin lines single seeds; dashed: calibrated rule body,
    dotted: its least local box, both on the same timestamps.}
  \label{fig:regions}
\end{figure}

\paragraph{Results.}
The learned regions follow the theory (Figure~\ref{fig:regions}). For S3, whose
derived extension is one trace box, a single non-local box reaches a mean F1 of
0.929, whereas 16 local boxes reach 0.467 (difference 0.461, 95\% interval
$[0.442, 0.483]$), and further boxes help neither class. The gap is not one of
capacity: the non-local box has 24 bounds, the 16 local ones have 64. For S2
both ingredients of Theorem~\ref{thm:unions} are needed: one non-local box
reaches 0.458 and 16 local boxes 0.417, but 16 non-local boxes reach 0.938
(differences 0.480, $[0.469, 0.491]$, and 0.521, $[0.511, 0.531]$). These three
differences are positive for all 20 seeds (Holm-adjusted sign-flip $p <
10^{-5}$). The learned regions stay slightly below the calibrated rule bodies,
which know the form of the rule: by 0.023 ($[0.014, 0.034]$, one box) for S3 and
by 0.014 ($[0.011, 0.017]$, 16 boxes) for S2 (Holm-adjusted $p < 10^{-4}$).

The learned local regions even fall below the least local box of the calibrated
rules, because they are fitted to the likelihood of the labels and not to F1.
When the faces of every region are moved by the common shift that is best on the
test labels, the local regions reach mean F1 values of at most 0.645 (S3) and
0.595 (S2), the level of the least local box (0.642 and 0.589), and the
comparisons keep their direction (Table~\ref{tab:e4-learned}).

If the regions are computed from the calibrated rules instead of learned, the
pattern is exact. For the 540 calibrations of E1 and the 20 calibrations of S2,
the least assignment of Theorem~\ref{thm:unions}(a) agrees with the rule bodies
on all 4{,}560{,}000 test timestamps. This follows from the theorem and only
checks the implementation. For S2 the least single trace box is no better than
the least local one (F1 0.516 against 0.951 for the rule body), as
Remark~\ref{rem:geometries}(b) predicts.

\paragraph{Scope.}
The learned regions carry no certificate: no axiom is enforced, so nothing
guarantees zero loss. E2 shows that unions of trace boxes can be learned
approximately by gradient descent for two rules, at one noise level each and
with the window given, and that up to 16 local boxes are no substitute. It does
not show that a whole knowledge base can be learned in this form.

\section{Discussion and Conclusion}
\label{sec:discussion}

\paragraph{Certificate, predictor and validation.}
The central guarantee is one-directional: zero loss yields a classical
model of the calibrated knowledge base, a certificate of its consistency.
The converse fails, because boxes have Helly number two and concept names
are local (Section~\ref{sec:faith}), so a positive loss may reflect a real
violation or only the inability of boxes to separate concepts; the symbolic
check of Section~\ref{sec:complexity} is the complement. The certified
model is not the predictor either. Over measured data, all geometric models
share the classifications of the least box assignment, and these exceed the
rule bodies as soon as a derived state depends on the past or is not a box
(Theorem~\ref{thm:data}). Conclusions about individuals are therefore read from the rule
bodies, which give the least model of rule-style knowledge bases. Whether
they are correct for the process that generated the data is a third
question, which only reference labels answer. The experiments illustrate
this separation: the body outperforms every local head in all
seed blocks, by a margin that depends on the length of the episodes, and
a misspecified axiom passes every zero test while it biases
the threshold of the frequent concept.

\paragraph{Restoring agreement with the rule bodies.}
Which expressive means would remove the excess depends on its source. For
S3 a single non-local trace box, the box of the body itself, suffices; for
the static obstruction of Proposition~\ref{prop:convexity-obstruction}(a)
several local boxes suffice, as unions of boxes for atemporal description
logics~\citep{federico2026multibox} suggest. S2 needs both, one trace
box per witness. Finite unions of trace boxes suffice for every knowledge base
without constraints and make entailment polynomial
(Theorem~\ref{thm:unions}), and for the class neither non-locality nor
non-convexity can be dropped (Proposition~\ref{prop:unions-need}). They do not
replace the rule bodies as predictors: the unions can be exponentially large,
and with constraints on data it is \coNP-complete to decide whether a model
exists. In E2, regions learned from labels follow the same pattern. Temporal cone models preserve
satisfiability~\citep{leemhuis2024} but give no guarantee of agreement
with a least model for this fragment.

\paragraph{Consequences for training.}
With asserted facts, finding a zero-loss embedding is \NP-hard already with
one latent coordinate and one timestamp (Theorem~\ref{thm:geo-np}). No
polynomial-time training procedure can therefore be expected to find one whenever it exists,
and a run that ends with positive loss does not distinguish between an
unrepresentable knowledge base and a local optimum. The bound of $g$ latent coordinates
limits what additional dimensions can contribute. Without asserted facts neither
problem arises: the least assignment can be computed directly, and only the
thresholds remain to be learned.

\paragraph{Alignment.}
Exactness rests on each data property reading one axis of the coordinates
in which the boxes are axis-aligned; any fixed invertible linear transform
of the raw coordinates may serve, but a read-out direction off these axes
breaks Lemma~\ref{lem:slab}. Whether an approximate guarantee survives a
controlled departure from alignment is an open question that arises
for wide sensor arrays.

\paragraph{Limitations.}
Theorems~\ref{thm:data} and~\ref{thm:geo-np} assume knowledge bases without
roles, explicit traces, complete measurements and no diamonds on the
right-hand side. For right-hand diamonds the witness test certifies
satisfaction (Theorem~\ref{thm:minwit}), but we do not know which
classifications are forced. The complexity of geometric entailment over succinct traces, with
missing measurements, or for a fixed TBox is open. The certificates concern
exactly zero loss; a small positive loss certifies nothing
(Remark~\ref{rem:small-loss}), so certification needs a projection or an
exact construction, as in E1. All experiments are synthetic, with window lengths given and not
learned. In E1 and E1a the calibrated model is a direct parametrisation of the
rules; they measure the value of the certificate, of time-dependent data
and of the domain axioms, not an advantage of geometric learning. E2 learns
regions without the rules, but only for two rules at one noise level each, and
the learned regions carry no certificate. Label
noise was symmetric. The flow threshold of E1 is identified only up to a
gap in the data, and the E1a penalty settings were chosen on the same
data.

\paragraph{Outlook.}
The round-trip workflow fits an OWL~2~DL backbone such as
DMFO~\citep{redlich2026dmfo}, with MeTeoR and SHACL on the symbolic side.
The main next steps are a study on real plant telemetry, an extension of
Theorem~\ref{thm:data} to roles beyond the rectangular relations of
Definition~\ref{def:geo}, and heuristics for the \NP-hard case that report
which constraint cannot be met.

\section*{Acknowledgments}
We thank the AgriFoodLoop consortium and agency partners. This work was
carried out within the project AgriFoodLoop (FKZ 01MN26010A), funded by the
German Federal Ministry of Research, Technology and Space (BMFTR) in the
GreenTech Innovation Competition (DLR Projekttr\"ager); the project's domains
and use cases motivated the running example.

\bibliographystyle{plainnat}
\bibliography{references}

\appendix
\section{Proofs for Sections~\ref{sec:soundness} to~\ref{sec:measured}}

\subsection{Sections~\ref{sec:soundness} and~\ref{sec:faith}}
\label{app:proofs-faith}

\paragraph{Proposition~\ref{prop:converse}(b) and (c).}
(b) Theorem~\ref{thm:minwit} gives one direction. Conversely, if the window
is empty, satisfaction forces $\hB_C^{\mathcal{I}}(\tau) = \emptyset$ and the
loss is $\dsub(\emptyset,\emptyset) = 0$; the same holds whenever
$\hB_C^{\mathcal{I}}(\tau) = \emptyset$. Otherwise suppose that no witness
$\tau'$ has $\hB_C^{\mathcal{I}}(\tau) \subseteq
\denot{D}^{\mathcal{I},\tau'} = \pi_{\tau'}^{-1}(Y_{\tau'})$, and pick
$\xi^{\tau'} \in \hB_C^{\mathcal{I}}(\tau)$ with $\xi^{\tau'}(\tau') \notin
Y_{\tau'}$. The box $\hB_C^{\mathcal{I}}(\tau)$ is a product over the
timestamps, so the trajectory that agrees with $\xi^{\tau'}$ at each
witness $\tau'$ and with any point of the box elsewhere lies in it, and it
lies in no $\denot{D}^{\mathcal{I},\tau'}$, contradicting satisfaction.
(c) At $\tau = 0$ both timestamps are witnesses;
$\denot{D}^{\mathcal{I},0} = \{\xi : \xi(0) \in [0,1]\}$, since the window
of $\Box_{[-1,-1]}$ is empty at $0$, and $\denot{D}^{\mathcal{I},1} = \{\xi :
\xi(0) \in [1,2]\}$. Their union contains $\denot{C}^{\mathcal{I},0} =
\{\xi : \xi(0) \in [0,2]\}$, but neither does; at $\tau = 1$ the left-hand
side is empty.

\paragraph{Proposition~\ref{thm:faithful}.}
Let $\mathcal{J} \models \mathcal{K}$. Define $\mathcal{I}$ by
$\mathbf{B}_A^{\mathcal{I}}(\tau) := \mathbb{R}^d$ for all concept names and
timestamps, $\mathbf{R}_r^{\mathcal{I}}(\tau) := \mathbb{R}^{2d}$, and
$a^{\mathcal{I}}(\tau)_{k_d} := \varphi_d^{-1}(\delta_d^{\mathcal{J}}(\tau,
a^{\mathcal{J}}))$ whenever this value is not $\bot$, all other coordinates
being $0$.
\emph{Inclusions.} By emptiness-freeness, every right-hand side $D$ is built
from $\top$, concept names, $\sqcap$ and $\Box_I$, so $\denot{D}^{\mathcal{I},
\tau} = \Tr$ for all $\tau$ and the inclusion loss is $0$.
\emph{Concept assertions} $C(a)@\tau$. The concept names in $C$ denote
$\Tr$. Each data restriction $\exists d.[\alpha,\beta]_u$ that $C$ imposes at
a timestamp $\tau'$ is satisfied in $\mathcal{J}$ by $a^{\mathcal{J}}$, so
the value $\delta_d^{\mathcal{J}}(\tau', a^{\mathcal{J}})$ is in
$[\alpha,\beta]_u$, and by construction $\delta_d^{\mathcal{I}}(\tau',
a^{\mathcal{I}})$ is the same value. Because the coordinates $k_d$ are
distinct, the constraints of different data properties do not interfere.
Hence $a^{\mathcal{I}} \in \denot{C}^{\mathcal{I},\tau} = \hB_C^{\mathcal{I}}(\tau)$.
\emph{Data and role assertions} hold by construction.

\paragraph{Proposition~\ref{prop:leastassign}.}
Every body is monotone in $\mathbf{B}$, since concept names occur in it only
positively and $\sqcap$, $\Box_I$ and $\Diamond_I$ are monotone; projection,
union and bounding box preserve inclusion, so $T$ is monotone, and it is
inflationary by construction. Let $\mathbf{B}'$ satisfy $\mathcal{P}$ and
$\mathcal{F}$. Then $F_{A,\tau} \subseteq \mathbf{B}'_A(\tau)$, and
$S_{A,\tau}(\mathbf{B}') \subseteq \pi_\tau^{-1}(\mathbf{B}'_A(\tau))$, hence
$\pi_\tau(S_{A,\tau}(\mathbf{B}')) \subseteq \mathbf{B}'_A(\tau)$; so
$T(\mathbf{B}') = \mathbf{B}'$, and by monotonicity every iterate from the
empty assignment lies below $\mathbf{B}'$. Conversely, a fixed point of $T$
contains $F_{A,\tau}$ and $\pi_\tau(S_{A,\tau})$ in each component, so by
the Galois connection it satisfies $\mathcal{F}$ and $\mathcal{P}$.
For termination, we restrict attention to the symbols that occur in the
finite program and its facts: let $N$ be the number of intensional names
occurring in $\mathcal{P}$ or $\mathcal{F}$, and let $V_k$ be the finite set
of values that occur on coordinate $k$ as a bound of a preimage of a data
interval of $\mathcal{P}$, as a bound of the box of a non-intensional name
occurring in a body of $\mathcal{P}$ at some timestamp, or as coordinate $k$
of a position $a^{\mathcal{I}}(\tau)$ with $A(a)@\tau \in \mathcal{F}$,
together with $\pm\infty$. If all bounds of
$\mathbf{B}$ lie in these sets, the denotation of every box-closed concept
is a trace box with bounds in them, since intersection only selects
existing bounds (Lemma~\ref{lem:exact}); the projection of a non-empty
trace box is one of its components, a diamond yields a finite union of such
boxes, and the bounding box of finitely many boxes and points again selects
existing bounds. The iterates increase, and all their bounds remain in the
finite sets $V_k$. Each component can become non-empty at most once;
thereafter its lower bounds can only decrease and its upper bounds can only
increase, each within its finite set $V_k$. Since every step that is not
stationary changes at least one component, the sequence is stationary
after at most $N\,|\Pi|\,(1 + 2\sum_k |V_k|)$ steps, the summand $1$
accounting for the first transition from the empty box.

\paragraph{Proposition~\ref{prop:convexity-obstruction}.}
All three knowledge bases are box-closed and emptiness-free by inspection.
In the least classical model of $\mathcal{K}_{\mathrm{cv}}$, $A$ holds at
$0$ of $a$ and $b$ only, since the value $2$ of $c$ lies in neither
$[1,1]_u$ nor $[3,3]_u$. In that of $\mathcal{K}_{\mathrm{lhs}}$, $A$ holds
of $a$ at both timestamps and of $c$ at neither, since $B(c)@0$ does not
hold. In that of $\mathcal{K}_{\mathrm{rhs}}$, $B$ holds only of $a$, at
both timestamps. These models refute $\alpha$. Now let $\mathcal{I}$ be a
coordinate-aligned geometric model of dimension $d$.

(a) Let $k = k_{d_0}$ and let $F_v = \varphi_{d_0}^{-1}(v)$, a closed
interval by Definition~\ref{def:coord}. Zero loss on the data assertions
places $a^{\mathcal{I}}(0)_k \in F_1$, $c^{\mathcal{I}}(0)_k \in F_2$ and
$b^{\mathcal{I}}(0)_k \in F_3$, so the three fibres are non-empty, and since
$\varphi_{d_0}$ is monotone on its non-$\bot$ domain (Section~\ref{sec:box}),
every point of $F_2$ lies between a point of $F_1$ and a point of $F_3$. By
Lemma~\ref{lem:slab}, $\denot{\exists d_0.[v,v]_u}^{\mathcal{I},0} = \{\xi :
\xi(0)_k \in F_v\}$, which constrains no other coordinate. By
Lemma~\ref{lem:locality}, $\mathbf{B}_A^{\mathcal{I}}(0) = \prod_{l}
[m_l, M_l]$ contains $\{y \in \mathbb{R}^d : y_k \in F_1\}$ and $\{y : y_k
\in F_3\}$, so $[m_l, M_l] = \mathbb{R}$ for $l \neq k$ and $F_1 \cup F_3
\subseteq [m_k, M_k]$. As $[m_k, M_k]$ is an interval, it contains
$c^{\mathcal{I}}(0)_k$, hence $c^{\mathcal{I}}(0) \in
\mathbf{B}_A^{\mathcal{I}}(0)$.

(b) At $\tau = 1$ the left-hand side denotes $\{\xi : \xi(0) \in
\mathbf{B}_B^{\mathcal{I}}(0),\ \xi(1) \in \mathbf{B}_B^{\mathcal{I}}(1)\}$.
The box $\mathbf{B}_B^{\mathcal{I}}(0)$ contains $a^{\mathcal{I}}(0)$ and is
therefore non-empty, so the projection $\pi_1$ of this set is
$\mathbf{B}_B^{\mathcal{I}}(1)$. By Lemma~\ref{lem:locality},
$\mathbf{B}_B^{\mathcal{I}}(1) \subseteq \mathbf{B}_A^{\mathcal{I}}(1)$, and
$c^{\mathcal{I}}(1) \in \mathbf{B}_B^{\mathcal{I}}(1)$ by the assertion
$B(c)@1$.

(c) The box $\mathbf{B}_A^{\mathcal{I}}(1)$ contains $a^{\mathcal{I}}(1)$
and is non-empty, and $\denot{A}^{\mathcal{I},1} = \{\xi : \xi(1) \in
\mathbf{B}_A^{\mathcal{I}}(1)\}$ leaves $\xi(0)$ unconstrained. Zero loss on
the inclusion gives $\denot{A}^{\mathcal{I},1} \subseteq
\denot{\Box_{[-1,0]}B}^{\mathcal{I},1} \subseteq \{\xi : \xi(0) \in
\mathbf{B}_B^{\mathcal{I}}(0)\}$, hence $\mathbf{B}_B^{\mathcal{I}}(0) =
\mathbb{R}^d \ni c^{\mathcal{I}}(0)$.

In all three cases $\mathcal{J}_{\mathcal{I}} \models \alpha$ by
Definition~\ref{def:induced}.

\paragraph{Proposition~\ref{prop:mm-faithful}.}
Use one coordinate $k_b$ for each $b \in \mathrm{Ind}(\mathcal{K})$ and one coordinate $k_d$ for
each data property used, with identity read-outs. For every $\tau \in \Pi$
let $\mathbf{B}_A^{\mathcal{I}}(\tau)$ be the box that is $\mathbb{R}$ on
every $k_d$ and, on $k_b$, is $\mathbb{R}$ if $A(b)@\tau \in M$ and
$[1, +\infty]$ otherwise; let $\mathbf{R}_r^{\mathcal{I}}(\tau) :=
\mathbb{R}^{2d}$; and let $a^{\mathcal{I}}(\tau)$ have the asserted value on
each $k_d$ (and $0$ where none is asserted), $0$ on $k_a$ and $1$ on every
$k_b$ with $b \neq a$. Then $a^{\mathcal{I}}(\tau) \in
\mathbf{B}_A^{\mathcal{I}}(\tau)$ iff $0$ lies in the interval on $k_a$,
iff $A(a)@\tau \in M$, so $\mathcal{J}_{\mathcal{I}}$ agrees with $M$, and
concept, data and role assertions have zero loss. Let $C \sqsubseteq D$ be
an inclusion; if $C$ contains $\bot$, its loss is $0$. Otherwise
$\denot{C}^{\mathcal{I},\tau} = \{\xi : \xi(\tau) \in Q\}$, where the box
$Q$ is $\mathbb{R}$ on every $k_d$ and on those $k_b$ for which all
concept names of $C$ hold of $b$ at $\tau$ in $M$, and $[1, +\infty]$ on
the other $k_b$. For a concept name $E$ of $D$ and an individual $b$, if
$Q$ is $\mathbb{R}$ on $k_b$, then $E(b)@\tau \in M$ because $M$ satisfies
$C \sqsubseteq D$, so $\mathbf{B}_E^{\mathcal{I}}(\tau)$ is $\mathbb{R}$ on
$k_b$; otherwise $Q$ is $[1, +\infty]$ on $k_b$, which lies in either
interval. Hence $\denot{C}^{\mathcal{I},\tau} \subseteq
\denot{D}^{\mathcal{I},\tau}$, and the loss is $0$ by
Lemma~\ref{lem:dsub}.

\subsection{Section~\ref{sec:measured}}
\label{app:proofs-measured}

\paragraph{Theorem~\ref{thm:geo-np}(a).}
\emph{Restriction.} Let $\mathcal{I}$ be a geometric model. Every ground body
is an intersection of trace boxes of the form
$\pi_\sigma^{-1}(\mathbf{B}_X^{\mathcal{I}}(\sigma))$ and of data slabs, its
\emph{constituents}. If a ground body is empty although none of its
constituents is, there is a pair $(\sigma, k)$ on which the intervals of the
constituents have no common point, because a product of intervals is empty iff
one of its factors is. Choose one such pair per ground body of this kind, keep the
coordinates $k$ of the chosen pairs and all data coordinates, and delete all
other coordinates from trajectories and boxes, mapping the empty box to the
empty box. Then empty ground bodies stay empty. A non-empty ground body becomes the
intersection of its projected constituents, that is, its own projection, and
stays inside the projected ground heads; data slabs concern only kept
coordinates. Asserted facts are preserved. At most $g$ latent coordinates
remain. If finitely many facts $A(a)@\tau$ that fail in $\mathcal{I}$ are to
remain false, keep in addition, for each of them with a non-empty box
$\mathbf{B}_A^{\mathcal{I}}(\tau)$, one coordinate on which
$a^{\mathcal{I}}(\tau)$ lies outside this box.

\emph{Sum.} Let $\mathcal{I}_1, \mathcal{I}_2$ be geometric models of
$\mathcal{K}$ with identity read-outs. Since they carry the same data, their
data coordinates can be shared. Let $\mathcal{I}$ have these data
coordinates and the latent coordinates of both models, let $G_{1,\tau}$ and
$G_{2,\tau}$ be the projections of $\mathbb{R}^d$ to the coordinates of the
two models, let the trajectories be the combined ones, and set
$\mathbf{B}_A^{\mathcal{I}}(\tau) =
G_{1,\tau}^{-1}(\mathbf{B}_A^{\mathcal{I}_1}(\tau)) \cap
G_{2,\tau}^{-1}(\mathbf{B}_A^{\mathcal{I}_2}(\tau))$. Preimages commute with
intersections, so every ground body of $\mathcal{I}$ is the intersection of
the preimages of the same ground body in $\mathcal{I}_1$ and $\mathcal{I}_2$. It lies
in the preimages of the ground heads of both models, hence in its ground heads
in $\mathcal{I}$, and it is empty if it is empty in one of the models. So $\mathcal{I}$ is a
geometric model, and a fact holds in it iff it holds in both.

For the second claim, choose for each of the at most $f$ facts that are not
geometrically entailed a geometric model in which it fails. The sum of these
models refutes all of them at once, and restricting it with one additional
coordinate per refuted fact leaves at most $g + f$ latent coordinates.

\paragraph{Theorem~\ref{thm:geo-np}(b) and (c), entailment.}
Let $\varphi$ be an instance of \textsc{Monotone 3-Sat} and
$\mathcal{K}_\varphi$ as in Section~\ref{sec:asserted}, let $D, E, Q$ be fresh concept names
and $c$ a fresh individual.

\emph{With a window.} Let $\Pi = \{0,1\}$, with all facts of
$\mathcal{K}_\varphi$ at $0$. Add $Z_1 \sqcap Z_2 \sqsubseteq D$,
$\Box_{[-1,-1]} D \sqsubseteq E$ and the fact $Q(c)@0$. We claim that
$E(c)@1$ is geometrically entailed iff $\varphi$ is unsatisfiable. If
$\varphi$ is unsatisfiable, $\mathbf{B}_D(0) \neq \emptyset$ in every
geometric model by Lemma~\ref{lem:sep}. The body of the second inclusion at
time $1$ is $\{\xi : \xi(0) \in \mathbf{B}_D(0)\}$, whose projection to time
$1$ is the whole space, so $\mathbf{B}_E(1)$ is the whole space and $E(c)@1$
holds. If $\varphi$ is satisfiable, take the model of
Lemma~\ref{lem:sep} at time $0$ with $\mathbf{B}_D(0) = \emptyset$ and with
$\mathbf{B}_Q(0)$ and $\mathbf{B}_E(0)$ the whole space, which covers the empty window at time $0$, and let all boxes
at time $1$ be empty. All inclusions hold, and $E(c)@1$ fails.

\emph{With data.} Let $\Pi = \{0\}$, and let $x$ be a data property with
value $3$ for all individuals of $\mathcal{K}_\varphi$ and value $2$ for $c$. Add
$Z_1 \sqcap Z_2 \sqsubseteq D$, $D \sqsubseteq E$ and
$\exists x.[1,1] \sqsubseteq E$. We claim that $E(c)@0$ is geometrically
entailed iff $\varphi$ is unsatisfiable. If $\varphi$ is unsatisfiable,
consider a geometric model. All asserted positions have $x$-coordinate $3$, so
in the least assignment for its trajectories, which lies below the model, the
boxes of $Z_1$ and $Z_2$ are confined to the value $3$ on this
coordinate. The least boxes of $Z_1$ and $Z_2$ restricted to the latent coordinates are those of
a geometric interpretation as in Lemma~\ref{lem:sep}, so they intersect
(without latent coordinates all asserted positions coincide and this is immediate), and
$\mathbf{B}_E(0)$ contains a point with $x = 3$. It also contains all points
with $x = 1$, hence, being a box, all points with $1 \leq x \leq 3$, and $E(c)@0$ holds. If $\varphi$ is satisfiable, take the model of
Lemma~\ref{lem:sep} on the latent coordinates, extended by the value $3$ on
the data coordinate, with $\mathbf{B}_D(0) = \emptyset$ and $\mathbf{B}_E(0) =
\{y : y_{k_x} = 1\}$. All inclusions hold, and $E(c)@0$ fails.

Both constructions work for every number $k \geq 1$ of latent coordinates,
and neither knowledge base contains a constraint.

\paragraph{Theorem~\ref{thm:unions}(a).}
In each step, add to the set of $(A,\tau)$ the trajectories $a^{\mathcal{I}}$ with
$A(a)@\tau$ asserted and all ground bodies with this ground head, evaluated
under the current assignment $U$. For $\xi \in \Tr$ let $p_\xi(U) = \{(A,\tau) :
\xi \in U_A(\tau)\}$. Without roles, whether $\xi$ lies in a ground body depends
only on the values read from $\xi$ and on $p_\xi(U)$. Along the iteration
$p_\xi$ therefore grows inside a set of $N\,|\Pi|$ elements, and it stays
constant as soon as two consecutive values agree. So it is constant after
$N\,|\Pi|$ steps, for every $\xi$. The limit satisfies the asserted facts and
the ground inclusions, and every assignment that satisfies them contains all
iterates, since bodies are monotone. Data slabs and single points are trace
boxes, and finite unions of trace boxes are closed under finite unions and
intersections, so every iterate consists of such unions. For the loss, store
the iterates as families and add in each step the boxes of the ground bodies
themselves. Intersections only select existing bounds, so all boxes come from
one finite set and the families become stationary as well. Then every box of a
ground body belongs to the family of its ground head,
and~\eqref{eq:union-loss} is zero.

\paragraph{Theorem~\ref{thm:unions}(b) and (c).}
Let $\mathcal{I}^\ast$ be the multibox interpretation with identity read-outs, with
trajectories that carry the data and have the constant value $j$ on one latent
coordinate for the $j$-th individual, and with the least assignment $U^\ast$ of
part~(a). Let $G : \Tr \to (\mathbb{R}^{\ND(\mathcal{K})})^{\Pi}$ be the
projection to the data coordinates.

\emph{Claim 1.} If $a^{\mathcal{I}^\ast} \in U^\ast_A(\tau)$, then
$a^{\mathcal{J}} \in A^{\mathcal{J}}(\tau)$ in every classical interpretation
$\mathcal{J}$ that satisfies the data, the asserted facts and the inclusions
with a concept name in the head. This follows by induction on the iteration.
Membership in a body depends only on the element's own names and values, and
$a^{\mathcal{J}}$ has the same values as $a^{\mathcal{I}^\ast}$ because the data
are complete. Facts about other individuals do not concern
$a^{\mathcal{I}^\ast}$, since the trajectories are distinct.
\emph{Claim 2.} If $\xi$ is not the trajectory of an individual, then $\xi \in
U^\ast_A(\tau)$ iff $G(\xi) \in M_A(\tau)$, since no asserted fact applies to
$\xi$ and the iteration for $\xi$ is that for $G(\xi)$ in the data space.

\emph{Criterion in (c).} Let $\mathcal{K}$ be classically satisfiable and let
the sets $M_A(\tau)$ satisfy the constraints. Suppose that $\xi$ lies in the
ground body of a constraint under $U^\ast$. If $\xi = a^{\mathcal{I}^\ast}$, then
by Claim~1 $a^{\mathcal{J}}$ lies in this body in a classical model
$\mathcal{J}$ of $\mathcal{K}$, hence in the ground head, which is then a data
slab, and $\xi$ has the same values. Otherwise $G(\xi)$ lies in the body under the
sets $M_A(\tau)$ by Claim~2, hence in the ground head. So $\mathcal{I}^\ast$ is a
multibox model. Conversely, a multibox model induces a classical model. Its
assignment contains the sets $G^{-1}(M_A(\tau))$, by induction on the
iteration, so a constraint violated by the sets $M_A(\tau)$ is violated in it.

\emph{Part (b).} If $\mathcal{K}$ has a multibox model, the criterion holds and
$\mathcal{I}^\ast$ is one. By Claim~1 only entailed facts hold in it, and
entailed facts hold in every multibox model, since it induces a classical one.
Without constraints $\mathcal{K}$ is classically satisfiable and the criterion
holds trivially; classical entailment is in \PTIME\
(Theorem~\ref{thm:classical} and Appendix~\ref{app:ptime}).

\emph{Complexity in (c), membership.} By the criterion, $\mathcal{K}$ has no
multibox model iff it is classically unsatisfiable, which is decidable in
polynomial time, or some $x \in (\mathbb{R}^{\ND(\mathcal{K})})^{\Pi}$ violates
a constraint under the sets $M_A(\tau)$. Which sets $M_A(\tau)$ contain $x$ is
computed by forward chaining in polynomial time and depends only on the data
intervals that contain the values of $x$. The values can therefore be chosen
among the bounds of these intervals, the midpoints of consecutive bounds, one
value below and one above all bounds, and $x$ can be guessed. So existence is in
\coNP. Moreover, $\mathcal{K} \mbx A(a)@\tau$ holds iff $\mathcal{K}$ has no
multibox model or $\mathcal{K} \models A(a)@\tau$, which is in \NP.

\emph{Hardness.} Let $\varphi$ be a propositional formula with clauses of three
literals, $m$ clauses and variables $p_1, \dots, p_n$. Let $\Pi = \{0\}$, take a data property $x_i$ for
every variable and a concept name $C_j$ for every clause, and add
$\exists x_i.[1,1] \sqsubseteq C_j$ if $p_i$ occurs in the $j$-th clause,
$\exists x_i.[0,0] \sqsubseteq C_j$ if $\neg p_i$ does, and $C_1 \sqcap \dots
\sqcap C_m \sqsubseteq \bot$. One individual $a$ has the value $2$ for every
property. The knowledge base is classically satisfiable, since $a$ is in no
$C_j$. Values that violate the constraint exist iff $\varphi$ is satisfiable: read
$p_i$ as true iff $x_i$ has the value $1$. So a multibox model exists iff
$\varphi$ is unsatisfiable. The fact $C_1(a)@0$ is not classically entailed, so
$\mathcal{K} \mbx C_1(a)@0$ holds iff there is no multibox model, that is, iff
$\varphi$ is satisfiable.

\paragraph{Proposition~\ref{prop:unions-need}.}
In (a) and (b) the least model refutes $A(c)@1$.
(a) Let $\pi_\tau^{-1}(Y_A(\tau))$ and $\pi_\tau^{-1}(Y_B(\tau))$ be the
denotations of $A$ and $B$ at $\tau$. The trajectory $\xi$ with $\xi(0) =
a^{\mathcal{I}}(0) \in Y_B(0)$ and $\xi(1) = c^{\mathcal{I}}(1) \in Y_B(1)$
satisfies $\Box_{[-1,0]}B$ at $1$. Hence $c^{\mathcal{I}}(1) = \xi(1) \in
Y_A(1)$.
(b) Let $k = k_d$ and let $q \in \mathbb{R}$ be the point with read-out $0$. The
denotation $S$ of $A$ at $1$ contains all $\xi$ with $\xi(0)_k = q$ and all $\xi$
with $\xi(1)_k = q$. For $\zeta \in \Tr$ let $\eta$ and $\eta'$ agree with
$\zeta$ except for $\eta(0)_k = q$, $\eta(1)_k = 2\zeta(1)_k - q$, $\eta'(0)_k =
2\zeta(0)_k - q$ and $\eta'(1)_k = q$. Then $\eta, \eta' \in S$ and $\zeta =
\frac12(\eta + \eta')$, so $\zeta \in S$ by convexity. Hence $S = \Tr$.
(c) $M_D(m-1)$ is the set of all $x$ with values in $\{1,3\}$ at every timestamp,
a disjoint union of $2^m$ non-empty sets, one for each choice of the values. The
projection of a box to a coordinate is an interval, so a box contained in
$M_D(m-1)$ lies in one of them.

\section{Proofs for Section~\ref{sec:complexity}}
\label{app:complexity}

This appendix proves Lemma~\ref{lem:export} and
Theorem~\ref{thm:classical}.

\subsection{Export under complete data}
\label{app:export}

\begin{proof}[Proof of Lemma~\ref{lem:export}]
Without roles, whether an element belongs to a concept at $\tau$ depends
only on its own memberships in concept names and its own data values, by
induction on the concept. Restricting the domain therefore preserves the
memberships of the remaining elements, hence all inclusions and
assertions. Clause~(i) is vacuous because the data are complete, and
clause~(ii) because every remaining element is the interpretation of an
active name. The last sentence follows with Theorem~\ref{thm:soundness};
coordinate alignment cannot be dropped: with $\varphi_d(x) = x^2$, the
assertions $(\exists d.[1,1]_u)(a)@0$ and $d(a,0,u)@0$ have zero geometric
loss at $a^{\mathcal{I}}(0) = 0$, because the bounding box of the preimage
$\{-1,1\}$ is $[-1,1]$, although the first assertion is false.
\end{proof}

Throughout, $\mathcal{K} = (\mathcal{T}, \mathcal{A})$ is a knowledge base of
the materialised core (Definition~\ref{def:mat}). Under closed-world data,
every model $\mathcal{J}$ gives $a^{\mathcal{J}}$, for $a \in
\mathrm{Ind}(\mathcal{K})$, $d \in \ND(\mathcal{K})$ and $\tau \in \Pi$,
the asserted (converted) value at $(d, \tau)$ if $\mathcal{A}$ contains a
data assertion for $(a, d, \tau)$ and $\bot$ otherwise, and gives every
element that is not the interpretation of an active name the value $\bot$
for every $d \in \ND(\mathcal{K})$; only the active names are interpreted
by themselves below.

Restricting the quantifiers of Definition~\ref{def:mat} to the active signature matters: if
clause~(i) ranged over all individual names, the knowledge base
$\{\top \sqsubseteq \exists d.[0,1]_u,\ d(a,0,u)@0\}$ with $\Pi = \{0\}$
would be unsatisfiable, because any unused name would need the value $\bot$
and a value in $[0,1]$ at once. Clause~(i) also covers two names $a, b$ with
$a^{\mathcal{J}} = b^{\mathcal{J}}$: if only $a$ has a data assertion for
$(d, \tau)$, no model identifies them. Clause~(ii) excludes unnamed
elements with invented values: for a knowledge base with $\mathrm{Ind}(\mathcal{K})
= \emptyset$ and the single axiom $\top \sqsubseteq \exists d.[0,1]_u$
over an active $d$, an unnamed element with value $0.5$ would satisfy it
without clause~(ii). If active individuals without a measurement exist,
each of them already violates the axiom, and no unnamed element can
change that.

\subsection{Normal form}
\label{app:normal}

Let $\mathrm{sub}(\mathcal{K})$ be the set of subconcepts of $\mathcal{K}$.
We use one fresh predicate $X_C$ per subconcept $C$ occurring on a
left-hand side, one fresh predicate $Y$ per right-hand occurrence of
$\Box_I$, and for every data restriction $\exists d.[\alpha,\beta]_u$ two
\emph{threshold predicates}, indexed by the bounds after conversion into
$\mathrm{unit}(d)$, so that numerically equal bounds in different units do
not collide: $\mathit{Thr}_{d,\alpha,\beta}(a)@\tau$ holds iff
$\mathcal{A}$ asserts a value for $(a,d,\tau)$ that lies in
$[\alpha,\beta]_u$, and $\mathit{NThr}_{d,\alpha,\beta}(a)@\tau$ holds iff it
does not (including the case of a missing value). Threshold predicates are
extensional: they are determined by the data assertions.

\paragraph{Bodies.} For every left-hand subconcept $C$ we add one rule with head
$X_C@\tau$: for a concept name $A$ the body is $A@\tau$; for $\top$ it is
empty; for $\bot$ there is no rule; for $C_1 \sqcap C_2$ it is
$X_{C_1}@\tau \wedge X_{C_2}@\tau$; for $\exists d.[\alpha,\beta]_u$ it is
$\mathit{Thr}_{d,\alpha,\beta}@\tau$; for $\Box_I C'$ it is the
\emph{box atom} $\forall \tau' \in \Pi \cap (\tau + I).\, X_{C'}@\tau'$,
which holds vacuously if the window is empty.

\paragraph{Heads.} An inclusion $C \sqsubseteq D$ contributes $\eta(D, X_C)$,
where $\eta(D, B)$ produces rules with body $B@\tau$: for $\top$ nothing; for
$\bot$ the constraint $\bot \leftarrow B@\tau$; for a concept name $A$ the
rule $A@\tau \leftarrow B@\tau$; for $D_1 \sqcap D_2$ both $\eta(D_1, B)$ and
$\eta(D_2, B)$; for $\exists d.[\alpha,\beta]_u$ the constraint
$\bot \leftarrow B@\tau \wedge \mathit{NThr}_{d,\alpha,\beta}@\tau$; and for
$\Box_I D'$ the rule $Y@\tau' \leftarrow \exists \tau \in \Pi \cap (\tau' -
I).\, B@\tau$ (a \emph{diamond atom}) together with $\eta(D', Y)$. A
concept assertion $C(a)@\tau$ contributes a fact $Z(a)@\tau$ for a fresh
$Z$ and $\eta(C, Z)$. The translation is computable in polynomial time
and has polynomial size; the numbers in windows are copied.

\begin{lemma}
\label{lem:nf}
Let $\Delta_0 = \mathrm{Ind}(\mathcal{K})$ if $\mathrm{Ind}(\mathcal{K}) \neq \emptyset$ and $\Delta_0 = \{o\}$
otherwise, and let $M$ be the least set of facts $P(x)@\tau$, $x \in
\Delta_0$, $\tau \in \Pi$, that contains the facts of the translation and is
closed under its rules (constraints excluded). Then $\mathcal{K}$
is satisfiable iff no two data assertions assign
different values to the same $(a,d,\tau)$ and no constraint fires in $M$.
\end{lemma}

\begin{proof}
($\Leftarrow$) Let $\mathcal{J}$ have domain $\Delta_0$, interpret every
active individual name by itself and every other individual name by an
arbitrary element of the non-empty domain $\Delta_0$, set $A^{\mathcal{J}}(\tau) = \{x : A(x)@\tau \in M\}$ for concept
names, and take the data function from the data assertions. Every $X_C$
except $X_\bot$ is the head of exactly one rule, and $X_\bot$ heads none,
so $X_\bot$ holds nowhere in $M$, matching $\bot^{\mathcal{J}}(\tau) =
\emptyset$; this is the empty base case. As $M$ is the least fixpoint,
induction on $C$ gives $x \in C^{\mathcal{J}}(\tau)$ iff $X_C(x)@\tau \in M$ for every
left-hand subconcept. If $x \in C^{\mathcal{J}}(\tau)$ for an inclusion $C
\sqsubseteq D$, the rules $\eta(D, X_C)$ fire: every concept name in $D$
at the timestamps required by the $\Box$'s of $D$ is in $M$, and since no
constraint fires, $D$ contains no reachable $\bot$ and every data
restriction of $D$ is satisfied by the asserted value. Hence $x \in
D^{\mathcal{J}}(\tau)$. Concept assertions are handled in the same way via
their fresh predicates, data assertions by construction, and role
assertions do not affect box-closed concepts and are satisfied by
interpreting each role as the set of asserted pairs.
($\Rightarrow$) Let $\mathcal{J}' \models \mathcal{K}$. Data assertions
cannot conflict because $\delta_d^{\mathcal{J}'}$ is a function. Map each
$a \in \mathrm{Ind}(\mathcal{K})$ to $a^{\mathcal{J}'}$, or, if $\mathrm{Ind}(\mathcal{K}) = \emptyset$, map $o$ to any
domain element, which by clause~(ii) of Definition~\ref{def:mat} has no
data values, exactly as $o$. Interpret $X_C$ as $C$, and each $Y$ as the
body that produces it. By induction on the derivation, every fact of $M$
holds in $\mathcal{J}'$ under this map; threshold predicates agree because
clause~(i) fixes the value of $a^{\mathcal{J}'}$ at $(d,\tau)$ to the one
asserted for $a$, or to $\bot$, even if $\mathcal{J}'$ identifies $a$ with
another name. A firing constraint would therefore
exhibit an element of some $C^{\mathcal{J}'}(\tau)$ outside
$D^{\mathcal{J}'}(\tau)$ for an inclusion of $\mathcal{T}$, or a violated
concept assertion, contradicting $\mathcal{J}' \models \mathcal{K}$.
\end{proof}

\subsection{Explicit traces}
\label{app:ptime}

\paragraph{Upper bound.} With an explicit trace, $M$ has at most $|\mathcal{P}|
\cdot |\Delta_0| \cdot |\Pi|$ facts, where $\mathcal{P}$ is the set of
predicates of the translation. Forward chaining adds at least one fact per
round, and a round evaluates every rule at every $(x,\tau)$, with box and
diamond atoms scanning a window of at most $|\Pi|$ timestamps, so the
fixpoint is reached in polynomial time. Checking constraints and data
conflicts is polynomial. For $A \in \NC$ and $a \in \mathrm{Ind}(\mathcal{K})$, a satisfiable $\mathcal{K}$ entails
$A(a)@\tau$ iff $A(a)@\tau \in M$, so atomic entailment is in \PTIME\ as well.

\paragraph{Lower bound.} Horn satisfiability is \PTIME-complete under
logspace reductions. A clause $p_1 \wedge \dots \wedge p_k \to q$ becomes
$P_1 \sqcap \dots \sqcap P_k \sqsubseteq Q$, a goal clause becomes an
inclusion into $\bot$, and a fact $p$ becomes $P(a)@0$ over $\Pi = \{0\}$.

\subsection{Diamonds on the left-hand side}
\label{app:diamonds}

Hardness is inherited from \TOmegaELmat. For the upper bounds, introduce
for each inclusion $C \sqcap \Diamond_I B \sqsubseteq D$, with $I = [l,u]$, a fresh concept name $W$ and
replace the inclusion by the two box-closed inclusions
\[
  B \sqsubseteq \Box_{-I} W, \qquad C \sqcap W \sqsubseteq D, \qquad
  -I = [-u, -l].
\]
If $x \in B^{\mathcal{J}}(\tau')$ and $\tau'
\in \tau + I$, then $\tau \in \tau' - I$, so the first inclusion puts $x$
into $W^{\mathcal{J}}(\tau)$; hence $(\Diamond_I B)^{\mathcal{J}}(\tau)
\subseteq W^{\mathcal{J}}(\tau)$ in every model of the translation, and the
second inclusion yields the original one. Conversely, a model of the
original knowledge base becomes a model of the translation by setting
$W^{\mathcal{J}}(\tau) = (\Diamond_I B)^{\mathcal{J}}(\tau)$, since every
$\tau$ in $\tau' - I$ has the witness $\tau'$. The translation is linear,
adds only concept names and changes neither the active signature nor the
data, and the result belongs to \TOmegaELmat, so the bounds for the core apply.

The translation introduces fresh concept names while preserving the active
individuals and data properties. It concerns classical satisfiability
only; translating before a geometric optimisation can destroy geometric
models. Let $\Pi = \{0, 1\}$, $I = [-1,-1]$ and $\mathcal{K} = \{\Diamond_I B
\sqsubseteq \Box_I B,\ B \sqcap Z \sqsubseteq \bot,\ B(a)@0,\ Z(c)@0\}$.
The first axiom is valid on this trace: at $\tau = 0$ its left-hand side is
empty, at $\tau = 1$ both sides denote $B$ at $0$. So $\mathcal{K}$ has a
geometric model with disjoint non-empty boxes for $B$ and $Z$ at $0$. The
translation adds $B \sqsubseteq \Box_{[1,1]} W$ and $W \sqsubseteq \Box_I
B$. Since concept boxes are local and $B$ is non-empty at $0$, the first
forces the box of $W$ at $1$ to be the whole state space, and the second
then forces the same for $B$ at $0$, contradicting $Z(c)@0$ and the
disjointness axiom. The fresh name $W$ would denote a union over
witnesses, the situation of Theorem~\ref{thm:maxwit}.

\subsection{Implicit traces}
\label{app:exptime}

\paragraph{Upper bound.}
Rescale time by $1/h$, so that $\Pi = \{0, \dots, N\}$ and a window $[l,u]$
becomes the integer window $[\lceil l/h \rceil, \lfloor u/h \rfloor]$. If
$\lceil l/h \rceil > \lfloor u/h \rfloor$, as for $[1/3, 2/3]$ with $h = 1$,
the window contains no grid point at any timestamp: a box over it is
replaced by $\top$ and a diamond over it by $\bot$, and the concept names
and data properties of the replaced subconcept are kept in the active
signature. An
assertion in interval form over $[t_1, t_2]$ covers exactly the grid points
of
\[
  \bigl[\max(0, \lceil t_1/h \rceil),\ \min(N, \lfloor t_2/h \rfloor)\bigr],
\]
so the
expansion into single-timestamp assertions has at most $(N+1)|\mathcal{A}|$
assertions, each of polynomial size. As $N + 1 \leq 2^{|\mathcal{K}|}$, the
expanded knowledge base over the explicit trace $\{0,\dots,N\}$ has
exponential size and the same models, and the procedure of
Appendix~\ref{app:ptime} decides it in time polynomial in that size. The
expansion keeps the active signature: a name that occurs only in interval
assertions covering no grid point would otherwise disappear and with it
the constraints of Definition~\ref{def:mat}, so we add the tautological
assertion $\top(a)@0$ for every such name.

\paragraph{Lower bound.}
We reduce from countdown games~\citep[Theorem~4.5]{jurdzinski2008lmcs}. A
countdown game is given by a finite set $S$ of states and a finite set $T \subseteq S \times
(\mathbb{N} \setminus \{0\}) \times S$ of transitions, whose durations are
written in binary. In a configuration $(s, c)$ with $c > 0$, player~1
chooses a duration $\ell \leq c$ such that $(s, \ell, s') \in T$ for some $s'$, and
player~2 chooses one such $s'$; the next configuration is $(s', c - \ell)$.
Player~1 wins in every configuration $(s, 0)$ and loses if no choice is
possible. Deciding whether player~1 wins from a given $(s_0, c_0)$, with
$c_0$ in binary, is \EXPTIME-complete.

Let $h = 1$ and $N = c_0$. We use one individual $a$, a concept name $W_s$
for every state, a concept name $L_\ell$ for every duration $\ell \leq c_0$ that
occurs in $T$, and a concept name $\mathit{Goal}$, with the assertions
\[
  W_s(a)@[0,0] \ \ (s \in S), \qquad
  L_\ell(a)@[\ell, c_0], \qquad
  \mathit{Goal}(a)@[c_0, c_0]
\]
and, for every state $s$ and every duration $\ell \leq c_0$ for which $S_{s,\ell} = \{s' :
(s, \ell, s') \in T\}$ is non-empty, the inclusion
\[
  L_\ell \sqcap \textstyle\bigsqcap_{s' \in S_{s,\ell}} \Box_{[-\ell,-\ell]} W_{s'}
  \sqsubseteq W_s .
\]
Finally add $\mathit{Goal} \sqcap W_{s_0} \sqsubseteq \bot$. By induction on
$t$, the least closure $M$ of Appendix~\ref{app:normal} contains $W_s(a)@t$
iff player~1 wins from $(s, t)$. For $t = 0$ both hold. For $t > 0$, only the
displayed inclusions derive $W_s(a)@t$; such an inclusion applies at $t$ only if $\ell \leq
t$, because of $L_\ell$, and then its windows contain exactly the timestamp $t
- \ell$. It therefore fires iff player~1 can choose $\ell$ and wins from $(s',
t - \ell)$ for every choice $s'$ of player~2. Hence the knowledge base is
unsatisfiable iff player~1 wins from $(s_0, c_0)$. Since \EXPTIME\ is closed
under complement, satisfiability is \EXPTIME-hard. The reduction is
computable in polynomial time and uses one individual, no data properties and only point
windows $\Box_{[-\ell,-\ell]}$ with $\ell > 0$ on left-hand sides.

\subsection{Diamonds on the right-hand side, explicit traces}
\label{app:np}

\emph{Upper bound.} Guess, for every element $x \in \Delta_0$, every
timestamp $\tau$ with a non-empty window and every inclusion $\alpha = (C
\sqsubseteq \Diamond_I D)$, a witness $w(x,\tau,\alpha) \in \Pi \cap (\tau + I)$; the inclusion, and not
only $C$ and $D$, indexes the choice, since two inclusions with the same
$C$ and $D$ but different windows may need different witnesses. If the window $\Pi \cap (\tau + I)$ is empty, no witness and no choice
variable is created; $\alpha$ is replaced at $\tau$ by the constraint $C
\sqsubseteq \bot$. Otherwise $\alpha$ is replaced by the Horn rules ``$C$ at
$(x,\tau)$ implies $D$ at $(x, w(x,\tau,\alpha))$''. The guess has polynomial size, and the resulting Horn
program is decided as in Appendix~\ref{app:ptime}. If a guess yields no
conflict, its least model is a model of $\mathcal{K}$. Conversely, if
$\mathcal{K}$ has a model $\mathcal{J}$, choose the witnesses that
$\mathcal{J}$ provides wherever $x \in C^{\mathcal{J}}(\tau)$ and arbitrary
ones elsewhere; then $\mathcal{J}$, restricted to $\Delta_0$ as in
Lemma~\ref{lem:nf}, satisfies every rule, so the least model of the guessed
program is contained in it and fires no constraint. The witnesses are
classical choices per element; the geometric test of
Theorem~\ref{thm:minwit}, a common witness for a whole box, is stronger.
\emph{Lower bound.} Reduce 3-SAT with variables $x_1, \dots, x_n$. Let
$\Pi = \{0, 1\}$, assert $G(a)@0$, and add for every $i$ the inclusions
\[
  G \sqsubseteq \Diamond_{[0,1]}T_i, \qquad
  G \sqsubseteq \Diamond_{[0,1]}F_i, \qquad
  T_i \sqcap F_i \sqsubseteq \bot .
\]
In a model with $a \in G(0)$, both markers occur in the window $\{0,1\}$ and
never together, so exactly one of $T_i(a)@0$ and $F_i(a)@0$ holds; read
$T_i(a)@0$ as $x_i$ true. For each clause add $G \sqcap L'_1 \sqcap L'_2
\sqcap L'_3 \sqsubseteq \bot$ with $L' = F_i$ for the literal $x_i$ and
$L' = T_i$ for $\neg x_i$. Every satisfying assignment yields a model in
which $G$ holds only at $0$; conversely, $G$ cannot hold at $1$ in any
model, since the window $\{1\}$ would have to contain both markers, and at
$0$ every model satisfies all clauses. Hence the knowledge base is
satisfiable iff the formula is.

\subsection{Diamonds on the right-hand side, implicit traces}
\label{app:nexptime}

\emph{Upper bound.} The procedure of Appendix~\ref{app:np}, applied to the
exponential expansion of Appendix~\ref{app:exptime}, runs in
nondeterministic exponential time. \emph{Lower bound.} We reduce the exponential tiling problem used by
\citet[proof of Theorem~17]{baader2016jair}: given $n$ in unary, tile
types $0, \dots, k-1$ with a start type $i_0$ and horizontal and vertical
compatibility relations $H$ and $V$, decide whether the $m \times m$ square
with $m = 2^n$ can be tiled with type $i_0$ at $(0,0)$ and compatible
neighbours, without wrap-around. Let $h = 1$ and $N = km^2 - 1$; cell
$(x,y)$ is the block of $k$ consecutive timestamps starting at
$t = k(my + x)$, and its type is the offset of the single marker $P$ in the
block. Write $X_jC$ for $\Box_{[j,j]}C$. With one individual $a$:
\[
  G(a)@0, \quad G \sqsubseteq X_k G, \quad G \sqsubseteq \Diamond_{[0,k-1]} P,
  \quad P(a)@i_0, \quad
  G \sqcap X_i P \sqcap X_j P \sqsubseteq \bot \ \ (0 \leq i < j < k).
\]
$G$ is forced at every block start; behind the last block the window of
$X_k$ is empty and the obligation vacuous. The diamond forces a type for
every block, and the constraints make it unique. For neighbourhoods,
\[
  R(a)@[0, k(m-1)-1], \quad R \sqsubseteq X_{km} R, \quad
  U(a)@[0, km(m-1)-1],
\]
so that $R$ holds on all blocks except those of the last column and $U$ on
all blocks except those of the last row, and for incompatible pairs
\[
  G \sqcap R \sqcap X_i P \sqcap X_{k+j} P \sqsubseteq \bot \ \ ((i,j) \notin H),
  \qquad
  G \sqcap U \sqcap X_i P \sqcap X_{km+j} P \sqsubseteq \bot \ \ ((i,j) \notin V).
\]
In every model, the unique marker of each block defines a tiling with type
$i_0$ at $(0,0)$, and the forced guards check every pair of horizontal and
vertical neighbours; further, voluntary facts can only add constraints.
Conversely, a tiling yields a model with exactly the forced guards and one
marker per block at the offset of its type; all neighbour windows lie
inside the trace. The knowledge base has $O(k^2)$ inclusions and numbers of
$O(n + \log k)$ bits, and only $G \sqsubseteq \Diamond_{[0,k-1]}P$ has a
diamond on its right-hand side.

\section{Additional Experimental Results}
\label{app:exp}

\subsection{E1: data, training and identifiability}
\label{app:exp-e1}

\paragraph{Data and training.}
The sugar series of a batch is an autoregressive process around a
batch-specific level drawn uniformly from $[105, 180]$\,g/L. The flow
series has a level drawn uniformly from $[7, 12]$\,L/min plus process
noise of standard deviation 0.4\,L/min per minute; with probability 0.8 it
contains one to three low-flow episodes of 4 to 14 minutes, truncated at
the end of the trace, each with a level drawn uniformly from $[0.5,
4.5]$\,L/min plus process noise of standard deviation 0.2\,L/min. The
process noise belongs to the clean data that define the labels, so clean
low flow reaches almost 5\,L/min and clean normal flow drops to about
5.9\,L/min. About 80\% of the timestamps are \textsf{HighSugarState} and
5.6\% \textsf{MaintenanceNeeded} (estimated from 5{,}000 batches). For a
given seed and training-set size, the clean training and test batches are
the same in all nine noise settings (common random numbers). The signed
depth for S1 is $(\xi(\tau)_{\mathrm{sugar}} - \theta_1)/s_0$. Slopes are
$\alpha_C = e^{a_C}$ and flip rates $\hat p_C = \frac12\sigma(b_C)$, with
$a_C = \ln 5$ and $b_C = -3$ initially. We run 2{,}000 steps of projected
Adam with cosine-decayed step size $0.5$, scaled by $(10, 10, 1)$ for
$(\theta_1, \theta_3, \phi)$. The MLPs have 32 ReLU units and are trained
for 400 Adam steps with step size $0.01$; the noise-aware MLP predicts with
the clean probability $\sigma(z_C) \geq \frac12$.

\paragraph{Breakdown and MLPs.}
Table~\ref{tab:e1b} breaks the F1 for \textsf{MaintenanceNeeded} down by
the number of training batches and the label-flip rate. The calibrated
model has the highest F1 at every training-set size, and its F1 varies
little with the flip rate (0.893, 0.887 and 0.898), whereas both MLPs lose
at the highest flip rate. The noise-aware MLP reaches 0.830, 0.850 and
0.775 at the three flip rates and 0.650 with ten training batches. Its
learned flip rates stay small (about 0.01 on average with ten batches, at
most 0.13 in any run); with ten batches the training sets contain only 11.8
clean positive \textsf{MaintenanceNeeded} timestamps on average, and its
F1 varies strongly between initialisations (standard deviation 0.23 over
runs, against 0.13 for the plain MLP).

\begin{table}[h]
  \centering
  \caption{E1, F1 for \textsf{MaintenanceNeeded} by training-set size (averaged over noise
    and flip rate) and by label-flip rate (averaged over noise and size). Standard deviations
    across seeds are, for the calibrated model, at most 0.094, the largest at $n = 10$.}
  \label{tab:e1b}
  \begin{tabular}{lrrrcrrr}
    \toprule
    & \multicolumn{3}{c}{F1 Maint.\ by training batches $n$} && \multicolumn{3}{c}{F1 Maint.\ by flip rate $p$} \\
    \cmidrule{2-4}\cmidrule{6-8}
    Model & 10 & 40 & 160 && 0 & 0.05 & 0.15 \\
    \midrule
    Calibrated (ours) & 0.798 & 0.934 & 0.945 && 0.893 & 0.887 & 0.898 \\
    Window-collapsed & 0.270 & 0.343 & 0.450 && 0.376 & 0.360 & 0.327 \\
    Stale rules & 0.679 & 0.690 & 0.688 && 0.686 & 0.686 & 0.686 \\
    MLP & 0.726 & 0.888 & 0.915 && 0.882 & 0.852 & 0.795 \\
    MLP (noise-aware) & 0.650 & 0.888 & 0.917 && 0.830 & 0.850 & 0.775 \\
    \bottomrule
  \end{tabular}
\end{table}

\paragraph{Identifiability of the flow threshold.}
For each training set, the \emph{identifiable set} $\Phi = [\max_{i \in P}
m_i,\allowbreak \min_{i \in N} m_i)$ consists of the values of $\phi$ that reproduce
the clean training labels together with the true sugar thresholds; here
$m_i$ is the clean maximum flow over the window at a timestamp whose clean
sugar reaches $\theta_3^*$, and $P$ and $N$ are the timestamps with a clean
positive and negative \textsf{MaintenanceNeeded} label. In all 15 training
sets $\Phi$ is a finite interval that contains $\phi^* = 5$. With 160
batches its lower end lies between 4.75 and 4.87\,L/min and its upper end
between 6.13 and 6.95\,L/min; with ten batches it is wider ($[4.07, 7.41)$
on average). The calibrated $\hat\phi$ lies in $\Phi$ in 118 of the 135
runs; in the other 17 its mean distance to $\Phi$ is 0.46\,L/min (at most
1.08). The error of about 1.3\,L/min against $\phi^*$ thus says mainly where
the estimator ends in a set that the data cannot narrow. In a variant E1c
whose flow values come close to the threshold from both sides (low flow in
$[3, 4.8]$, normal flow in $[5.3, 12]$\,L/min), 160 batches shrink the
identifiable set to about $[4.80, 5.33)$, and the error of $\hat\phi$ then
falls to 0.11\,L/min without measurement noise (0.34 with noise of 3\,g/L
and 0.2\,L/min).

\paragraph{The domain axiom in the main grid.}
In the main grid the thresholds are 30\,g/L apart and K rarely binds: the
unconstrained calibration coincides with the calibrated one in all 135
runs and in 403 of the 405 runs with the additional seeds. In one of the
other two it ended at $\hat\theta_3 = 62.9 < \hat\theta_1 = 123.1$\,g/L and
violated K on 2.4\% of the test timestamps. The MLP violated K in up to
3.9\% of the test timestamps of a run, the noise-aware MLP in up to 4.8\%.

\paragraph{Pooled counts for S3.}
The pooled confusion counts behind Section~\ref{sec:eval-cal} are:
\begin{center}
\small
\begin{tabular}{@{}lrrrr@{}}
\toprule
Predictor & True pos. & False pos. & False neg. & F1 (pooled) \\
\midrule
Rule body of S3 & 53{,}282 & 6{,}951 & 6{,}199 & 0.890 \\
Head box $\mathbf{B}_{\mathrm{Maint}}$ & 54{,}598 & 67{,}143 & 4{,}883 & 0.603 \\
\bottomrule
\end{tabular}
\end{center}
Averaged over runs instead of pooled, the F1 values are 0.893 and 0.605.
Since the head box only adds positive predictions to those of the body,
its F1 is lower exactly when the precision of the added predictions is
below half the F1 of the body; here it is 2.1\% against 44.5\%.

\paragraph{Length of the low-flow episodes.}
Table~\ref{tab:episodes} varies the length of the low-flow episodes in the
generator of E1 and leaves everything else unchanged. Body and head box use the true
constants $\theta_3^* = 150$ and $\phi^* = 5$ on noise-free batches, so the body
has F1 1 by definition and all errors of the head box stem from the window.

\begin{table}[h]
  \centering
  \caption{E1 with other episode lengths: share of timestamps (in \%) at which the body of S3 and
    its least local head box hold, and F1 of the head box, with the true constants on noise-free
    batches and the window $\Box_{[-5,0]}$ (mean over five seeds of 2{,}000 batches; standard
    deviation for F1).}
  \label{tab:episodes}
  \begin{tabular}{lrrr}
    \toprule
    Episode length (min) & Body & Head box & F1 of the head box \\
    \midrule
    4--6 & 1.1 & 6.8 & 0.282 $\pm$ 0.014 \\
    4--14 (E1) & 5.5 & 11.1 & 0.665 $\pm$ 0.005 \\
    10--20 & 10.7 & 15.5 & 0.819 $\pm$ 0.004 \\
    20--30 & 15.4 & 19.4 & 0.885 $\pm$ 0.002 \\
    30--40 & 16.7 & 20.4 & 0.900 $\pm$ 0.002 \\
    \bottomrule
  \end{tabular}
\end{table}

\subsection{E1a: ways of enforcing the domain axiom}
\label{app:exp-e1a}

Table~\ref{tab:e1a-variants} compares projection after every step with
training without the axiom, with a single projection at the end, and with
penalties of different weight and step size, on the data of E1a and on a
variant in which K is false ($\theta_3^* = 115$).

The instability of the penalty with $\lambda = 10$ comes from the optimiser.
Adam normalises each step to roughly the step size, initially $0.5 \cdot 10
= 5$\,g/L for the sugar thresholds, whatever the value of $\lambda$. While
$\theta_1 > \theta_3$ the penalty adds a constant gradient that pushes the
two apart, and the momentum carries them past the boundary, because the
weakly identified $\theta_3$ is hardly pulled back by the supervision loss;
they end up to 117\,g/L apart (Figure~\ref{fig:eval-summary}).

Two further checks complete E1a. From the common start $(110, 110, 4)$
and three perturbations of it by up to $\pm 5$\,g/L and $\pm 0.5$\,L/min,
the mean error of $\hat\theta_3$ is 2.3 to 2.8\,g/L for the projected and
6.6 to 7.0\,g/L for the unconstrained calibration, which violates K in 32
or 33 of 80 runs, the projected one in none. A penalty with $\lambda = 1$
and step size $0.1$ reaches a $\hat\theta_3$ error of 1.9 and 2.1\,g/L at
$\theta_3^* = 120$ and $122$, against 2.9 and 2.2 for projection; it is
also ahead in the error of $\hat\theta_1$ in both settings and in F1 at
$\theta_3^* = 122$ (0.953 against 0.934; equal to three decimals at
$\theta_3^* = 120$). We found it in a sensitivity analysis on the same
data, so this is no confirmatory comparison. Training without the axiom and
projecting once at the end moves
$\hat\theta_1$ by half the violation and raises its error to 4.7\,g/L at
$\theta_3^* = 120$. Projection after every step keeps every iterate
feasible and needs no tuning.

\begin{table}[t]
  \centering
  \small
  \caption{E1a variants (40 runs per row and true $\theta_3^*$): mean errors of
    $\hat\theta_1$ and $\hat\theta_3$ in g/L, F1 for \textsf{MaintenanceNeeded}, and number of
    runs with $\hat\theta_3 < \hat\theta_1$. Penalty variants project once at the end. With
    $\theta_3^* = 115$ the axiom K is false in the data.}
  \label{tab:e1a-variants}
  \begin{tabular}{@{}rlrrrr@{}}
    \toprule
    $\theta_3^*$ & Variant & err.\ $\hat\theta_1$ & err.\ $\hat\theta_3$ & F1 & $\hat\theta_3 < \hat\theta_1$ \\
    \midrule
    120 & projection after every step (ours) & 1.17 & 2.87 & 0.931 & 0 \\
     & unconstrained & 0.83 & 10.35 & 0.924 & 17 \\
     & unconstrained, projected at the end & 4.69 & 6.46 & 0.924 & 0 \\
     & penalty $\lambda = 1$, step $0.1$ & 0.90 & 1.89 & 0.931 & 0 \\
     & penalty $\lambda = 1$, step $0.5$ & 0.91 & 2.89 & 0.930 & 0 \\
     & penalty $\lambda = 100$, step $0.1$ & 6.87 & 3.29 & 0.920 & 0 \\
     & penalty $\lambda = 100$, step $0.5$ & 17.84 & 9.91 & 0.836 & 0 \\
    \midrule
    122 & projection after every step (ours) & 1.47 & 2.20 & 0.934 & 0 \\
     & unconstrained & 1.40 & 3.29 & 0.933 & 15 \\
     & unconstrained, projected at the end & 1.57 & 2.81 & 0.935 & 0 \\
     & penalty $\lambda = 1$, step $0.1$ & 1.31 & 2.09 & 0.953 & 0 \\
     & penalty $\lambda = 1$, step $0.5$ & 1.31 & 3.93 & 0.930 & 0 \\
     & penalty $\lambda = 100$, step $0.1$ & 2.62 & 2.23 & 0.949 & 0 \\
     & penalty $\lambda = 100$, step $0.5$ & 6.25 & 12.25 & 0.779 & 0 \\
    \midrule
    115 & projection after every step (ours) & 4.16 & 3.66 & 0.936 & 0 \\
     & unconstrained & 1.18 & 12.11 & 0.935 & 39 \\
     & unconstrained, projected at the end & 7.97 & 6.65 & 0.934 & 0 \\
    \bottomrule
  \end{tabular}
\end{table}

\subsection{E2: data and learned regions}
\label{app:exp-regions}

\paragraph{Data for S2.}
Each batch is logged once per minute for 60 minutes. Its sugar series is the
autoregressive process of E1 around a level drawn uniformly from $[100,
145]$\,g/L. The pressure is 4\,bar, except during one pressure drop, which
starts between minutes 5 and 30, lasts 4 to 10 minutes and has 1\,bar; both
levels carry noise of standard deviation 0.3\,bar. Labels follow S2 with
$\theta_1^* = 120$, the pressure threshold $\psi^* = 2.5$ and the window
$\Diamond_{[-15,0]}$. The learner sees sugar values with Gaussian noise of
3\,g/L, the pressure as it is, and labels flipped with probability 0.05. There
are 200 training and 200 test batches per seed. The rule used for comparison is
calibrated on the same training data as in E1: $\theta_1$ and $\psi$ start at the
stale values 110\,g/L and 1.2\,bar and are fitted by 1{,}500 Adam steps to the
noise-aware model for the depth of S2, the minimum of $(\xi(\tau)_{\mathrm{sugar}} -
\theta_1)/s_0$ and the largest $\psi - \xi(\tau')_{\mathrm{pressure}}$ in the window,
with the maximum over witnesses relaxed by log-sum-exp. The mean error of
$\theta_1$ is 0.17\,g/L, and $\psi$ ends between 1.9 and 2.5\,bar, between the two
pressure levels.

\paragraph{Regions and training.}
A region is given by bounds $l_{k,j,\delta} \leq u_{k,j,\delta}$ for the boxes $k
= 1, \dots, K$, the measurements $j$ and the lags $\delta$, with $\delta \in \{0,
\dots, W\}$ for non-local and $\delta = 0$ for local regions; $W = 5$ for S3
(sugar, flow) and $W = 15$ for S2 (sugar, pressure). Its depth is
\[
  \mu(\xi, \tau) = \max_{k}\, \min_{j, \delta}\, \min\bigl(\xi(\tau - \delta)_j -
  l_{k,j,\delta},\ u_{k,j,\delta} - \xi(\tau - \delta)_j\bigr) / s_j
\]
with $s_j = 10$\,g/L, 1\,L/min and 1\,bar, and a timestamp is classified as an
instance of the head iff $\mu \geq 0$. In training the maximum over $k$ is
replaced by log-sum-exp with $\beta = 10$, and $\mu$ enters the noise-aware
logistic model of E1 with learnable slope and flip rate. The order of the bounds
is not enforced; a box with $l > u$ is empty. So that every lag exists, training
and evaluation use the timestamps $\tau \geq W$ only: 5{,}600 training and
7{,}000 test timestamps per seed for S3, 9{,}000 and 9{,}000 for S2, with 5.8\%
and 25.5\% positive clean test labels. We minimise the cross-entropy with Adam
(batches of 512, 2{,}500 steps, step size 0.05 with cosine decay) from four
starts, two with all faces outside the range of the data and two centred at
random positively labelled points, and keep the start with the smallest training
loss. The 400 cells, each with four starts, took a median of 4\,s and 35 minutes
in total.

\paragraph{Choice of the settings.}
All settings were chosen on seeds 100 to 102, which are used nowhere else, for
both rules, both classes of regions and $K \in \{1, 4, 16\}$, by the mean F1
over all of these cells. A first stage compared the two initialisations with
step sizes 0.02, 0.05 and 0.1 (one start). Since neither initialisation was the
better one for every class of regions, we combined them; the step sizes 0.05 and
0.1 differed by less than 0.01 in mean F1, and we took the smaller one. A second
stage compared 2{,}500 with 5{,}000 steps for four starts; the mean F1 of 0.642
and 0.645 did not justify twice the cost.

\paragraph{Results.}
Table~\ref{tab:e4-learned} lists all cells. On S3 the learned non-local box is
below the calibrated body for 18 of 20 seeds, equal for one and above it for
one; on S2 the 16 non-local boxes are below it for all 20. The union that the
rules prescribe for S2 has 16 boxes, but the F1 rises gradually with $K$ and is
0.927 with eight. The column F1$^{\dagger}$ uses the test labels and is therefore
optimistic for every row; it shows that the deficit of the local regions is
not a matter of the decision threshold.

\begin{table}[t]
  \centering
  \small
  \caption{E2, regions learned from noisy labels: means over 20 seeds, for F1 with the standard
    deviation across seeds in parentheses. F1$^{\dagger}$: F1 after the common shift of all faces that is best on
    the test labels. Used: boxes that contain a test point. The last two rows of each block are
    the calibrated rule body and its least local box on the same timestamps.}
  \label{tab:e4-learned}
  \begin{tabular}{@{}llrlrrrr@{}}
    \toprule
    Rule & Region & Boxes & F1 & F1$^{\dagger}$ & Precision & Recall & Used \\
    \midrule
    S3 & non-local & 1 & 0.929 (0.022) & 0.935 & 0.928 & 0.930 & 1.0 \\
     &  & 2 & 0.935 (0.026) & 0.941 & 0.933 & 0.937 & 1.4 \\
     &  & 4 & 0.930 (0.022) & 0.935 & 0.925 & 0.936 & 1.9 \\
     &  & 8 & 0.933 (0.018) & 0.939 & 0.928 & 0.939 & 3.5 \\
     &  & 16 & 0.930 (0.017) & 0.937 & 0.917 & 0.945 & 7.8 \\
     & local & 1 & 0.449 (0.055) & 0.644 & 0.504 & 0.410 & 1.0 \\
     &  & 2 & 0.447 (0.049) & 0.645 & 0.501 & 0.409 & 1.2 \\
     &  & 4 & 0.453 (0.042) & 0.644 & 0.499 & 0.419 & 1.6 \\
     &  & 8 & 0.455 (0.044) & 0.644 & 0.497 & 0.426 & 3.1 \\
     &  & 16 & 0.467 (0.047) & 0.643 & 0.497 & 0.445 & 4.8 \\
    & rule body & & 0.952 (0.012) & --- & --- & --- & --- \\
    & least local box & & 0.642 (0.027) & --- & --- & --- & --- \\
    \midrule
    S2 & non-local & 1 & 0.458 (0.025) & 0.575 & 0.718 & 0.338 & 1.0 \\
     &  & 2 & 0.695 (0.034) & 0.700 & 0.905 & 0.565 & 2.0 \\
     &  & 4 & 0.874 (0.027) & 0.876 & 0.927 & 0.828 & 3.9 \\
     &  & 8 & 0.927 (0.017) & 0.929 & 0.935 & 0.918 & 7.5 \\
     &  & 16 & 0.938 (0.010) & 0.941 & 0.942 & 0.934 & 13.7 \\
     & local & 1 & 0.415 (0.021) & 0.581 & 0.645 & 0.307 & 1.0 \\
     &  & 2 & 0.426 (0.027) & 0.585 & 0.713 & 0.308 & 1.5 \\
     &  & 4 & 0.424 (0.021) & 0.591 & 0.828 & 0.287 & 2.2 \\
     &  & 8 & 0.421 (0.018) & 0.594 & 0.843 & 0.282 & 3.0 \\
     &  & 16 & 0.417 (0.021) & 0.595 & 0.872 & 0.275 & 4.6 \\
    & rule body & & 0.952 (0.005) & --- & --- & --- & --- \\
    & least local box & & 0.589 (0.008) & --- & --- & --- & --- \\
    \bottomrule
  \end{tabular}
\end{table}

\subsection{Statistical protocol}
\label{app:exp-stats}

The sign-flip test uses the statistic $|\sum_b d_b|$ over the non-zero
block differences $d_b$. Its null hypothesis is that the joint distribution
of the block differences is invariant under changing the signs of
individual blocks, for example because they are independent and each
symmetric about zero; independence of the data generations alone does not
imply this. The $p$-value is the share of all $2^b$ sign patterns that reach
the observed statistic, the observed pattern included. All patterns are
counted, so there is no simulation error: up to 22 non-zero blocks we
enumerate them directly, above that we enumerate the two halves separately
and count the extreme combinations by binary search over the sorted sums of
one half. The smallest attainable $p$ is $2/2^b$. Holm's correction is
applied within the four comparisons of E1, the seven of E1a and the five of E2; violations
of K are not tested, because the projection excludes them by construction.
The unconstrained calibration violates K in 102 of 320 E1a runs, in 32 of
the 40 blocks. The bootstrap uses 10{,}000 resamples, not stratified.

Table~\ref{tab:blocks} lists all block-level comparisons of E1 and E1a. The
means over all 20 seeds differ from the five-seed means of
Tables~\ref{tab:e1} and~\ref{tab:e1a} by at most 0.022 in F1 in E1 and by
at most 0.035 in E1a (the penalty variant, 0.879 against 0.844); the
calibrated model has the highest F1 in both sets of seeds.

\begin{table}[t]
  \centering
  \small
  \caption{Block-level comparisons of the calibrated model (projection after every step) with
    each alternative: mean block difference (calibrated minus alternative) with 95\% percentile
    bootstrap interval over blocks (10{,}000 resamples, not stratified), number of blocks with a
    positive and a negative difference, unadjusted two-sided sign test on these directions
    ($p_{\mathrm{sign}}$, sensitivity check), and the exact two-sided sign-flip $p$, Holm-adjusted
    within each family. E1: 20 seed blocks, 27 cells each; E1a: 40 blocks of seed and
    $\theta_3^*$, 8 cells each. Violations of K are reported in the text, not tested.}
  \label{tab:blocks}
  \begin{tabular}{@{}lllrrll@{}}
    \toprule
    & Alternative & Measure & Difference [95\% interval] & $+/-$ & $p_{\mathrm{sign}}$ & $p_{\mathrm{Holm}}$ \\
    \midrule
    E1 & window-collapsed & F1 & 0.534 [0.498, 0.573] & 20/0 & $1.9 \cdot 10^{-6}$ & $7.6 \cdot 10^{-6}$ \\
     & stale rules & F1 & 0.215 [0.194, 0.234] & 20/0 & $1.9 \cdot 10^{-6}$ & $7.6 \cdot 10^{-6}$ \\
     & MLP & F1 & 0.060 [0.047, 0.072] & 19/1 & $4.0 \cdot 10^{-5}$ & $7.6 \cdot 10^{-6}$ \\
     & MLP (noise-aware) & F1 & 0.073 [0.056, 0.092] & 19/1 & $4.0 \cdot 10^{-5}$ & $7.6 \cdot 10^{-6}$ \\
    \midrule
    E1a & unconstrained & error $\hat\theta_3$ & $-$2.89 [$-$5.64, $-$0.73] & 6/32 & $2.4 \cdot 10^{-5}$ & 0.005 \\
     & unconstrained & error $\hat\theta_1$ & 0.24 [0.04, 0.51] & 21/11 & 0.110 & 0.049 \\
     & unconstrained & F1 & 0.003 [$-$0.003, 0.008] & 25/10 & 0.017 & 0.368 \\
     & penalty, $\lambda = 10$ & error $\hat\theta_3$ & $-$3.89 [$-$5.31, $-$2.63] & 5/35 & $1.4 \cdot 10^{-6}$ & $1.9 \cdot 10^{-7}$ \\
     & penalty, $\lambda = 10$ & F1 & 0.054 [0.032, 0.080] & 34/4 & $6.0 \cdot 10^{-7}$ & $2.1 \cdot 10^{-6}$ \\
     & MLP & F1 & 0.091 [0.080, 0.100] & 40/0 & $1.8 \cdot 10^{-12}$ & $1.3 \cdot 10^{-11}$ \\
     & MLP (noise-aware) & F1 & 0.088 [0.078, 0.097] & 40/0 & $1.8 \cdot 10^{-12}$ & $1.3 \cdot 10^{-11}$ \\
    \bottomrule
  \end{tabular}
\end{table}

\FloatBarrier
\subsection{Time encoding of the round trips}
\label{app:exp-time}

The round trips evaluate the exported rules over the rationals, whereas
\TOmegaEL\ evaluates them at the logged minutes $\Pi = \{0, \dots, T-1\}$.
For a set $M \subseteq \Pi$ of minutes at which a threshold predicate $P$
holds, let $\mathrm{enc}(M) = \bigcup_{k \in M} [k - 0.5, k + 0.5]$.

\begin{lemma}
\label{lem:timeenc}
Let $t \in \Pi$ and $w \in \mathbb{N}$. (a) $\boxminus_{[0,w]}P$ holds at
$t$ over $\mathrm{enc}(M) \cup [-w-0.5, -0.5]$ iff $k \in M$ for every
$k \in \Pi \cap [t - w, t]$. (b) $\diamondminus_{[0,w]}P$ holds at $t$ over
$\mathrm{enc}(M)$ iff $k \in M$ for some $k \in \Pi \cap [t - w, t]$.
\end{lemma}

\begin{proof}
(a) If every minute of the window is in $M$, the cells of these minutes and
the padding cover $[t - w, t]$. If a minute $k$ of the window is missing,
the point $k$ is covered by no cell, since the cell of $k-1$ ends at $k-0.5$
and the cell of $k+1$ begins at $k+0.5$, and not by the padding, since $k
\geq 0$. (b) A point $s \in
[t-w, t]$ lies in the cell of some $k \in M$ iff $|s - k| \leq 0.5$; as $k$,
$t$ and $w$ are integers, this forces $k \in [t - w, t]$, and conversely
$s = k$ is such a point.
\end{proof}

In the round trips, adjacent cells are coalesced, since MeTeoR applies
$\boxminus$ to each stored interval separately, and the padding $[-5.5,
-0.5]$ for $\mathit{FlowLE}_\phi$ reproduces the truncated windows at the
start of the trace. Between logged minutes the closed cells can create
artefacts: if a batch has sugar 160\,g/L up to minute~5 and 119\,g/L at
minute~6 at a constant flow of 4\,L/min, the cells of minutes~5 and~6 meet
at $5.5$, where $\mathit{SugarGE}_{\theta_3}$ and $\mathit{SugarLT}_{\theta_1}$
both hold, so $\mathit{Viol}$ follows at $5.5$; we therefore query only the
logged minutes. Materialisation took a median of 17\,ms per setting.

Padding is used only for the box, where it reproduces the empty
intersection at the start of the trace; for the diamond it would create
witnesses before the trace start, and none is used.

The lemma concerns a window over a single predicate, and it does not
extend to conjunctions under a window. For $\Pi = \{0, 1\}$, let $P$ hold
only at $0$ and $Q$ only at $1$. On the trace, $\diamondminus_{[0,1]}(P
\wedge Q)$ is false at $1$, since no minute has both; but the closed cells
$[-0.5, 0.5]$ and $[0.5, 1.5]$ meet at $0.5$, where $P \wedge Q$ holds in the
encoding, so the dense evaluation derives it even at the logged minute $1$.
The exported rules therefore follow a fixed pattern that the lemma covers:
threshold predicates computed before the export, at most one window per
body atom, and every window applied to a single threshold predicate
($\boxminus_{[0,5]}\mathit{FlowLE}_{\phi}$ in E1), with conjunctions
only outside windows. A more general export would compile the rules to
explicit time indices, as in the normal form of Appendix~\ref{app:normal},
and use that compilation as the reference.

\section{Reproducibility}
\label{app:checklist}

Code, generated data and result files will be released with the article. Table~\ref{tab:artefacts}
maps each reported item to the script that produces it and to its result files;
\texttt{code/README.md} gives the commands and the environment.

\begin{table}[h]
  \centering\small
  \caption{Artefact map: scripts in \texttt{code/}, result files in \texttt{results/}.}
  \label{tab:artefacts}
  \begin{tabular}{@{}p{0.34\textwidth}p{0.27\textwidth}p{0.31\textwidth}@{}}
    \toprule
    Item & Script & Result files \\
    \midrule
    Tables~\ref{tab:e1}, \ref{tab:e1b} & \texttt{exp\_calibration.py} & \texttt{E1\_calibration*.csv} \\
    Tables~\ref{tab:e1a}, \ref{tab:e1a-variants} & \texttt{exp\_calibration.py}, \texttt{exp\_revision.py} & \texttt{E1a\_tight*.csv}, \texttt{R\_E1a\_*.csv} \\
    S3 counts and paired blocks & \texttt{exp\_revision.py} & \texttt{R\_S3\_*.csv} \\
    Figures~\ref{fig:experiments}, \ref{fig:eval-summary} & \texttt{figure\_experiments.py}, \texttt{figure\_e1a.py} & from the rows above \\
    Table~\ref{tab:episodes} & \texttt{exp\_episode\_length.py} & \texttt{R\_E1\_episode\_length.csv} \\
    Identifiability of $\phi$, E1c & \texttt{exp\_revision.py} & \texttt{R\_E1\_*.csv}, \texttt{R\_E1c\_phi.csv} \\
    Table~\ref{tab:blocks}, tests and intervals & \texttt{stats.py} & \texttt{stats\_*.csv} \\
    Table~\ref{tab:e4-learned}, Figure~\ref{fig:regions} (E2) & \texttt{exp\_regions.py}, \texttt{figure\_regions.py} & \texttt{E4\_*.csv} \\
    MeTeoR round trips & \texttt{exp\_calibration.py} & \texttt{E1\_calibration.csv} \\
    Randomised checks of Theorems~\ref{thm:data}, \ref{thm:geo-np}, Proposition~\ref{prop:median} and the countdown reduction & \texttt{check\_measured\_data.py}, \texttt{check\_reduction.py}, \texttt{check\_median.py}, \texttt{check\_countdown.py} & \texttt{checks\_section8.txt} \\
    Randomised checks of Theorem~\ref{thm:unions} and Proposition~\ref{prop:unions-need}(c) & \texttt{check\_unions.py} & \texttt{checks\_unions.txt} \\
    \bottomrule
  \end{tabular}
\end{table}

The code, the data generators and all unaggregated results (CSV files) will
be released in a public repository under an open licence upon publication;
the data are synthetic and generated by the released scripts with fixed
seeds (numpy \texttt{default\_rng}). Proofs that are not in the main text are
in Appendix~\ref{app:proofs-faith} (Propositions~\ref{thm:faithful}
and~\ref{prop:leastassign}), Appendix~\ref{app:proofs-measured}
(Theorems~\ref{thm:geo-np} and~\ref{thm:unions},
Proposition~\ref{prop:unions-need}) and Appendix~\ref{app:complexity}
(Lemma~\ref{lem:export}, Theorem~\ref{thm:classical}). No proof relies on a
computation; the randomised checks listed in Table~\ref{tab:artefacts} compare
the statements with brute-force evaluation on small instances. Environment: a cloud virtual
machine with 2 vCPUs (Intel Xeon, 2.3\,GHz, 4\,MiB L2 cache), 15\,GiB RAM,
no GPU, Ubuntu~24.04, Python~3.13, numpy~2.5.3, scipy~1.18.1, pandas~3.0.5,
MeTeoR~2.0.0. The episode-length analysis and the randomised checks need only numpy
and pandas and ran on a laptop (Apple M1 Max); E2 and the checks of
Theorem~\ref{thm:unions} ran on a virtual machine of the same type at 2.6\,GHz. Hyperparameters: during development the supervision loss of
E1 was revised twice (hinge, logistic, noise-aware logistic),
because the earlier versions did not cope with
label noise; step sizes, step
counts and loss weights were set once and not tuned per experiment, and the
final versions were run on the full grids reported. As a sensitivity
analysis we also ran
the penalty variants of E1a with $\lambda \in \{1, 100\}$ and step sizes
$\{0.1, 0.5\}$; they were not used to tune the
reported method. For E2 the initialisation, the step size and the number of
steps were chosen among eight configurations on three development seeds
(Appendix~\ref{app:exp-regions}). Variation is reported as
standard deviations across the five seeds of the main runs; comparisons are made over independent
units, never over settings or episodes that share data or parameters:
independent data generations in E1 (20 blocks), E1a (40 blocks) and E2 (20 seeds), with
exact sign-flip tests over all sign patterns of the block differences
(complete enumeration, by meet in the middle above 22 blocks; null
hypothesis: sign-flip invariance of the block differences), percentile
bootstrap intervals (10{,}000 resamples) and a sign test on the directions
as sensitivity check; Holm correction
within each family
(Appendix~\ref{app:exp-stats}).

\end{document}